\documentclass[10pt,twocolumn,letterpaper]{article}

\usepackage[pagenumbers]{paper-style}
\usepackage{booktabs}
\usepackage{multirow}
\usepackage{microtype}
\usepackage{caption}

\definecolor{cvprblue}{rgb}{0.21,0.49,0.74}
\usepackage[pagebackref,breaklinks,colorlinks,allcolors=cvprblue]{hyperref}

\title{Houston, We Have a Maybe: Reliable And Resource-Aware Uncertainty In Orbit}

\author{
Alexis Apostolakis$^{1*}$ \quad
Georgios Athanasiou$^{1*}$ \quad
Simon Vellas$^{1}$ \quad
Vasileios Botsos$^{1}$ \\
Matthias Rötzer$^{2}$ \quad
Niklas Wölki$^{2}$ \quad
Pavlos Demetriou$^{2}$ \quad
Ioannis Papoutsis$^{1}$ \\[0.6em]
$^{1}$National Technical University of Athens \qquad
$^{2}$OroraTech GmbH \\[0.3em]
{\small $^{*}$Equal contribution} \\
{\tt\small \{alex\_apostolakis, georgios\_athanasiou\}@mail.ntua.gr}
}

\usepackage{longtable}
\usepackage{float}
\usepackage{placeins}
\usepackage{array}
\usepackage{amssymb}

\begin{document}
\twocolumn[{%
\renewcommand\twocolumn[1][]{#1}%
\maketitle
\begin{center}
\setlength{\belowcaptionskip}{-5pt}
  \centering
  \captionsetup{type=figure}
  \includegraphics[width=\textwidth]{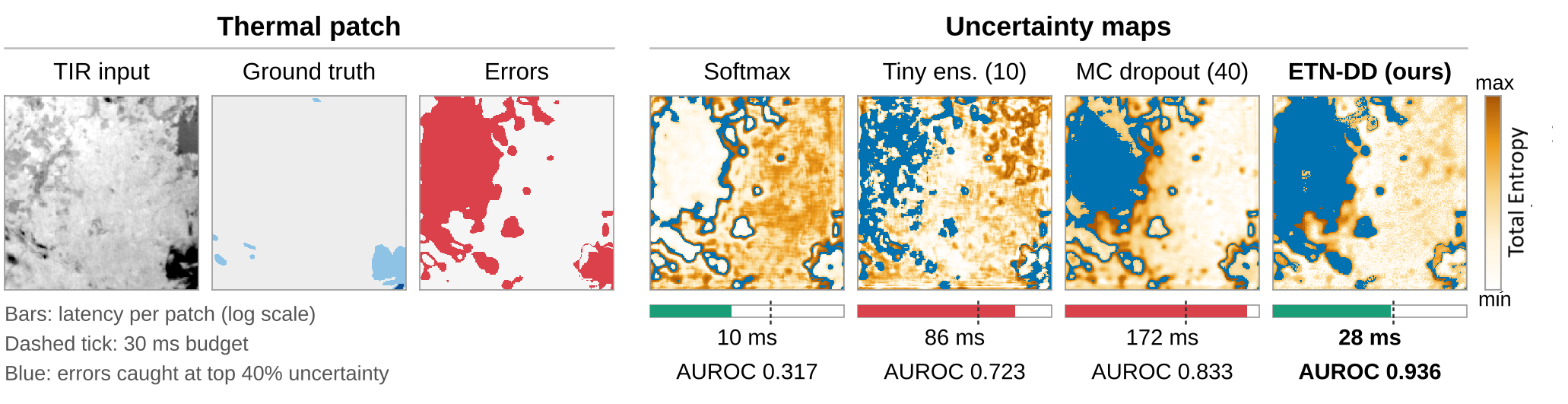}
  \captionof{figure}{\textbf{Onboard uncertainty under a latency budget.}
  A thermal patch, its ground truth and model errors, followed by four uncertainty maps. Blue marks errors among the 40\% most uncertain pixels. Bars give latency per patch on a Jetson Xavier NX (TensorRT FP16), against a 30\,ms budget.
  \emph{Softmax} fits the budget but is confident on most errors. \emph{Sampling and ensembles} find more of them but exceed the budget. \emph{ETN-DD} (ours) finds them within the budget, without changing the prediction.}
  \label{fig:teaser}
\end{center}%
}]
\begin{abstract}
Satellites increasingly run deep networks onboard, yet these models cannot tell when their own predictions are wrong. Uncertainty quantification (UQ) can flag such errors, but most methods multiply inference cost, while onboard compute, energy, and processing time are constrained by the mission. We introduce a deployment-oriented framework that evaluates UQ methods jointly on uncertainty quality and measured onboard cost, and retains those that preserve task performance within a mission budget. We apply it to cloud segmentation of thermal infrared imagery from a commercial satellite constellation, comparing eight UQ methods on a Jetson Xavier NX across PyTorch and TensorRT FP32/FP16 backends. Within this framework, we adapt the evidential transformation network (ETN) to dense prediction and find that it gives the best error detection of all methods (AUROC 0.88, against 0.83 for the next best) at less than half the latency of that runner-up. Finally, we demonstrate that selected UQ methods can identify difficult samples for active fine-tuning, with gains over random selection. In our cloud segmentation use case, these include samples with low surface-cloud radiance contrast or from cold regions. Our findings show that trustworthy uncertainty is affordable on flight-class hardware, paving the way for more autonomous and reliable Earth-observation missions.
\end{abstract}
    
\section{Introduction}
\vspace{-5pt}
\label{sec:intro}

%
Earth observation (EO) is moving data processing from the ground to the satellite. Growing data volumes increasingly outpace limited downlink capacity and ground-station time~\citep{ali2026lightweight}, while commercial embedded GPUs have gained flight heritage in low Earth orbit~\citep{orora_wildfire}. The role of onboard processing has shifted accordingly: from downlinking all data, to filtering it onboard~\citep{phi-sat1}, to extracting events onboard~\citep{mateogarcia2023inorbit}, and now to triggering actions without a human or ground station in the loop~\citep{DT-astra-2025}. Onboard autonomy itself is not new~\citep{chien_autonomy}. What is new is that its decisions increasingly rely on deep-learning perception.

Acting on this perception requires trusting it. Onboard, no one checks a prediction before it is used, and a wrong cloud mask or a missed event turns directly into a wrong action or wasted downlink. Deep networks, however, fail silently: their softmax scores are often overconfident and are not reliable estimates of correctness~\citep{guo2017calibration,hendrycks2017baseline}, and this worsens under distribution shift~\citep{ovadia2019trust}. In orbit, such shift is the norm rather than the exception: sensors age, new instruments join a constellation, and seasons and regions differ from the training data~\citep{tuia2016domain,mateogarcia2023inorbit}. Correcting a model in orbit is slow, as updated models must be uplinked within limited contact windows~\citep{mateogarcia2023inorbit}. Onboard decision-making therefore requires models that not only predict, but also estimate how far each prediction can be trusted.

Predictive uncertainty provides this signal. It indicates when a prediction should be trusted or deferred~\citep{geifman2017selective}, or prioritized for transmission~\citep{ruzicka2022ravaen}, and it helps select informative observations for annotation and model improvement~\citep{gal2017deep,he2026survey}. Operationally, it replaces hard decisions with graded ones. In wildfire monitoring, for example, a cloud mask can suppress false fire detections caused by sunlit cloud edges, but a binary mask also hides real fires that remain visible through thin, partially transmissive clouds. A per-pixel uncertainty map allows each downstream task to set its own threshold.

Obtaining this uncertainty onboard, however, is not free. Onboard processing time, energy, and peak power are fixed by the mission, and the pipeline must keep pace with data acquisition~\citep{orora_wildfire}. Choosing an uncertainty quantification (UQ) method under such a budget faces two challenges: (i) the mismatch between how UQ methods are compared and how they run onboard, and (ii) the high cost of good uncertainty for dense prediction. UQ is benchmarked on ground hardware~\citep{he2026survey,rey2025uncertainty}, with cost reported through proxies such as the number of passes or FLOPs, yet onboard latency depends on what the deployment runtime can fuse, cache or batch, so a method selected on conventional hardware may not be usable onboard. At the same time, cost differs by more than an order of magnitude between single-pass confidence scores~\citep{hendrycks2017baseline} and sampling- and ensemble-based approaches that repeat the network many times~\citep{gal2016dropout,lakshminarayanan2017simple}. Single-pass evidential methods require retraining the deployed model~\citep{sensoy2018evidential}, and a post-hoc estimator that leaves the deployed model untouched at close to single-pass cost is not established for dense prediction.

We address these challenges by making uncertainty quantification budget-aware, both in how methods are selected and in how they are built. For (i), we propose a selection framework that evaluates uncertainty quality and cost jointly on payload-representative hardware, and retains only the methods that preserve task performance within the mission budget. For (ii), we extend the evidential transformation network (ETN)~\citep{chun2026etn}, so far applied to classification, to dense prediction: a dedicated uncertainty decoder learns how far to trust each pixel of a frozen network's prediction, without changing that prediction. Within this framework, ETN provides the most reliable uncertainty of all evaluated methods at a cost that fits the onboard budget (Fig.~\ref{fig:teaser}).

We apply this approach to cloud segmentation, the first step of most EO processing chains: clouds cover roughly two thirds of the Earth's surface on average~\citep{king_modis}, and almost every downstream product depends on detecting them reliably. Its hard cases (thin clouds, cloud edges, and cold surfaces such as snow, ice and high terrain) are inherently ambiguous, making it a valuable testbed for uncertainty~\citep{yang2026cloudmamba,apostolakis2026tirauxcloud}. We focus on thermal infrared (TIR) imagery, which supports day and night operation~\citep{orora_wildfire} but carries less spatial and spectral information than multispectral imagery. Thermal-only models remain well below models with additional spectral bands, while auxiliary meteorological inputs that provide modest gains on the ground are unavailable onboard~\citep{apostolakis2026tirauxcloud}. In a single band, these cases and mixed pixels are hard to distinguish~\citep{nmsc2012cloud}, yet classification confidence can remain misleadingly high~\citep{guo2017calibration}.

Beyond this testbed, the framework takes the mission budget, payload hardware and deployment backend as inputs, so the selection can be repeated by measurement alone when they change. Since ETN is post hoc, the selected uncertainty also identifies the physically hard observations described above, which can then be prioritized for downlink, annotation and fine-tuning. In summary, our contributions are:
\begin{itemize}
    \item We introduce a budget-aware framework for selecting UQ methods for onboard deployment, which evaluates pixel- and patch-level uncertainty jointly with its cost measured on payload-representative hardware.
    \item We extend ETN to dense prediction with a dedicated uncertainty decoder that detects the confident errors of a frozen segmentation model.
    \item We use the selected uncertainty to identify physically hard observations and to select samples for fine-tuning the deployed model.
\end{itemize}
\section{Related Work}
\label{sec:related}
\vspace{-5pt}
\textbf{Uncertainty quantification} estimates how far a network's prediction can be trusted, with uncertainty arising from the data, the learned model, and distribution shifts between training and deployment, commonly divided into aleatoric and epistemic components~\citep{gawlikowski2023survey,he2026survey}. The default estimate is read from the softmax output of a single forward pass, but these scores are often overconfident and cannot separate epistemic from aleatoric uncertainty~\citep{hendrycks2017baseline,guo2017calibration}. There are three lines of work, which differ in what they cost. (i) Sampling-based methods repeat the forward pass, with dropout at test time~\citep{gal2016dropout}, over ensemble members~\citep{lakshminarayanan2017simple} or over augmented inputs~\citep{ayhan2018tta}, and read uncertainty from the disagreement between passes. Their cost, however, grows with the number of passes. (ii) Evidential methods predict a distribution over class probabilities in one pass~\citep{sensoy2018evidential}, but require dedicated training, replacing the deployed model. (iii) Post-hoc methods add uncertainty to a trained, frozen network, by approximating a posterior over its weights~\citep{daxberger2021laplace} or by learning a transformation of its logits into evidential parameters, as in ETN~\citep{chun2026etn}, which has so far been applied only to classification. Despite this progress, these methods are compared by the quality of their uncertainty, not by what it costs on the hardware that would run it.

\textbf{Uncertainty in Earth-observation segmentation} has been benchmarked by \citet{rey2025uncertainty}, who compare probability-based measures, deep ensembles and stochastic segmentation networks on land-cover mapping. They find that common measures identify poorly segmented images more reliably than individual erroneous pixels, which motivates evaluating uncertainty at both pixel and patch level. Within cloud segmentation, CloudMamba~\citep{yang2026cloudmamba} uses confidence maps from initial cloud probabilities to guide refinement of thin clouds and boundaries, targeting segmentation accuracy rather than calibration or error detection. Neither work considers uncertainty under onboard constraints.

\textbf{Onboard machine learning for Earth observation} addresses these computational constraints directly. Missions have demonstrated onboard cloud detection on $\Phi$-sat-1~\citep{phi-sat1}, lightweight change detection to prioritize observations for downlink with RaV\AE n~\citep{ruzicka2022ravaen}, and on-orbit wildfire detection with compact models under strict inference-latency and model-size constraints~\citep{orora_wildfire}. Other studies quantify these constraints. \citet{ali2026lightweight} compare boosting methods, compact CNNs, tensor-network compression and PCA-based feature reduction for hyperspectral cloud masking in accuracy, model size, memory and CPU/GPU inference time, and \citet{vellas2024evaluation} benchmark crater-detection networks across embedded devices in accuracy and latency. Together, these studies establish the feasibility and value of onboard machine learning, but none evaluates predictive uncertainty, let alone its quality and cost jointly.

\textbf{Uncertainty under edge constraints} has received less attention. Tiny deep ensembles~\citep{ahmed2024tiny} share all weights except the normalization layers, so that ensemble members can run as one batch on an edge accelerator. We include this method in our candidates. Closest to our setting, \citet{nguyen2026ugel}  guide edge learning for remote-sensing regression with deep beta regression, which gives a predictive distribution in one forward pass instead of repeated sampling, and report runtimes on a Jetson Orin NX. However, they predict an image-level scalar (e.g. cloud-cover percentage) to guide onboard model updating, not pixel-wise masks, and neither work compares uncertainty methods against a mission budget or across backends.

\textbf{Active learning} uses uncertainty to decide which samples a model should learn from, as \citet{nguyen2026ugel} do for onboard model updating. It selects the most informative unlabeled samples for annotation, typically by an uncertainty-based acquisition score such as the mutual information between predictions and model parameters~\citep{houlsby2011bayesian}, which \citet{gal2017deep} estimate for images with Monte Carlo dropout, and has long been used in remote sensing~\citep{tuia2011survey}. These acquisition scores, however, are computed on the ground, with estimators that repeat the network many times over the whole pool, and whether the selected samples correspond to operationally difficult cases is rarely verified. Onboard, selection can only rely on a signal the payload can afford.

\section{Method}
\label{sec:method}
\vspace{-5pt}
\subsection{Problem formulation}
\label{sec:formulation}
\vspace{-5pt}
Given an input patch $\mathbf{x} \in \mathbb{R}^{H \times W}$ and a set $\mathcal{C}$ of $C$ classes, a segmentation network $f$ outputs logits $\mathbf{z}_i \in \mathbb{R}^{C}$ for each pixel $i$, class probabilities $\mathbf{p}_i = \mathrm{softmax}(\mathbf{z}_i)$, and the predicted class $\hat{y}_i = \arg\max_c p_{ic}$. The network is trained once and deployed onboard, and we keep it frozen. A UQ method $g$ complements $f$ with a pixel-wise uncertainty map $\mathbf{u} = g(\mathbf{x}) \in \mathbb{R}_{\geq 0}^{H \times W}$, which should be high where the prediction is wrong. Some methods leave the prediction of $f$ unchanged, while others replace it with their own, \eg by averaging several forward passes. We denote the prediction used together with $g$ by $\hat{y}^{g}$.

We measure the quality of $g$ by pixel-level error detection: the area under the ROC curve, $\mathrm{AUROC}_{\mathrm{pix}}(g)$, of $u_i$ as a score for the event $\hat{y}^{g}_i \neq y_i$, where $y_i$ is the ground-truth class. Running $g$ onboard has a cost $c(g)$, defined as its end-to-end latency per patch on the target hardware, including all additional passes, sampling and uncertainty post-processing (\cref{sec:selection}). This cost depends on the backend that executes $g$. We consider three: (i) PyTorch, the reference implementation, (ii) TensorRT\footnote{\url{https://developer.nvidia.com/tensorrt}}, NVIDIA's inference engine, which fuses and optimizes the network for the target GPU, in 32-bit floating point (FP32), and (iii) TensorRT in 16-bit floating point (FP16), the deployment backend. The mission fixes a budget $B$ on this cost, namely the processing time the onboard pipeline can spend per patch without delaying downstream steps.

Given a set $\mathcal{G}$ of candidate configurations, each a UQ method at a fixed inference budget (number of passes, views, members or draws), we select
\begin{equation}
  \begin{aligned}
    g^\star = {} & \operatorname*{arg\,max}_{g \in \mathcal{G}} \ \mathrm{AUROC}_{\mathrm{pix}}(g) \\
    \text{s.t.} \quad & c(g) \leq B, \quad \mathrm{mIoU}(g) \geq \mathrm{mIoU}(f) - \delta ,
  \end{aligned}
  \label{eq:selection}
\end{equation}
where $\delta$ is the tolerated loss in segmentation quality. Both $B$ and $\delta$ are inputs of the protocol, set by the mission, rather than constants. Since they vary across missions, we also report the Pareto front of all configurations in quality and cost, from which the selected configuration can be read for any budget (\cref{sec:selection}). Quality is measured on a labeled adaptation set, the AL pool, disjoint from the training data. A separate test set is used once, at the end (\cref{sec:hardsample}).

We index pixels by $i$ and classes by $c$, write $\mathbf{p}_i^{(t)}$ for the class probabilities of the $t$-th of $T$ stochastic passes, views or members, and drop the superscript when a method produces a single distribution.

\subsection{Uncertainty measures}
\label{sec:measures}
\vspace{-5pt}

Each candidate method produces, for every pixel $i$, either a single class distribution or a set of $T$ distributions from stochastic passes, views, ensemble members or draws. From these we compute three standard measures~\citep{gawlikowski2023survey,he2026survey}: the total uncertainty $H_i$, the entropy of the mean prediction; the aleatoric part $E_i$, the mean entropy of the individual predictions; and the epistemic part $I_i = \max(H_i - E_i, 0)$, the mutual information between the prediction and the model. For methods with a single distribution ($T = 1$), only $H_i$ is informative. Evidential methods predict a Dirichlet distribution over the class probabilities, from which the same quantities follow (\cref{sec:candidates,sec:etn}).

To rank observations, pixel uncertainties are aggregated into a patch score
\begin{equation}
  s(\mathbf{x}) = \frac{1}{|\mathcal{V}|} \sum_{i \in \mathcal{V}} u_i ,
  \label{eq:patch}
\end{equation}
where $\mathcal{V}$ is the set of valid pixels. A patch counts as erroneous when its fraction of misclassified pixels exceeds a threshold $\tau$, and patch-level quality is the AUROC of $s$ for this event. Unless stated otherwise, $u_i = H_i$.

\subsection{Candidate UQ methods}
\label{sec:candidates}
\vspace{-5pt}
We select candidates that span the three lines of work in \cref{sec:related} and cover both single- and multiple-pass inference, prioritizing post-hoc methods that leave the deployed network unchanged (\cref{tab:methods}). We also include two methods that require training: evidential deep learning, as an established single-pass baseline, and the tiny ensemble, which was designed for edge devices. All of them yield the measures of \cref{sec:measures}.

\textbf{Single-pass baseline.} The softmax output of $f$ gives $H_i$ in a single engine pass, at no additional cost.

\textbf{Sampling-based methods.} \emph{MC dropout}~\citep{gal2016dropout} keeps dropout active at inference and averages $T$ stochastic passes. As $f$ was trained without dropout, we insert dropout ($p = 0.2$) after each of its five decoder blocks and evaluate $T \in \{5, 10, 20, 40\}$. The encoder runs once and its features are cached, so only the decoder is repeated, and 20 passes cost 8.5 single-pass equivalents. \emph{Test-time augmentation} (TTA)~\citep{ayhan2018tta} applies label-preserving transformations to the input, maps the predictions back and averages them. We use 2 views (identity and horizontal flip), 4 views (adding a vertical flip and a $180^\circ$ rotation) and the 8 views of the full dihedral group. Each view requires a complete forward pass, and the spread across views mainly reflects aleatoric uncertainty~\citep{ayhan2018tta}. The \emph{tiny deep ensemble}~\citep{ahmed2024tiny} trains 10 sets of BatchNorm parameters on shared convolution weights. The engine replicates each patch into a batch of ten and normalizes each element with its member's parameters, so all members are produced in one pass.

\textbf{Evidential method.} \emph{Evidential deep learning} (EDL)~\citep{sensoy2018evidential} trains a separate network of the same architecture, whose outputs, passed through a softplus and offset by one, are the parameters $\boldsymbol{\alpha}_i$ of a Dirichlet distribution over $\mathbf{p}_i$. Its loss combines the expected squared classification error with a KL term that removes evidence from incorrect classes, with a weight that increases during the first epochs. EDL runs as a single engine pass, and $E_i$ is computed in closed form as the expected entropy under the Dirichlet.

\textbf{Post-hoc methods.} \emph{Last-layer Laplace}~\citep{daxberger2021laplace} fits a diagonal Gaussian posterior over the weights of the final layer and draws 30 samples. The sampled layers are stacked with the original head as the output channels of a single convolution, so all samples come from one pass. Our ETN variants, the remaining post-hoc candidates, are described in \cref{sec:etn}.

\begin{table}[t]
  \centering
  \caption{Candidate UQ methods. \emph{Budget}: passes, views, members, samples or draws evaluated. \emph{Training}: what is trained in addition to the deployed network. \emph{Prediction}: whether the method keeps the prediction of the frozen network, averages several predictions, or replaces it.}
  \label{tab:methods}
  \footnotesize
  \setlength{\tabcolsep}{3pt}
  \begin{tabular}{llccc}
    \toprule
    Method              & Family      & Budget & Training       & Prediction \\
    \midrule
    Softmax             & Single pass & 1      & -             & Kept       \\
    MC dropout          & Sampling    & 5-40  & -             & Averaged   \\
    TTA                 & Sampling    & 2-8   & -             & Averaged   \\
    Tiny ensemble       & Sampling    & 10     & BatchNorm sets & Averaged   \\
    EDL                 & Evidential  & 1      & Full network   & Replaced   \\
    Last-layer Laplace  & Post hoc    & 30     & Posterior fit  & Averaged   \\
    ETN-SD (ours)       & Post hoc    & 5-10  & Head           & Kept       \\
    ETN-DD (ours)       & Post hoc    & 5-20  & Decoder        & Kept       \\
    \bottomrule
  \end{tabular}
\end{table}

\subsection{ETN for dense prediction}
\label{sec:etn}
\vspace{-5pt}

\begin{figure}[t]
  \centering
  \includegraphics[width=\linewidth]{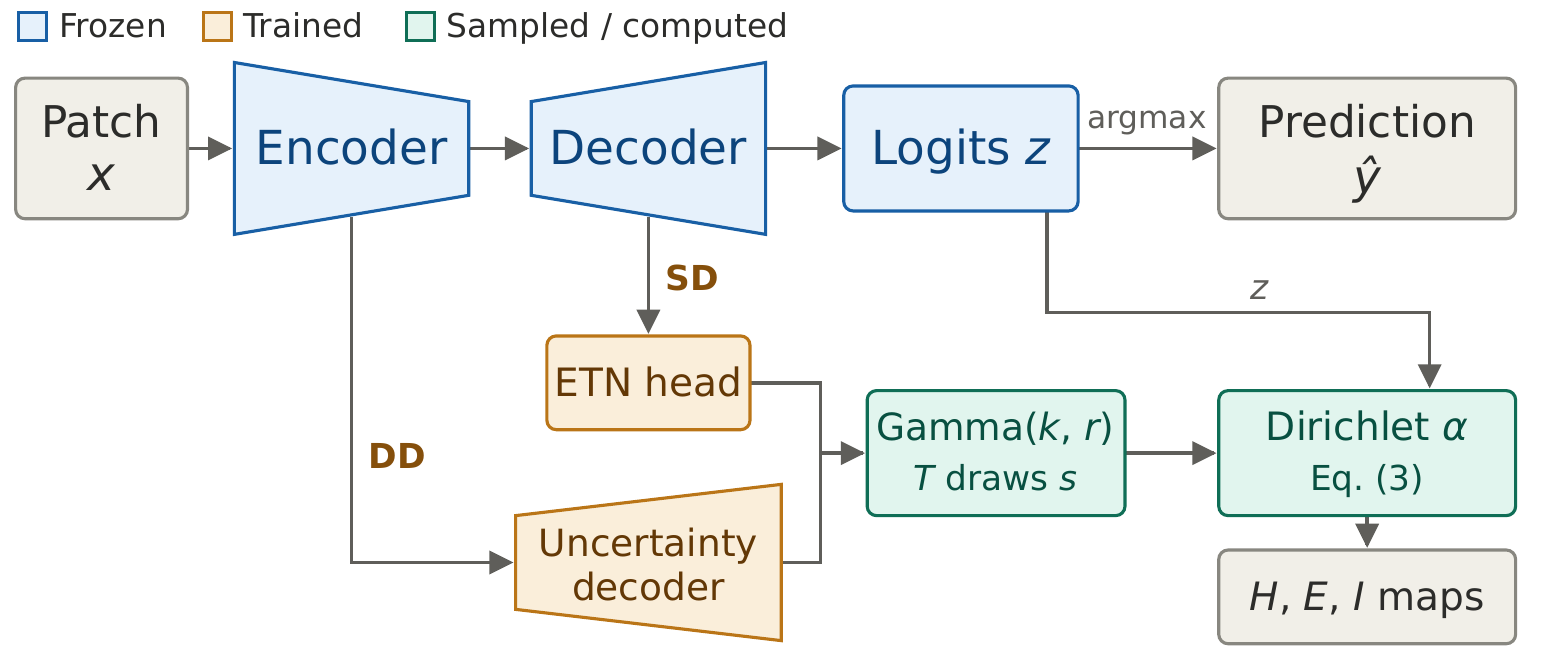}
  \caption{\textbf{ETN for dense prediction.} The segmentation network stays frozen. ETN-SD attaches a lightweight head to the frozen decoder (SD), while ETN-DD adds a trainable uncertainty decoder to the frozen encoder (DD). Both predict a per-pixel Gamma distribution. 
  }
  \label{fig:etn}
\end{figure}

We extend the ETN~\citep{chun2026etn} from classification to dense prediction. ETN is post hoc: it keeps a trained network frozen and learns, for each input, how to turn the network's logits into the parameters of a Dirichlet distribution, from which uncertainty follows without changing the prediction. We propose two variants, which differ in where the added network takes its features from (\cref{fig:etn}). For each pixel $i$, the added network predicts the shape $k_i$ and rate $r_i$ of a Gamma distribution over a positive scaling factor. Each draw $s_i^{(t)} \sim \mathrm{Gamma}(k_i, r_i)$ transforms the frozen logits $\mathbf{z}_i$ into Dirichlet concentration parameters
\begin{equation}
  \alpha_{ic}^{(t)} = \mathrm{softplus}\big(s_i^{(t)} z_{ic}\big) + b, \qquad c \in \mathcal{C},
  \label{eq:etn}
\end{equation}
where the positive baseline $b$ is shared across classes. Since $s_i^{(t)} > 0$, softplus is monotonic and $b$ is shared, the transformation preserves the ordering of the logits, so the class with the highest expected probability is $\hat{y}_i$: the prediction of $f$ is unchanged.

\textbf{Single-decoder variant (ETN-SD).} A lightweight head on top of the frozen segmentation decoder predicts $(k_i, r_i)$ from the decoder's features. It adds almost no computation, but relies on features optimized for segmentation.

\textbf{Double-decoder variant (ETN-DD).} A separate, trainable uncertainty decoder is attached to the frozen encoder, alongside the segmentation decoder, and predicts $(k_i, r_i)$. It learns spatial features dedicated to uncertainty, which we hypothesise are more informative than features optimized for segmentation.

\textbf{Training.} Only the added head or decoder is trained, on the same training and validation splits as the segmentation network, with the ETN objective of~\citet{chun2026etn} applied to every pixel, including its KL penalty towards a Gamma prior with mode and variance 5. The segmentation network, including its encoder, stays frozen.

\textbf{Uncertainty and onboard execution.} $T$ draws give $T$ Dirichlet distributions per pixel, from which $H_i$, $E_i$ and $I_i$ are computed (\cref{sec:measures}). Following~\citet{chun2026etn}, we interpret $I_i$ as distributional uncertainty. We evaluate $T \in \{5, 10\}$ for ETN-SD and $T \in \{5, 10, 20\}$ for ETN-DD. Onboard, the frozen network and the added head or decoder run in the TensorRT engine. As TensorRT cannot sample from a Gamma distribution, the draws and the Dirichlet statistics are computed in PyTorch (FP32) on the GPU, and their time is included in the reported cost.

\subsection{Budget-aware selection}
\label{sec:selection}
\vspace{-5pt}
The cost of a UQ method cannot be read off its description: it depends on how much of the method a given runtime can fuse, cache or batch. We therefore deploy every candidate configuration on the same payload-representative hardware~\citep{orora_wildfire}, measure its cost on each backend, and select among the configurations by \cref{eq:selection}.

\textbf{Cost.} Patches are processed one at a time, as they would arrive on a payload, so the cost contains no batching gains. The cost of a configuration $g$ is its mean end-to-end latency per patch,
\begin{equation}
  c(g) = \frac{1}{N} \sum_{n=1}^{N} t_n(g),
  \label{eq:cost}
\end{equation}
where $t_n(g)$ is the time from receiving patch $n$ to returning its prediction and uncertainty map, including transfers to and from the GPU and all additional forward passes, sampling and uncertainty post-processing the method requires. Repeated-pass and sampling-based methods are thus charged for their full cost.

\textbf{Deployment.} For TensorRT, the frozen network is exported to ONNX and compiled into one engine per precision, without retraining or quantization-aware calibration. Each method is adapted so that as much of it as possible runs inside the engine (\cref{sec:candidates,sec:etn}). Operations an engine cannot express remain in PyTorch, and their time is part of $c(g)$. Methods with several passes, views, members, samples or draws are measured at every evaluated budget, which yields a cost-quality curve per method rather than a single point and makes explicit the gain in uncertainty quality obtained from additional computation.

\textbf{Selection.} A configuration $g$ dominates $g'$ if $c(g) \leq c(g')$ and $\mathrm{AUROC}_{\mathrm{pix}}(g) \geq \mathrm{AUROC}_{\mathrm{pix}}(g')$, with at least one inequality strict. Among the configurations that satisfy the segmentation constraint of \cref{eq:selection}, the non-dominated ones form the Pareto front of quality and cost. For a given budget $B$, the selected configuration $g^\star$ is the point of this front with the highest $\mathrm{AUROC}_{\mathrm{pix}}$ and $c(g) \leq B$. Because the front is computed once and read for any $B$, repeated-pass methods are compared fairly with single-pass ones: a low-budget configuration may qualify where its full version does not.

\textbf{Further measures.} For every configuration we also report secondary quality measures (AUPR and patch-level AUROC, \cref{sec:measures}) and costs that a mission may add as constraints in the same way: energy per patch, peak memory, model storage, and GFLOPs per patch as a hardware-independent reference. Calibration measures (ECE, Brier score) are given in the supplementary material. None of these enter the ranking.

\subsection{Uncertainty-guided hard-sample selection}
\label{sec:hardsample}
\vspace{-5pt}
Beyond flagging errors, uncertainty can decide which observations a model should learn from. We test this use for every candidate method, not only the selected one, to see whether better error detection also yields more useful samples.

\textbf{Ranking.} Each method scores every patch $\mathbf{x}$ of the AL pool $\mathcal{P}$ by its patch score $s(\mathbf{x})$ (\cref{eq:patch}) and ranks the pool from most to least uncertain. For a budget fraction $\rho$ of the pool, it selects the top-ranked patches,
\begin{equation}
  \mathcal{S}_\rho = \operatorname{top-}k_{\,\mathbf{x} \in \mathcal{P}} \; s(\mathbf{x}), \qquad k = \lceil \rho \, |\mathcal{P}| \rceil ,
  \label{eq:topk}
\end{equation}
with $\rho \in \{5, 10, 20, 30\}\%$. We also evaluate four variants of this rule: mixing 80\% top-ranked with 20\% random patches, capping the number of patches per scene, weighting the score by the predicted thin-cloud probability, and filling the budget with thin-cloud patches first (supplementary material).

\textbf{Verification.} We check whether $\mathcal{S}_\rho$ contains the patches that domain experts consider difficult: low cloud-ground radiance contrast, high elevation or extreme latitude in local winter, and high thin-cloud coverage (\cref{sec:setup}). These categories are defined from physical criteria alone, without uncertainty, so they distinguish a useful uncertainty signal from a method that is merely underconfident. They are used only for this analysis and do not filter the selection.

\textbf{Fine-tuning.} The initial network $f$ is fine-tuned on all patches of $\mathcal{S}_\rho$ for a fixed number of steps, with each batch drawn half from $\mathcal{S}_\rho$ and half from the original training split, so that replay limits forgetting. The final-step weights are kept, without early stopping or checkpoint selection. The recipe is identical for all methods and was not tuned on the AL pool or the test set. Its sensitivity to the learning rate is reported in the supplementary material.

\textbf{Controls and evaluation.} We compare with the initial network and with a random subset of the same size, fine-tuned with the same recipe, so that any gain can be attributed to the selection rather than to additional training data. A replay-only control, fine-tuned without selected patches, separates the effect of further training from that of the samples (supplementary material). Each configuration is fine-tuned with five seeds. For top-$k$ selection the patches are the same for every seed, so its spread reflects training noise only, whereas random selection also varies the patches. All models are evaluated once on the test set, with confusion matrices pooled over the pixels of each subset: the whole test set, the physical categories, and the patches of highest uncertainty under the initial model. We report mIoU with the mean and standard deviation over seeds and 95\% bootstrap confidence intervals over acquisitions. Per-class IoU is given in the supplementary material.
\section{Experiments}
\label{sec:experiments}
\vspace{-5pt}
\subsection{Experimental setup}
\label{sec:setup}
\vspace{-5pt}
\textbf{Data and evaluation.} We use a cloud-segmentation dataset,  Onboard ThermalCloud (OTC), of thermal infrared imagery provided by a commercial satellite operator, restricted to the long-wave infrared band and preprocessed with a pipeline feasible onboard. Each sample is a single-channel $256\times256$ patch labeled with three classes: clear, thin cloud and cloud. The segmentation network was trained and validated on a scene-based 70:15 split (6,025 and 1,356 patches). The remaining 15\% (1,379 patches) is divided into the AL pool (985 patches) and the test pool (394 patches), which share no scene or acquisition (\cref{sec:formulation}). Independently of any uncertainty method, we tag difficult patches among these 1,379 by three physical criteria: (i) \emph{low cloud-ground radiance contrast}, the 150 patches with the smallest radiance difference ($\Delta R \leq 0.048$ in normalized units) among those with 10-90\% cloud cover, (ii) \emph{high elevation or extreme latitude in winter}, 120 patches with a 99th-percentile elevation of at least about 620\,m or a mean latitude below $-30^\circ$ or above $53^\circ$, acquired in local winter (October-March in the north, April-September in the south) with 10-90\% cloud cover, and (iii) \emph{high thin-cloud coverage}, the 200 patches with the highest thin-cloud fraction (at least 7.6\%). A uniform random sample of 120 patches serves as a control tag, and tags may overlap. In the test pool, the physical categories define test subsets, together with a \emph{top-epistemic} subset: the test patches among the 200 patches with the highest epistemic uncertainty under the initial model, estimated with MC dropout. Segmentation quality is the mean IoU over the three classes. For patch-level error detection, a patch counts as erroneous when more than $\tau = 10\%$ of its pixels are misclassified. Other thresholds are reported in the supplementary material.

\textbf{Implementation details.} The segmentation network is a U-Net with a ResNet-34 encoder (24.4\,M parameters), trained with Adam (learning rate $3\cdot10^{-5}$, batch size 64) on a Dice loss with a Hausdorff boundary term. Training details of all UQ methods are given in the supplementary material. The UQ benchmark runs on the Jetson, while active learning runs on the ground.

\textbf{Onboard benchmark.} All measurements use an NVIDIA Jetson Xavier NX in its 10\,W four-core power mode, with the GPU clock capped at about 800\,MHz (JetPack 5.1.3, CUDA 11.4, TensorRT 8.5.2, PyTorch 2.1). Each configuration is warmed up on 50 patches, timed for at least 60\,s and one full pass over the AL pool. Latency is the mean per patch over three repetitions, each in a fresh process. Energy per patch is the mean module input power (VDD\_IN, read from the on-board INA3221 monitor) multiplied by the latency. Dynamic energy subtracts the idle power measured before loading. Peak memory is the allocator peak above its pre-loading level, plus, for TensorRT, the memory the engine allocates itself. The method-independent CUDA, TensorRT and cuDNN runtime (0.75-1.1\,GiB) is excluded. The budget $B$ follows from a September 2026 benchmark of the operator's onboard pipeline on the same device in its flight power mode: recordings of about 150\,s leave a margin of about 20\,s, i.e.\ about 20\,ms per patch on top of the 10\,ms single-pass baseline. We therefore use $B \approx 30$\,ms (33 patches/s) as an approximate operational value, not a fixed specification.

\textbf{Active learning.} Each method scores the AL pool at the configuration reported in \cref{tab:active_learning} (\eg MC dropout with 40 passes, ETN with 10 draws), and fine-tuning follows, both in PyTorch (FP32) on NVIDIA GH200 GPUs. Budgets of 5-30\% correspond to 49-296 patches. Fine-tuning runs for 300 steps with Adam and the original loss, a learning rate of $0.33 \times 3\cdot10^{-5}$ with a cosine schedule to zero, and batches of 64 patches (32 selected, 32 replayed), with five seeds. Bootstrap intervals use 1,000 resamples over the 14 acquisitions of the test pool.

\textbf{Additional datasets.} To test whether ETN-DD generalizes beyond our data, we evaluate it on the three-class Landsat Main subset of TIRAuxCloud~\citep{apostolakis2026tirauxcloud}, the four-class RGB configuration of CloudSEN12+~\citep{aybar2024cloudsen12plus}, binary polyp segmentation on Kvasir-SEG~\citep{jha2020kvasir} and binary foreground segmentation on Oxford-IIIT Pet~\citep{parkhi2012catsdogs}, each on its held-out test partition. On each, a ResNet-34 U-Net is compared with softmax, EDL, last-layer Laplace, MC dropout with 20 passes and ETN-SD. These experiments measure uncertainty quality only. Dataset details are in the supplementary material.

\subsection{Onboard uncertainty quantification}
\label{sec:results-uq-quality-pareto}
\vspace{-5pt}
\newcommand{\cfg}[1]{\,{\scriptsize(#1)}}

\begin{table}[t]
\centering
\caption{\textbf{ETN-DD detects errors best, with the frozen network's mIoU.} AL pool, TensorRT FP16. Values in \% except GFLOPs and patches/s. (n): passes, views, members, samples or draws. 3-seed mean. A patch is erroneous if over 10\% of its pixels are misclassified. $^\dagger$: within the 30\,ms budget.}

\label{tab:uqcomparison}
\footnotesize
\setlength{\tabcolsep}{2.5pt}
\begin{tabular}{@{}lcccccc@{}}
\toprule
& & \multicolumn{2}{c}{Pixel} & Patch & & \\
\cmidrule(lr){3-4}\cmidrule(lr){5-5}
Method & mIoU & AUROC & AUPRC & AUROC & GFLOPs & Patch/s \\
\midrule
Softmax$^\dagger$         & 60.5 & 61.9 & 28.1 & 88.7 & 15.5  & 97.1 \\
\midrule
MC\cfg{10}                & 60.3 & 75.7 & 35.7 & 84.4 & 70.5  & 20.1 \\
MC\cfg{40}                & 60.4 & 78.6 & 38.9 & 90.3 & 253.9 & 5.8  \\
TTA\cfg{8}                & \textbf{62.5} & 77.3 & 33.5 & 89.5 & 123.7 & 13.2 \\
Tiny ens.\cfg{10}         & 52.7 & 83.0 & 41.5 & 84.0 & 154.9 & 11.6 \\
\midrule
EDL$^\dagger$             & 59.2 & 76.1 & 36.6 & 74.5 & 15.5  & 88.5 \\
\midrule
Laplace\cfg{30}$^\dagger$ & 60.2 & 77.1 & 36.6 & 91.4 & 17.2  & 49.3 \\
ETN-SD\cfg{10}$^\dagger$  & 60.5 & 81.0 & 43.9 & 93.6 & 15.8  & 45.7 \\
ETN-DD\cfg{10}$^\dagger$  & 60.5 & \textbf{87.7} & \textbf{51.2} & \textbf{94.8} & 19.3 & 36.1 \\
\bottomrule
\end{tabular}
\end{table}

\begin{figure}[t]
  \centering
  \includegraphics[width=\columnwidth]{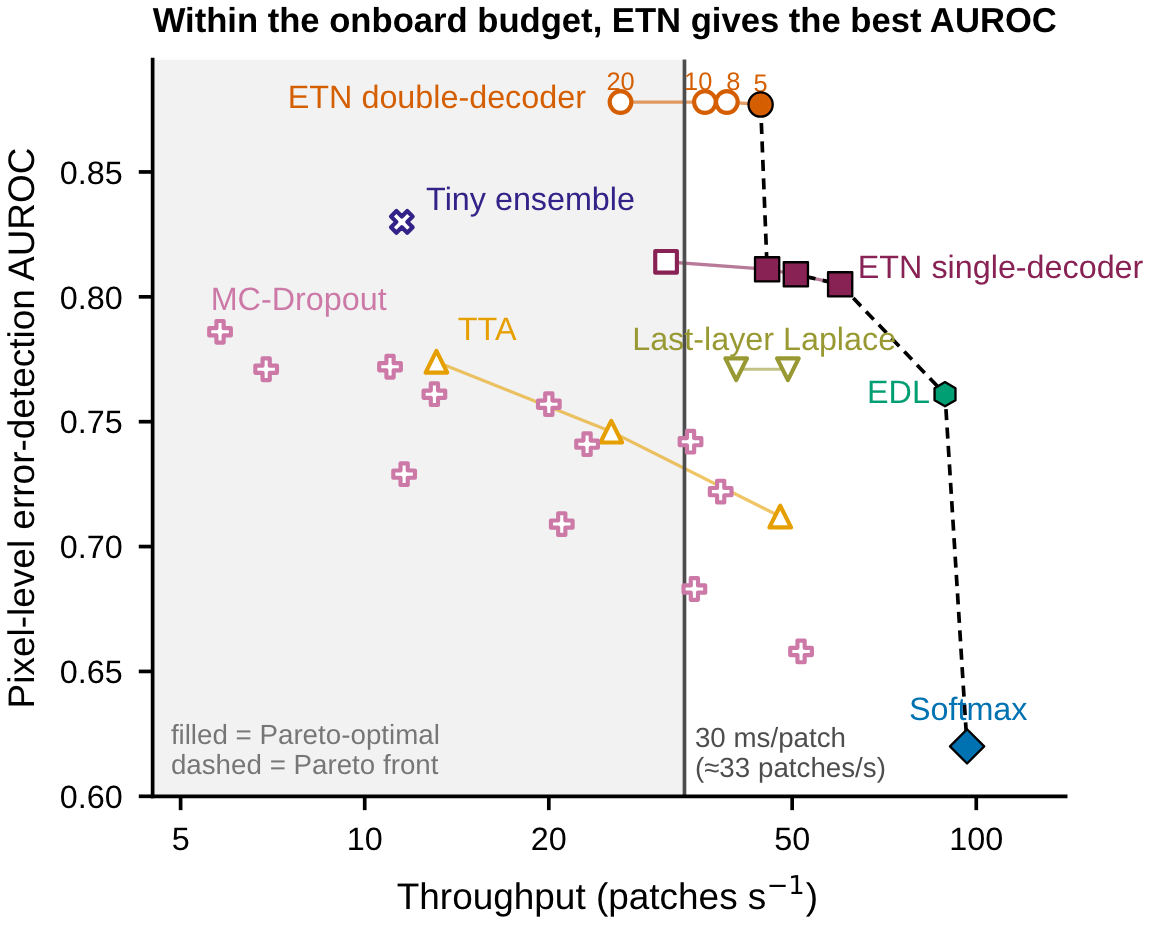}
  \caption{\textbf{Within the onboard budget, ETN gives the best error detection.} Pixel-level error-detection AUROC against throughput on the Jetson Xavier NX (TensorRT FP16) for every evaluated configuration. The vertical line marks the operational budget of 30\,ms per patch (33 patches/s). Filled markers and the dashed line form the Pareto front.}
  \label{fig:pareto-pixel}
\end{figure}

\textbf{Uncertainty quality.} As shown in \cref{tab:uqcomparison}, ETN-DD gives the best pixel-level error detection (87.7\% AUROC, 51.2\% AUPRC), 4.7 points above the runner-up, the tiny ensemble, while keeping the mIoU of the frozen network. Sampling-based methods improve on softmax but stay below ETN at every evaluated budget. Averaging their passes also changes the prediction: TTA raises mIoU to 62.5\%, whereas the tiny ensemble falls to 52.7\%, since it replaces the deployed network with its own members. The level of uncertainty is not its quality: EDL produces the highest mean entropy, yet detects errors worse than ETN, the tiny ensemble, MC dropout or Laplace. At patch level, ETN-DD again ranks erroneous patches best (94.8\% AUROC for patches with more than 10\% errors), while the cheap methods close part of the gap, with softmax at 88.7\%, EDL falls to 74.5\%.

\textbf{Quality under the onboard budget.} \cref{fig:pareto-pixel} places every configuration against the budget of 30\,ms per patch (33 patches/s). Within it, the Pareto front runs from softmax through EDL and ETN-SD to ETN-DD, which fits the budget with five to ten Gamma draws (22.4-27.7\,ms). Methods that repeat the network do not: TTA, MC dropout and the tiny ensemble need 39-172\,ms in their stronger configurations, and more repetition does not close the gap, as MC dropout improves only from 74.1\% AUROC with five passes to 78.6\% with forty, against 87.7\% for ETN-DD. Since $B$ is approximate, configurations close to the line, such as MC dropout with five passes (29.2\,ms), should not be read as hard passes or fails, and the front can be read for other budgets: near 20\,ms only the single-pass methods and ETN-SD remain, with last-layer Laplace borderline, whereas above 86\,ms the tiny ensemble also qualifies.

\textbf{Why measure on the Jetson.} 
In PyTorch not even the single-pass baseline meets the budget, in TensorRT FP32 only the single-pass methods do, and in FP16 the ETN variants and last-layer Laplace become feasible, at practically no cost in quality: FP16 changes pixel-level AUROC by at most 0.33 points relative to FP32 across all methods. Hardware-independent cost is no substitute either. GFLOPs, an indirect proxy for speed that ignores memory access and platform effects~\citep{ShuffleNet_guidelines}, predict latency only for methods whose overhead is convolutional: MC dropout with 40 passes needs $16.4\times$ the FLOPs of softmax and $16.7\times$ its latency, whereas ETN-DD needs $1.25\times$ the FLOPs but $2.7\times$ the latency, because its Gamma draws run in PyTorch outside the engine. A selection by FLOPs would underestimate the cost of precisely the methods closest to the budget. Energy per patch follows latency, as the module power stays at about 10-12\,W, and peak memory (60-425\,MiB) does not constrain the choice.

\begin{table}[t]
\centering
\caption{\textbf{ETN-DD leads where the base network makes many confident errors.} Confident errors denotes the share of U-Net errors made at confidence $\geq 0.99$. Overall AUROC evaluates each method's error detection. Subset AUROC evaluates detection of U-Net errors among pixels with confidence $\geq 0.99$.}
\label{tab:dd_confident_errors}
\footnotesize
\setlength{\tabcolsep}{2pt}
\begin{tabular*}{\columnwidth}{@{\extracolsep{\fill}}lcclcc@{}}
\toprule
Dataset & \shortstack{Confident\\errors} & \multicolumn{2}{c}{Overall AUROC} & \multicolumn{2}{c}{\shortstack{Confident-subset\\AUROC}} \\
\cmidrule(lr){3-4}\cmidrule(lr){5-6}
 & & ETN-DD & Best (method) & ETN-DD & ETN-SD \\
\midrule
OTC & 64.4 & 87.8 & \textbf{87.8} (ETN-DD) & \textbf{86.2} & 76.3 \\
TIRAuxCloud & 54.9 & 86.6 & \textbf{86.6} (ETN-DD) & \textbf{86.2} & 73.0 \\
Oxford Pets & 19.6 & 90.3 & \textbf{92.5} (ETN-SD) & 72.7 & \textbf{78.8} \\
Kvasir-SEG & 11.6 & 90.8 & \textbf{92.1} (Laplace) & 77.4 & \textbf{80.6} \\
CloudSEN12 & 7.0 & 86.3 & \textbf{88.5} (ETN-SD) & 56.2 & \textbf{76.6} \\
\bottomrule
\end{tabular*}
\end{table}

\textbf{Ablation.} The two design choices of ETN are where the uncertainty branch reads its features and how many draws it takes (\cref{tab:uqcomparison}). Reading from a dedicated decoder instead of the frozen segmentation decoder raises AUROC from 81.0\% (ETN-SD) to 87.7\% (ETN-DD) for 3.5 more GFLOPs, suggesting that features optimized for segmentation carry little of the error signal. The number of draws matters far less: ETN-DD reaches 87.6\% with five draws and 87.8\% with twenty, at 15.6\,ms more, and at patch level five and ten draws give the same AUROC, so a few draws suffice. In both variants the prediction is unchanged by construction (\cref{eq:etn}). The dedicated decoder does not help everywhere, however. Across four further datasets (\cref{tab:dd_confident_errors}), ETN-DD leads where the base network makes many of its errors with very high confidence: on OTC and TIRAuxCloud, 64\% and 55\% of the errors occur at a confidence of at least 0.99, and ETN-DD separates these confident errors from confident correct predictions better than ETN-SD. On CloudSEN12 RGB, Kvasir-SEG and Oxford Pets, where only 7-20\% of the errors are this confident, ETN-SD or Laplace detect errors better. Cloud imagery alone therefore does not predict the advantage of the dedicated decoder. 
Extended ablations in the supplementary material link the high share of confidently incorrect predictions to Dice-based objectives that lack a cross-entropy term. Under these training conditions, ETN-DD substantially improves overall error detection while preserving the original segmentation predictions exactly. The baseline training objective, together with the share of confident errors on validation data, therefore provides a practical criterion for choosing the dedicated uncertainty decoder.

\subsection{Uncertainty-guided fine-tuning}
\label{sec:results-active-learning}
\vspace{-5pt}
\begin{table}[t]
\centering
\caption{\textbf{Uncertainty selects harder patches, and fine-tuning on them helps most under geographic and seasonal shift.} Top-$k$ selection at a 20\% budget (197 patches) for fine-tuning the same base U-Net. Tag.: selected patches with at least one tag. 
$^{*}$: 95\% bootstrap interval of the difference to Initial excludes zero.}
\label{tab:active_learning}
\footnotesize
\setlength{\tabcolsep}{1pt}
\newcommand{\alcell}[2]{$#1$\hspace{-0.5pt}{\tiny$\pm$\hspace{-0.5pt}#2}}
\begin{tabular*}{\columnwidth}{@{\extracolsep{\fill}}lcccccc@{}}
\toprule
& & \multicolumn{5}{c}{mIoU (\%) $\uparrow$} \\
\cmidrule(lr){3-7}
Method & Tag. & All & \shortstack{Thin\\cloud} & \shortstack{Low\\rad.} & \shortstack{Top\\epist.} & \shortstack{Height/\\winter} \\
\midrule
Initial            & --  & 61.0 & 43.4 & 43.2 & 45.1 & 57.5 \\
Random             & 61  & \alcell{60.0}{0.7} & \alcell{45.7}{0.8} & \alcell{45.2}{0.6} & \alcell{48.6}{1.2} & \alcell{60.6^{*}}{1.2} \\
\midrule
Softmax            & 126 & \alcell{60.7}{0.2} & \alcell{45.8}{0.4} & \alcell{45.8}{0.4} & \alcell{49.6}{0.5} & \alcell{60.6^{*}}{0.5} \\
EDL                & 111 & \alcell{59.8}{0.4} & \alcell{45.2}{0.5} & \alcell{45.6}{0.3} & \alcell{48.8}{0.5} & \alcell{60.5^{*}}{1.1} \\
TTA\cfg{8}         & 107 & \alcell{60.9}{0.2} & \alcell{46.3}{0.3} & \alcell{45.7}{0.3} & \alcell{50.0}{0.4} & \alcell{60.8^{*}}{0.3} \\
MC\cfg{40}         & 122 & \alcell{60.7}{0.3} & \alcell{46.2}{0.3} & \alcell{45.6}{0.2} & \alcell{49.7}{0.5} & \alcell{\mathbf{61.4}^{*}}{0.6} \\
ETN-SD\cfg{10}     & \textbf{133} & \alcell{60.7}{0.5} & \alcell{46.3}{0.3} & \alcell{45.5}{0.2} & \alcell{49.8}{0.5} & \alcell{61.1^{*}}{0.9} \\
ETN-DD\cfg{10}     & 119 & \alcell{60.5}{0.2} & \alcell{46.2}{0.2} & \alcell{45.1}{0.2} & \alcell{49.7}{0.3} & \alcell{60.9^{*}}{0.7} \\
Laplace\cfg{30}    & 119 & \alcell{\mathbf{61.5}}{0.2} & \alcell{\mathbf{46.8}}{0.3} & \alcell{\mathbf{46.0}}{0.4} & \alcell{\mathbf{50.8}}{0.3} & \alcell{60.8^{*}}{0.5} \\
Tiny ens.\cfg{10}  & 62  & \alcell{\mathbf{61.5}}{0.2} & \alcell{46.6}{0.4} & \alcell{45.9}{0.4} & \alcell{50.5^{*}}{0.3} & \alcell{60.7^{*}}{0.3} \\
\bottomrule
\end{tabular*}
\end{table}

\begin{figure}[t]
  \centering
  \includegraphics[width=\columnwidth]{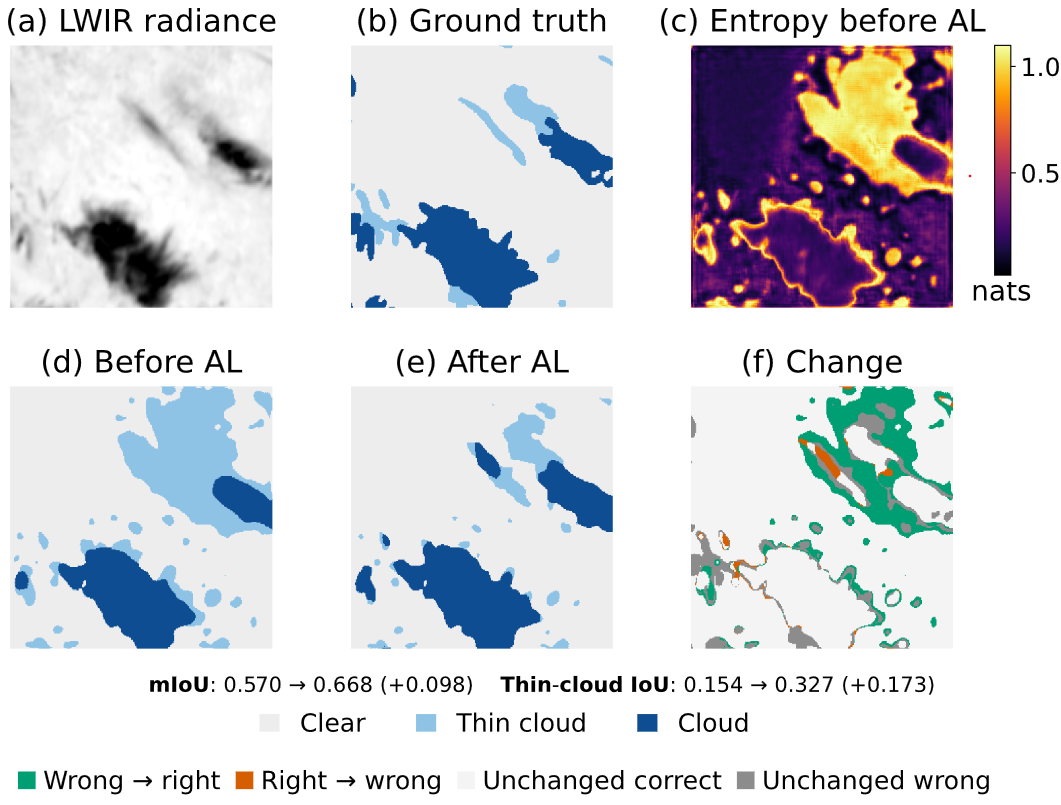}
  \caption{\textbf{Illustrative case of cloud-boundary corrections on a test patch after fine-tuning.} Predictions before and after fine-tuning on patches selected using Laplace uncertainty (Top-k, 20\% budget, seed 3).}
  \label{fig:al-example}
\end{figure}

\textbf{Uncertainty finds the hard cases.} The 197 patches that uncertainty selects at a 20\% budget contain 107-133 tagged patches for every method except the tiny ensemble, against 61 for random selection (\cref{tab:active_learning}, per-category counts in the supplementary material). ETN-SD selects the most tagged patches (133) and the fewest untagged ones (64), mainly through thin-cloud and low-radiance patches. Softmax entropy remains a strong baseline (126) and selects the most height and winter cases, indicating that much of the physical difficulty in this pool is already visible in the base network's logits. The tiny ensemble barely departs from random (62).

\textbf{Fine-tuning on the selected samples.} Under geographic and seasonal shift, every selection improves the initial network significantly, from 57.5\% to 60.5-61.4\% mIoU on the height/winter subset, with MC dropout highest (\cref{tab:active_learning}). The tiny ensemble also improves significantly on the top-epistemic subset. On the full test set, no method improves significantly over the initial network, and the advantages of most methods over random selection remain descriptive, given the 14 test acquisitions. \cref{fig:al-example} shows a test patch on which fine-tuning corrects most errors near cloud boundaries, largely in regions assigned high uncertainty before fine-tuning, while introducing a few new ones. Across the test set, however, thin-cloud IoU decreases after fine-tuning (supplementary material), although the thin-cloud subset improves in mIoU, so its gains come from clear and cloud pixels. Better error detection does not translate into better fine-tuning either: ETN-DD, the best detector, gives average gains, whereas last-layer Laplace and the tiny ensemble reach the highest overall mIoU (61.5\%).
\section{Conclusion}
\label{sec:conclusion}
\vspace{-5pt}
We introduce a budget-aware framework that selects uncertainty quantification methods by their quality and their cost on payload hardware, and extend ETN to dense prediction with a dedicated uncertainty decoder. On thermal infrared cloud segmentation, ETN provides the most reliable uncertainty within the onboard budget.
Finally, the selected uncertainty identifies physically hard observations, making it a natural basis for prioritising downlink, annotation and fine-tuning.

\section*{Acknowledgments}
This work was supported by the Greek National Satellite Space Project (GNSSP), Axis 1.1 – Thermal Space Segment, funded by the European Union's NextGenerationEU Recovery and Resilience Facility (RRF), under the Greece 2.0 National Recovery and Resilience Plan.

\clearpage

{
    \small
    \bibliographystyle{ieeenat_fullname}
    \bibliography{main}
}

\onecolumn
\setcounter{section}{0}
\setcounter{figure}{0}
\setcounter{table}{0}
\setcounter{equation}{0}

\begin{center}
  {\Large\bf Houston, We Have a Maybe: Reliable And Resource-Aware Uncertainty In Orbit\\[0.4em]
   Supplementary Material}
\end{center}
\vspace{1em}

\renewcommand{\thesection}{S\arabic{section}}
\renewcommand{\thetable}{S\arabic{table}}
\renewcommand{\thefigure}{S\arabic{figure}}
\renewcommand{\theequation}{S\arabic{equation}}
\renewcommand*{\theHsection}{supp.\thesection}
\renewcommand*{\theHtable}{supp.\thetable}
\renewcommand*{\theHfigure}{supp.\thefigure}
\renewcommand*{\theHequation}{supp.\theequation}
\setlength{\LTcapwidth}{\textwidth}

\section{ETN-SD and ETN-DD Analysis and Ablations}
\label{sec:supp-etn}

\subsection{Architecture and Training Details}
\label{sec:supp-etn-implementation}

Both variants predict pixel-wise Gamma shape $k_i$ and rate $r_i$. Samples $s_i^{(t)}\sim\mathrm{Gamma}(k_i,r_i)$ transform the frozen segmentation logits into Dirichlet parameters through Eq.~(3) of the main paper, without changing the segmentation predictions.

\begin{figure}[!t]
\centering
\includegraphics[height=0.4\textheight,width=\textwidth,keepaspectratio]{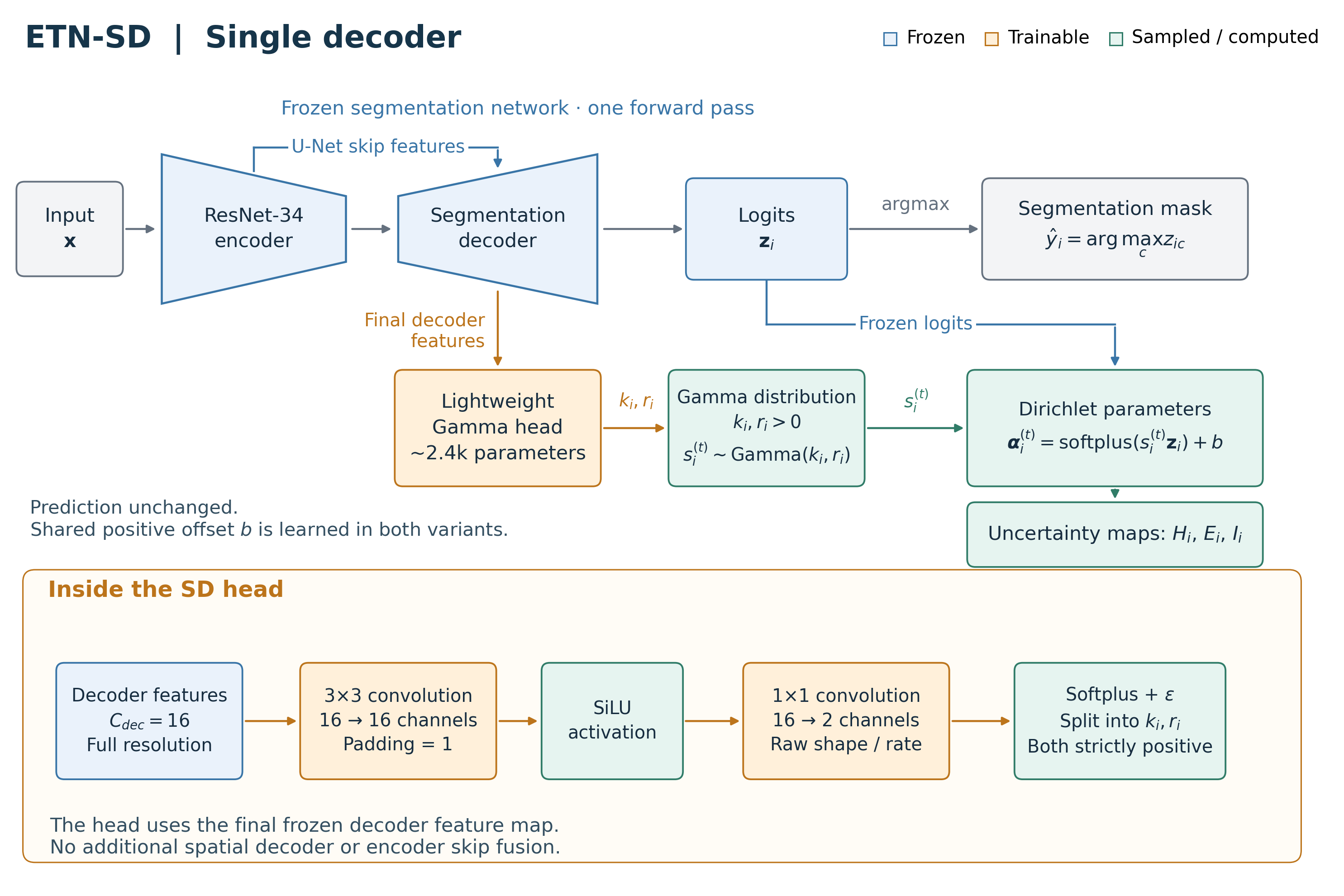}
\caption{\textbf{ETN-SD architecture.} A lightweight trainable head maps the frozen segmentation decoder's final features to pixel-wise Gamma parameters. Sampled positive scaling factors transform the frozen logits into Dirichlet parameters for uncertainty estimation, preserving the segmentation predictions.}
\label{fig:etn_sd_architecture}
\end{figure}

\begin{figure}[!t]
\centering
\includegraphics[height=0.4\textheight,width=\textwidth,keepaspectratio]{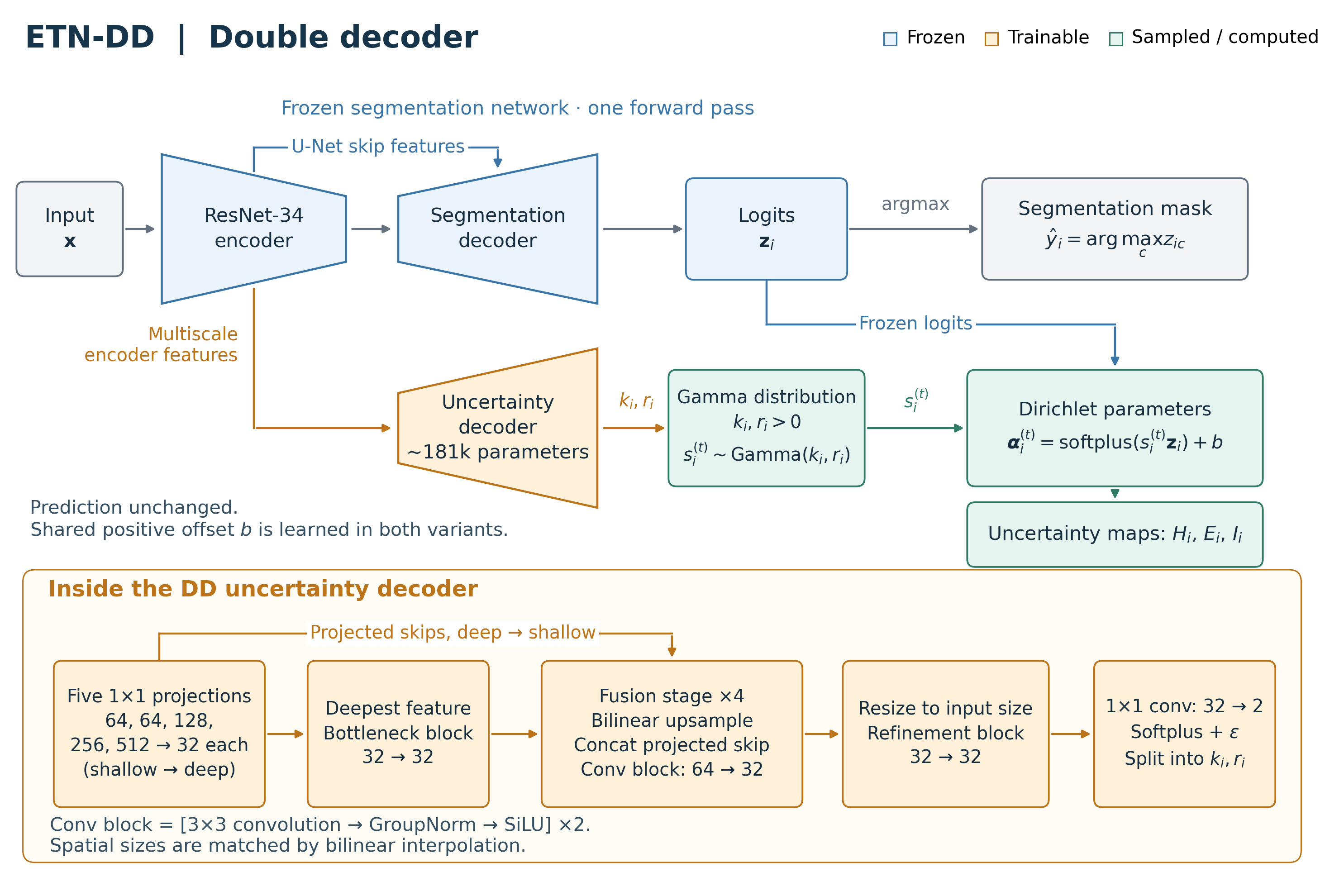}
\caption{\textbf{ETN-DD architecture.} A dedicated trainable decoder combines multiscale features from the frozen encoder through projections, upsampling and skip fusion to predict pixel-wise Gamma parameters. The uncertainty decoder learns spatial representations independently of the frozen segmentation decoder, while preserving its predictions.}
\label{fig:etn_dd_architecture}
\end{figure}

ETN-SD (Fig.~\ref{fig:etn_sd_architecture}) places a lightweight head (2.4\,k parameters) on the frozen segmentation decoder's final features. The head comprises a $3\times3$ convolution with 16 channels, a SiLU activation and a $1\times1$ output convolution. ETN-DD (Fig.~\ref{fig:etn_dd_architecture}) instead uses a dedicated uncertainty decoder with 32 channels (181\,k parameters), combining multiscale frozen encoder features through projections, upsampling and skip fusion. Only the uncertainty branch and the class-shared Dirichlet offset are optimized; the segmentation network remains frozen.

Both variants minimize the pixel-wise negative evidence lower bound of \cite{chun2026etn}, with target Dirichlet concentration $\nu=10^{4}$, Gamma KL weight $10^{-3}$ and a Gamma prior with mode and variance both equal to 5. Training and validation use four reparameterized Gamma draws. The predicted shape and rate are initialized near 10, and the learned class-shared Dirichlet offset is initialized to 1.

The original Kvasir-SEG and Oxford Pets experiments use AdamW with batch size 8 and learning rates $10^{-4}$ for ETN-DD and $10^{-3}$ for ETN-SD. CloudSEN12 and thermal experiments use Adam with learning rates $3\times10^{-5}$ for ETN-DD and $10^{-3}$ for ETN-SD, with batch sizes 16 and 64, respectively. Learning rates were tested per dataset; $10^{-3}$ consistently performed well for ETN-SD. Despite its smaller size, ETN-SD generally requires substantially more epochs to converge than ETN-DD. Weight decay is zero. Parameters are optimized on the training split, while checkpoints are selected by minimum validation ETN loss with early-stopping patience of 10 epochs. Test data are excluded from training and checkpoint selection.

On the Jetson, the frozen segmentation network and uncertainty branch execute in one TensorRT engine. Gamma sampling and Dirichlet statistics execute in PyTorch FP32 on the GPU, avoiding CPU--GPU synchronization between draws.

\subsection{Explaining ETN-DD Advantage}
\label{sec:supp_confident_errors}

In the main paper's ETN ablations, ETN-DD achieves the highest overall error-detection AUROC on OTC ($+0.05$ over Tiny Ensemble) and TIRAuxCloud ($+0.08$ over ETN-SD). On both datasets, it also separates confidently incorrect U-Net predictions from confidently correct ones better than ETN-SD. At confidence 0.99 or higher, the U-Net makes 64.4\% of its errors on OTC and 54.9\% on TIRAuxCloud, compared with 7-20\% on the other datasets. We present results from an extended set of ablations to examine how the baseline segmentation loss contributes to the share of high-confidence errors and how ETN-DD's ability to detect those errors helps explain its overall AUROC advantage.

\begin{table*}[t]
\centering
\small
\setlength{\tabcolsep}{3pt}
\caption{Dataset characteristics and split sizes used in ETN ablation experiments.
Resolution denotes the model input size in pixels. Samples are images for
Kvasir-SEG and Oxford Pets, and patches or tiles for the cloud datasets.
CloudSEN12+ RGB and B8 share the same sample identities and official splits;
tiles containing no valid pixels are excluded.}
\label{tab:datasets}
\begin{tabular}{@{}p{0.14\textwidth}p{0.19\textwidth}crrrrp{0.17\textwidth}@{}}
\hline
Dataset & Description / input & Resolution & Total & Train & Val. & Test & Classes \\
\hline
Kvasir-SEG
& Endoscopic images; RGB & $256\times256$ & 1,000 & 700 & 150 & 150 & Background, polyp \\[4pt]
Oxford Pets & Pet photographs; RGB & $256\times256$ & 7,349 & 3,128 & 552 & 3,669 & Background, pet \\[4pt]
OTC & Single-channel thermal radiance & $256\times256$ & 8,760 & 6,025 & 1,356 & 1,379 & Clear, thin cloud, cloud \\[4pt]
TIRAuxCloud & Landsat; mean B10/B11 thermal radiance & $256\times256$ & 21,058 & 14,685 & 3,277 & 3,096 & Clear, thin cloud, cloud \\[4pt]
CloudSEN12+ RGB & Sentinel-2; B04/B03/B02 & $512\times512$ & 23,355 & 19,292 & 1,736 & 2,327 & Clear, thick cloud, thin cloud, cloud shadow \\[4pt]
CloudSEN12+ B8 & Sentinel-2; near-infrared band B08 & $512\times512$ & 23,355 & 19,292 & 1,736 & 2,327 & Clear, thin cloud, cloud \\
\hline
\end{tabular}

\medskip
\begin{minipage}{\textwidth}
\footnotesize
Kvasir-SEG uses a seeded image-level 70/15/15 split.
Oxford Pets preserves the official test set and uses a breed-stratified
validation holdout; trimap boundary pixels are ignored.
OTC and TIRAuxCloud retain their original partitions.
For CloudSEN12+ B8, cloud shadows are mapped to clear.
CE and Dice experiments on Kvasir-SEG and Oxford Pets use identical splits.
\end{minipage}
\end{table*}

\paragraph{Effect of the baseline training objective.}
The OTC and TIRAuxCloud baselines use Dice-based objectives, whereas in the original experiments the Kvasir-SEG, Oxford Pets and CloudSEN12 baselines use cross-entropy (CE). Dice directly optimizes segmentation overlap rather than the likelihood of the observed labels, so strong segmentation performance need not imply informative classification confidence. To examine this distinction within the same datasets, we compare CE- and Dice-trained U-Nets on the same test split within Kvasir-SEG and Oxford Pets.

\begin{table*}[t]
\centering
\caption{\textbf{Baseline confidence changes substantially with the training objective.} CE- and Dice-trained U-Nets evaluated on the same test split within each dataset. Error and correct shares are fractions of all incorrect and all correct pixels, respectively, above the confidence cutoff. CE analyses use $\geq$; Dice analyses use $>$.}
\label{tab:supp_kvasir_confidence}
\small
\setlength{\tabcolsep}{7pt}
\begin{tabular}{lrrrr}
\toprule
 & \multicolumn{2}{c}{Kvasir-SEG} & \multicolumn{2}{c}{Oxford Pets} \\
\cmidrule(lr){2-3}\cmidrule(lr){4-5}
Baseline property & CE & Dice & CE & Dice \\
\midrule
mIoU (\%) & 85.64 & 83.59 & 96.00 & 94.38 \\
Pixel-error rate (\%) & 4.36 & 5.04 & 1.84 & 2.60 \\
Total incorrect pixels & 428,135 & 495,182 & 3,874,157 & 5,485,473 \\
Errors at confidence 0.99+ & 49,458 & 450,582 & 758,919 & 5,177,267 \\
Error share at confidence 0.90+ (\%) & 33.36 & 95.69 & 44.28 & 97.31 \\
Error share at confidence 0.99+ (\%) & 11.55 & 90.99 & 19.59 & 94.38 \\
Correct share at confidence 0.99+ (\%) & 77.93 & 99.42 & 88.74 & 99.82 \\
\bottomrule
\end{tabular}
\end{table*}

As shown in Table~\ref{tab:supp_kvasir_confidence}, confidence behaviour changes much more than segmentation accuracy. Although mIoU decreases by 2.05 percentage points on Kvasir-SEG and 1.62 on Oxford Pets, the share of errors above the 0.99 confidence cutoff increases from 11.55\% to 90.99\% and from 19.59\% to 94.38\%, respectively. The corresponding shares of correct predictions reach 99.42\% and 99.82\%. Thus, the Dice-trained baselines assign similarly high confidence to correct and incorrect predictions. These comparisons support the training objective as an important contributor to the confidence failure initially observed on OTC and TIRAuxCloud.

\paragraph{Recovering error detection despite misleading confidence.}
We next examine how the uncertainty methods respond to this change in baseline behaviour.

\begin{table*}[t]
\centering
\caption{\textbf{Effect of baseline training loss on error detection.} Overall AUROC evaluates each method's own prediction errors. Subset AUROC evaluates baseline U-Net errors among predictions with confidence 0.99 or higher. CE/Dice denote the baseline training objective. Values are percentages.}
\label{tab:supp_kvasir_loss_uq}
\footnotesize
\setlength{\tabcolsep}{5pt}
\begin{tabular*}{\textwidth}{@{\extracolsep{\fill}}lrrrrrrrr@{}}
\toprule
 & \multicolumn{4}{c}{Kvasir-SEG} & \multicolumn{4}{c}{Oxford Pets} \\
\cmidrule(lr){2-5}\cmidrule(lr){6-9}
 & \multicolumn{2}{c}{Overall AUROC} & \multicolumn{2}{c}{Subset AUROC} & \multicolumn{2}{c}{Overall AUROC} & \multicolumn{2}{c}{Subset AUROC} \\
\cmidrule(lr){2-3}\cmidrule(lr){4-5}\cmidrule(lr){6-7}\cmidrule(lr){8-9}
Method & CE & Dice & CE & Dice & CE & Dice & CE & Dice \\
\midrule
Softmax            & 91.05 & 59.24 & 77.12 & 55.56 & 91.05 & 70.82 & 72.69 & 69.21 \\
EDL                & 88.56 & 88.56 & 78.42 & 84.91 & 91.97 & 91.97 & \textbf{82.15} & 90.40 \\
Last-layer Laplace & \textbf{92.12} & 71.24 & \textbf{84.23} & 68.90 & 90.81 & 74.85 & 70.11 & 73.51 \\
ETN-SD             & 91.61 & 77.33 & 80.56 & 75.55 & \textbf{92.46} & 77.23 & 78.79 & 76.02 \\
ETN-DD             & 90.77 & \textbf{90.41} & 77.39 & \textbf{90.01} & 90.32 & \textbf{92.06} & 72.67 & \textbf{91.76} \\
\bottomrule
\end{tabular*}
\end{table*}

Table~\ref{tab:supp_kvasir_loss_uq} shows a consistent reversal between the ETN variants. With CE-trained baselines, ETN-SD outperforms ETN-DD on both datasets. With Dice-trained baselines, ETN-DD achieves the highest overall AUROC, reaching 90.41\% on Kvasir-SEG and 92.06\% on Oxford Pets, whereas ETN-SD falls to 77.33\% and 77.23\%. Within the confident subset, ETN-DD reaches 90.01\% and 91.76\%, compared with 84.91\% and 90.40\% for the strongest competing method, EDL.

\subsection{Cross-Dataset Evidence and Practical Implications}
\label{sec:supp-etn-datasets}

Table~\ref{tab:supp_confident_entropy} extends the main-paper experiments with Dice-trained Kvasir-SEG and Oxford Pets baselines, each evaluated on the same split as its CE-trained counterpart, and a three-class CloudSEN12 configuration using only Sentinel-2 B8 and Dice training. The latter predicts clear, thin cloud and cloud, with cloud shadows mapped to clear. The dataset characteristics are presented in Table~\ref{tab:datasets}

\begin{table*}[t]
\caption{\textbf{Overall error detection and separation of confident errors.}
The AUROC columns report ETN-DD’s overall performance, the highest overall AUROC among the other methods (identified in parentheses), and ETN-DD’s performance on the confident subset, respectively. Confidence cut-off is at $0.99$.
Subset AUROC is the uncertainty-based pixel-error detection AUROC within the confident subset. The Confident share is the percentage of all correct or incorrect predictions in the confident subset and DD entropy is the mean normalized entropy \(H/\log K\) for each confident group, where \(K\) is the number of classes.
}

\label{tab:supp_confident_entropy}
\footnotesize
\setlength{\tabcolsep}{3pt}
\begin{tabular*}{\textwidth}{@{\extracolsep{\fill}}llrlrrrrr@{}}
\toprule
 & & \multicolumn{3}{c}{Error-detection AUROC (\%)} & \multicolumn{2}{c}{Confident share (\%)} & \multicolumn{2}{c}{ETN-DD entropy} \\
\cmidrule(lr){3-5}\cmidrule(lr){6-7}\cmidrule(lr){8-9}
Dataset & Base loss & \shortstack{DD\\overall} & \shortstack[l]{Best other overall\\(method)} & \shortstack{DD subset\\(rank)} & Correct & Errors & Correct & Errors \\
\midrule
OTC & Dice-based & \textbf{87.77} & 81.41 (SD) & \textbf{86.15} (\textbf{1st}) & 92.58 & 64.37 & 0.5320 & 0.8163 \\
TIRAuxCloud & Dice & \textbf{86.55} & 78.10 (SD) & \textbf{86.24} (\textbf{1st}) & 86.22 & 54.85 & 0.6071 & 0.7905 \\
Kvasir-SEG & CE & 90.77 & \textbf{92.12} (Lapl.) & 77.39 (5th) & 77.93 & 11.55 & 0.2369 & 0.4218 \\
Kvasir-SEG$^\dagger$ & Dice & \textbf{90.22} & 83.17 (EDL) & \textbf{89.79} (\textbf{1st}) & 99.42 & 90.99 & 0.3683 & 0.7228 \\
Oxford Pets & CE & 90.32 & \textbf{92.46} (SD) & 72.67 (3rd) & 88.74 & 19.59 & 0.2133 & 0.2666 \\
Oxford Pets$^\dagger$ & Dice & \textbf{92.02} & 89.00 (EDL) & \textbf{91.72} (\textbf{1st}) & 99.82 & 94.38 & 0.1462 & 0.6553 \\
CloudSEN12 RGB & CE & 86.30 & \textbf{88.47} (SD) & 56.16 (5th) & 60.40 & 7.01 & 0.3366 & 0.3706 \\
CloudSEN12 B8 & Dice & \textbf{87.78} & 82.99 (EDL) & \textbf{87.77} (\textbf{1st}) & 99.71 & 98.08 & 0.4404 & 0.8370 \\
\bottomrule
\end{tabular*}
\par\smallskip
\begin{minipage}{\textwidth}
\footnotesize
$\dagger$ denotes arithmetic means over three seeds
\end{minipage}
\end{table*}

Across all five Dice-based settings, ETN-DD achieves the highest confident-subset AUROC and the numerically highest overall AUROC. It assigns the highest mean entropy to confident errors in four settings and the second highest on OTC. However, high error entropy alone is insufficient: ETN-DD also has the highest error entropy on CE-trained Kvasir-SEG without leading error detection. Its relevant advantage is the separation of incorrect from correct predictions despite similarly high baseline confidence.

\paragraph{Why a dedicated decoder helps.}
ETN-SD estimates uncertainty from the final features of the frozen segmentation decoder, which were optimized under the baseline segmentation objective. ETN-DD instead learns a separate spatial decoding of multiscale encoder features specifically for uncertainty estimation. This provides an additional pathway for recovering error-related information when the segmentation pathway expresses misleading confidence. The CE-Dice comparisons support this interpretation: ETN-DD maintains strong error detection even when classification confidence becomes much less informative.

\paragraph{Preserving the segmentation model.}
ETN-DD achieves the highest overall error-detection AUROC in all five Dice-based settings while preserving the baseline segmentation predictions. EDL requires training the full segmentation network with a different evidential objective, changing its predictions and requiring renewed validation of segmentation performance. Our last-layer Laplace implementation adapts the classification head and averages posterior predictions, which can also change the segmentation. Both ETN variants preserve the original predictions exactly while learning an additional uncertainty branch.

\paragraph{Practical implications.}
Dice and related overlap or boundary losses, used alone or in combination, are common choices in dense prediction because they directly target segmentation quality and can benefit tasks with class imbalance~\cite{milletari2016vnet,isensee2018nnunet}. A model selected for its segmentation performance may nevertheless provide unreliable uncertainty through its classification probabilities. Our results support ETN-DD as a robust additional uncertainty estimator in this setting: the segmentation model can retain the objective chosen for the application, while the dedicated decoder learns to identify unreliable predictions without changing them. This is particularly valuable when validation data reveal many confidently incorrect predictions.

\subsection{Decoder and Sampling Ablations}
\label{sec:supp-etn-decoder}

\paragraph{Dedicated uncertainty decoder.}
Table~\ref{tab:supp-etn} compares ETN-SD and ETN-DD at matched numbers of Gamma draws across all backends. At 10 draws on TensorRT FP16, ETN-DD raises pixel-level AUROC from 81.0\% to 87.7\%, AUPRC from 43.9\% to 51.2\%, and patch-level AUROC from 93.5\% to 94.8\%, for 5.8\,ms additional latency (27.7 versus 21.9\,ms). Both variants preserve the segmentation predictions: mIoU remains 60.50\% and thin-cloud IoU remains 20.61\% across all tested draw counts and backends.

\FloatBarrier
{\footnotesize\setlength{\tabcolsep}{3.5pt}
\begin{longtable}{@{}lllrrrrrrrr@{}}
\caption{ETN-SD vs.\ ETN-DD at matched numbers of Gamma draws $T$ (AL pool, mean over seeds 0--2). Quality measures in \%; patch AUROC with the $>10\%$ rule; latency in ms. mIoU and thin IoU are those of the frozen network in every row.}
\label{tab:supp-etn}\\
\toprule
Variant & $T$ & Backend & AUROC$_H$ & AUROC$_I$ & AUPRC & Patch & AURC$\downarrow$ & Lat. & mIoU & Thin \\
\midrule
\endfirsthead
\toprule
Variant & $T$ & Backend & AUROC$_H$ & AUROC$_I$ & AUPRC & Patch & AURC$\downarrow$ & Lat. & mIoU & Thin \\
\midrule
\endhead
\bottomrule
\endfoot
ETN-SD (ours) & 5 & PyTorch & 80.5 & 80.1 & 43.7 & 93.5 & 4.16 & 46.9 & 60.50 & 20.61 \\
 &  & TRT FP32 & 80.5 & 80.1 & 43.7 & 93.5 & 4.16 & 30.2 & 60.50 & 20.61 \\
 &  & TRT FP16 & 80.5 & 80.1 & 43.7 & 93.6 & 4.17 & 16.7 & 60.50 & 20.61 \\
 & 8 & PyTorch & 80.9 & 80.5 & 43.9 & 93.4 & 4.07 & 50.2 & 60.50 & 20.61 \\
 &  & TRT FP32 & 80.9 & 80.5 & 43.9 & 93.4 & 4.07 & 33.4 & 60.50 & 20.61 \\
 &  & TRT FP16 & 80.9 & 80.5 & 43.8 & 93.5 & 4.08 & 19.8 & 60.50 & 20.61 \\
 & 10 & PyTorch & 81.1 & 80.7 & 44.0 & 93.4 & 4.03 & 52.3 & 60.50 & 20.61 \\
 &  & TRT FP32 & 81.1 & 80.7 & 44.0 & 93.4 & 4.03 & 35.5 & 60.50 & 20.61 \\
 &  & TRT FP16 & 81.0 & 80.6 & 43.9 & 93.5 & 4.05 & 21.9 & 60.50 & 20.61 \\
 & 20 & PyTorch & 81.4 & 81.1 & 44.1 & 93.4 & 3.96 & 62.7 & 60.50 & 20.61 \\
 &  & TRT FP32 & 81.4 & 81.1 & 44.1 & 93.4 & 3.96 & 46.2 & 60.50 & 20.61 \\
 &  & TRT FP16 & 81.3 & 81.0 & 44.0 & 93.5 & 3.97 & 32.0 & 60.50 & 20.61 \\
\midrule
ETN-DD (ours) & 5 & PyTorch & 87.6 & 87.5 & 51.1 & 94.7 & 2.98 & 54.8 & 60.50 & 20.61 \\
 &  & TRT FP32 & 87.6 & 87.5 & 51.1 & 94.7 & 2.98 & 38.4 & 60.50 & 20.61 \\
 &  & TRT FP16 & 87.6 & 87.5 & 51.0 & 94.8 & 2.99 & 22.4 & 60.50 & 20.61 \\
 & 8 & PyTorch & 87.7 & 87.6 & 51.2 & 94.7 & 2.99 & 58.0 & 60.50 & 20.61 \\
 &  & TRT FP32 & 87.7 & 87.6 & 51.2 & 94.7 & 2.99 & 41.6 & 60.50 & 20.61 \\
 &  & TRT FP16 & 87.7 & 87.6 & 51.1 & 94.8 & 2.99 & 25.6 & 60.50 & 20.61 \\
 & 10 & PyTorch & 87.7 & 87.6 & 51.2 & 94.7 & 2.99 & 60.2 & 60.50 & 20.61 \\
 &  & TRT FP32 & 87.7 & 87.6 & 51.2 & 94.7 & 2.99 & 43.8 & 60.50 & 20.61 \\
 &  & TRT FP16 & 87.7 & 87.6 & 51.2 & 94.8 & 3.00 & 27.7 & 60.50 & 20.61 \\
 & 20 & PyTorch & 87.8 & 87.7 & 51.3 & 94.7 & 3.00 & 70.4 & 60.50 & 20.61 \\
 &  & TRT FP32 & 87.8 & 87.7 & 51.3 & 94.7 & 3.00 & 54.5 & 60.50 & 20.61 \\
 &  & TRT FP16 & 87.8 & 87.7 & 51.3 & 94.8 & 3.00 & 38.0 & 60.50 & 20.61 \\
\end{longtable}}
\FloatBarrier

\begin{figure}[H]
\centering
\includegraphics[width=\linewidth]{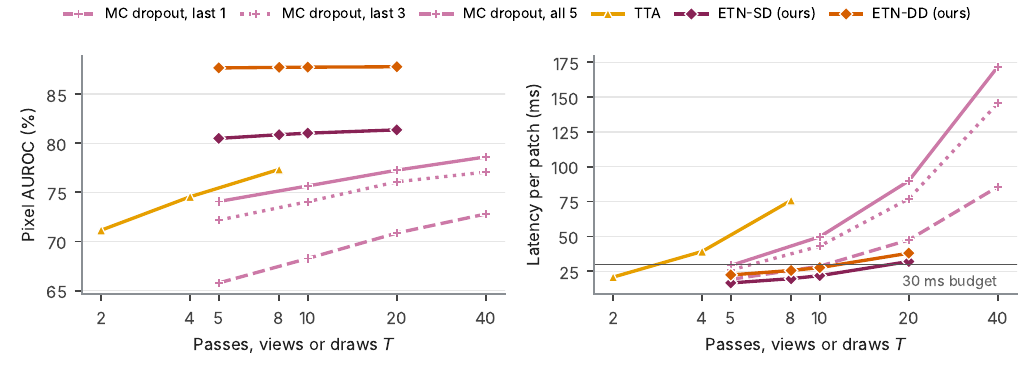}
\caption{Pixel-level AUROC (left) and latency per patch (right) against the number of passes, views or Gamma draws $T$ (AL pool, TensorRT FP16). MC dropout is shown for dropout after the last block, the last three blocks and all five decoder blocks.}
\label{fig:supp-passes}
\end{figure}

\paragraph{Number of Gamma draws.}
Additional draws provide diminishing returns (Table~\ref{tab:supp-etn}). On TensorRT FP16, increasing from 5 to 20 draws raises ETN-DD pixel-level AUROC from 87.6\% to 87.8\%, while latency increases from 22.4 to 38.0\,ms. Its patch-level AUROC remains 94.8\% throughout. ETN-SD improves from 80.5\% to 81.3\%, with latency increasing from 16.7 to 32.0\,ms. Five to ten draws therefore provide a favourable quality--cost trade-off and meet the 30\,ms budget for both variants, whereas twenty draws exceed it. Figure~\ref{fig:supp-passes} compares these trends with methods requiring repeated network passes.

\section{Extended Evaluation of Uncertainty Quantification}
\label{sec:supp-uq}

\subsection{Datasets, Training Details, and Evaluation Protocol}
\label{sec:supp-uq-protocol}

\paragraph{Data.}
All OTC experiments use single-channel $256\times256$ long-wave infrared patches labeled with three classes (clear, thin cloud, cloud).
The segmentation network is trained and validated on a scene-based split of 6{,}025 and 1{,}356 patches.
The remaining 1{,}379 patches are divided into the AL pool (985 patches) and the test pool (394 patches, 14 acquisitions), which share no scene or acquisition.
All uncertainty results in this section are computed on the full AL pool (985 patches, $64.55$\,M labeled pixels); a pixel counts as an error when the predicted class (arg\,max) differs from its label.

\paragraph{Segmentation network.}
The deployed network is a U-Net with a ResNet-34 encoder (24.4\,M parameters), trained with Adam (learning rate $3\cdot10^{-5}$, batch size 64) on a Dice loss with a Hausdorff boundary term.
One forward pass costs 15.46 GFLOPs per patch, counted with PyTorch's \texttt{FlopCounterMode}.

\paragraph{Onboard measurement protocol.}
All costs are measured on an NVIDIA Jetson Xavier NX in its 10\,W four-core power mode (\texttt{MODE\_10W\_4CORE}), with the GPU clock capped at about 800\,MHz (JetPack 5.1.3, CUDA 11.4, TensorRT 8.5.2, PyTorch 2.1).
Patches are processed one at a time.
Each configuration is warmed up on 50 patches and timed for at least 60\,s and at least one full pass over the AL pool; latency is the mean per patch over three repetitions, each in a fresh process.
Latency covers the copy to the GPU, all forward passes, the uncertainty computation and the copy back.
Energy per patch is the mean module input power (\texttt{VDD\_IN}, on-board INA3221 monitor) multiplied by the latency; dynamic energy subtracts the idle power measured before the model is loaded.
Peak memory is the peak of the PyTorch allocator above its pre-load level plus, for TensorRT, the GPU memory the engine allocates itself (weights and working memory, read from the engine).
The method-independent CUDA, TensorRT and cuDNN runtime (about 0.75--1.1\,GiB) is excluded.

\paragraph{Seeds.}
MC dropout and both ETN variants are reported as the mean over seeds 0--2; for MC dropout the standard deviation of pixel AUROC across seeds is at most 1.4 points.

\subsection{Uncertainty Measures and Methods}
\label{sec:supp-uq-measures-methods}

Let $\mathcal{H}(\mathbf{p})=-\sum_c p_c\log p_c$ denote categorical entropy. For methods producing $T$ class distributions through stochastic passes, transformed views, ensemble members or weight samples, we compute
\begin{align}
\bar{\mathbf{p}}_i &= \frac{1}{T}\sum_{t=1}^{T}\mathbf{p}_i^{(t)}, &
H_i &= \mathcal{H}(\bar{\mathbf{p}}_i), &
E_i &= \frac{1}{T}\sum_{t=1}^{T}\mathcal{H}(\mathbf{p}_i^{(t)}), &
I_i &= \max(H_i-E_i,0).
\end{align}
Here, $H_i$ is total predictive entropy, $E_i$ is expected entropy and $I_i$ is their difference, interpreted as epistemic uncertainty. For a single categorical prediction, as in softmax and temperature scaling, $E_i=H_i$ and $I_i=0$; we therefore report only $H_i$.

EDL and ETN instead predict Dirichlet distributions. EDL produces one Dirichlet ($T=1$), whereas ETN produces one per Gamma draw (Eq.~(3) of the main paper). For Dirichlet parameters $\boldsymbol{\alpha}_i^{(t)}$, define $S_i^{(t)}=\sum_c\alpha_{ic}^{(t)}$ and $p_{ic}^{(t)}=\alpha_{ic}^{(t)}/S_i^{(t)}$. Total entropy is again $H_i=\mathcal{H}(\bar{\mathbf{p}}_i)$, but expected entropy is calculated analytically under each Dirichlet:
\begin{equation}
E_i=
\frac{1}{T}\sum_{t=1}^{T}
\left[
\psi(S_i^{(t)}+1)
-\sum_c p_{ic}^{(t)}\psi(\alpha_{ic}^{(t)}+1)
\right],
\end{equation}
where $\psi$ is the digamma function. We then compute $I_i=\max(H_i-E_i,0)$. Unlike a single categorical prediction, a single Dirichlet can therefore yield nonzero epistemic uncertainty.

Patch scores average $u_i$ over the valid pixels of each patch (Eq.~(2) of the main paper). Unless stated otherwise, $u_i=H_i$. Table~\ref{tab:supp-methods} lists every evaluated configuration.

\begin{table}[H]
\centering\small
\caption{Evaluated configurations. ``Fused'' engines run the uncertainty computation inside TensorRT; otherwise it runs in PyTorch on the GPU after the engine. ETN's Gamma draws always run in PyTorch (FP32).}
\label{tab:supp-methods}
\begin{tabular}{@{}lp{0.68\linewidth}@{}}
\toprule
Method & Configuration \\
\midrule
Softmax & One pass of the frozen network; predictive entropy. \\
Temp.\ scaling & One pass; logits divided by $T=2.382$, fitted on the validation split. Same predictions as softmax. \\
EDL & Separate network of the same architecture; softplus outputs offset by one give the Dirichlet parameters. \\
MC dropout & Dropout ($p=0.2$) inserted after the last 1, the last 3 or all 5 decoder blocks; $T\in\{5,10,20,40\}$. The encoder runs once and its features are cached. The main paper uses ``all 5''. \\
TTA & 2 views (identity, horizontal flip), 4 views (adding vertical flip and $180^\circ$ rotation) and the 8 views of the dihedral group; each view is a full forward pass. \\
LL Laplace & Diagonal Gaussian posterior over the final layer (prior hyperparameter 10); 30 sampled layers stacked with the original head as one convolution. Standard and fused engine. \\
Tiny ensemble & 10 sets of BatchNorm parameters on shared convolution weights; the patch is replicated into a batch of 10. Standard and fused engine. \\
ETN-SD (ours) & Lightweight head on the frozen decoder features (2.4\,k parameters); $T\in\{5,8,10,20\}$ Gamma draws. \\
ETN-DD (ours) & Dedicated uncertainty decoder on the frozen encoder (181\,k parameters); $T\in\{5,8,10,20\}$ Gamma draws. \\
\bottomrule
\end{tabular}
\end{table}

\subsection{Complete Pixel- and Patch-Level Results}
\label{sec:supp-uq-results}

Table~\ref{tab:supp-pixel} reports pixel-level error detection for every configuration on the deployment backend (TensorRT FP16); FP16 differs from FP32 by at most 0.33 AUROC points (Sec.~\ref{sec:supp-uq-backends}); PyTorch and TensorRT agree to within 0.1 points for every method except MC dropout, whose PyTorch and TensorRT runs draw different dropout masks (up to 1.9 points).
Patch-level results are in Sec.~\ref{sec:supp-uq-thresholds}.
ETN-DD gives the highest total-entropy AUROC and AUPRC and the lowest AURC at every number of draws.
Averaging over passes changes the prediction for MC dropout, TTA, Laplace and the tiny ensemble; ETN keeps the mIoU and thin-cloud IoU of the frozen network exactly.
For MC dropout, inserting dropout after all five decoder blocks gives the highest AUROC at every number of passes, followed by the last three and the last block (Fig.~\ref{fig:supp-passes}).

{\footnotesize\setlength{\tabcolsep}{4pt}
\begin{longtable}{@{}llrrrrrrr@{}}
\caption{Pixel-level error detection on the AL pool (TensorRT FP16). AUROC with total entropy $H_i$ and with mutual information $I_i$, AUPRC with $H_i$, and area under the risk--coverage curve (AURC, lower is better); all in \%. Bold: best; underlined: second best, excluding the softmax baseline.}
\label{tab:supp-pixel}\\
\toprule
Method & Config. & Passes & AUROC$_H$ & AUROC$_I$ & AUPRC & AURC$\downarrow$ & mIoU & Thin IoU \\
\midrule
\endfirsthead
\toprule
Method & Config. & Passes & AUROC$_H$ & AUROC$_I$ & AUPRC & AURC$\downarrow$ & mIoU & Thin IoU \\
\midrule
\endhead
\bottomrule
\endfoot
Softmax & -- & 1 & 61.9 & -- & 28.1 & 10.62 & 60.5 & 20.6 \\
\midrule
Temp.\ scaling & $T{=}2.382$ & 1 & 61.5 & -- & 27.7 & 10.56 & 60.5 & 20.6 \\
\midrule
EDL & -- & 1 & 76.1 & 70.9 & 36.6 & 4.69 & 59.2 & 14.4 \\
\midrule
MC dropout & $T{=}5$, last 1 & 5 & 65.8 & 64.7 & 28.1 & 8.26 & 60.5 & 20.6 \\
 & $T{=}5$, last 3 & 5 & 72.2 & 71.4 & 32.2 & 6.20 & 60.2 & 20.3 \\
 & $T{=}5$, all 5 & 5 & 74.1 & 73.5 & 33.6 & 5.62 & 60.1 & 20.1 \\
 & $T{=}10$, last 1 & 10 & 68.3 & 68.3 & 30.0 & 7.49 & 60.4 & 20.5 \\
 & $T{=}10$, last 3 & 10 & 74.1 & 73.4 & 34.3 & 5.58 & 60.4 & 20.6 \\
 & $T{=}10$, all 5 & 10 & 75.6 & 75.2 & 35.7 & 5.39 & 60.3 & 20.4 \\
 & $T{=}20$, last 1 & 20 & 70.9 & 71.7 & 31.6 & 6.67 & 60.4 & 20.5 \\
 & $T{=}20$, last 3 & 20 & 76.1 & 75.3 & 36.6 & 5.22 & 60.5 & 20.6 \\
 & $T{=}20$, all 5 & 20 & 77.2 & 76.8 & 37.5 & 5.04 & 60.4 & 20.4 \\
 & $T{=}40$, last 1 & 40 & 72.8 & 74.4 & 33.1 & 6.02 & 60.4 & 20.5 \\
 & $T{=}40$, last 3 & 40 & 77.1 & 76.4 & 37.8 & 5.11 & 60.5 & 20.6 \\
 & $T{=}40$, all 5 & 40 & 78.6 & 78.2 & 38.9 & 4.76 & 60.4 & 20.4 \\
\midrule
TTA & 2 views & 2 & 71.2 & 75.9 & 33.9 & 7.99 & 61.1 & 22.1 \\
 & 4 views & 4 & 74.6 & 77.9 & 34.4 & 6.53 & \underline{61.8} & \underline{23.1} \\
 & 8 views & 8 & 77.3 & 79.6 & 33.5 & 5.30 & \textbf{62.5} & \textbf{23.6} \\
\midrule
LL Laplace & 30 samples & 30 & 77.1 & 71.4 & 36.6 & 4.32 & 60.2 & 17.9 \\
 & 30 samples, fused & 30 & 77.1 & 71.8 & 36.6 & 4.32 & 60.2 & 17.9 \\
\midrule
Tiny ensemble & 10 members & 10 & 83.0 & 81.3 & 41.5 & 4.01 & 52.7 & 8.5 \\
 & 10 members, fused & 10 & 83.0 & 81.3 & 41.5 & 4.01 & 52.7 & 8.5 \\
\midrule
ETN-SD (ours) & $T{=}5$ & 5 & 80.5 & 80.1 & 43.7 & 4.17 & 60.5 & 20.6 \\
 & $T{=}8$ & 8 & 80.9 & 80.5 & 43.8 & 4.08 & 60.5 & 20.6 \\
 & $T{=}10$ & 10 & 81.0 & 80.6 & 43.9 & 4.05 & 60.5 & 20.6 \\
 & $T{=}20$ & 20 & 81.3 & 81.0 & 44.0 & 3.97 & 60.5 & 20.6 \\
\midrule
ETN-DD (ours) & $T{=}5$ & 5 & 87.6 & 87.5 & 51.0 & \textbf{2.99} & 60.5 & 20.6 \\
 & $T{=}8$ & 8 & \underline{87.7} & \underline{87.6} & 51.1 & \textbf{2.99} & 60.5 & 20.6 \\
 & $T{=}10$ & 10 & \underline{87.7} & \underline{87.6} & \underline{51.2} & \underline{3.00} & 60.5 & 20.6 \\
 & $T{=}20$ & 20 & \textbf{87.8} & \textbf{87.7} & \textbf{51.3} & \underline{3.00} & 60.5 & 20.6 \\
\end{longtable}}

\subsection{Calibration Results}
\label{sec:supp-uq-calibration}

\begin{figure}[H]
\centering
\includegraphics[width=0.55\linewidth]{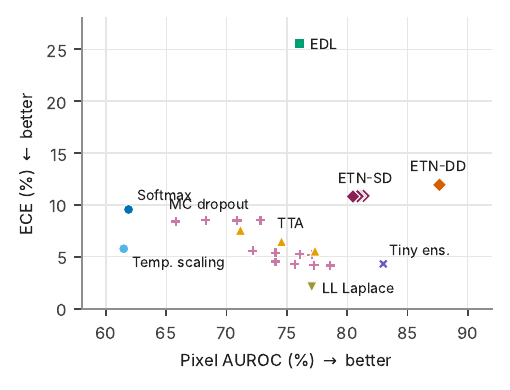}
\caption{Calibration against error detection for every configuration (AL pool, TensorRT FP16). Lower ECE and higher AUROC are better; the two criteria rank the methods differently.}
\label{fig:supp-calib}
\end{figure}

Table~\ref{tab:supp-calib} reports the expected calibration error (ECE) and the negative log-likelihood (NLL) per pixel.
Calibration and error detection rank the methods differently.
Temperature scaling lowers the ECE of softmax from 9.56 to 5.78 at identical predictions, but does not improve error detection (Table~\ref{tab:supp-pixel}).
Last-layer Laplace has the lowest ECE and NLL.
Figure~\ref{fig:supp-calib} places every configuration in the ECE--AUROC plane.
ETN-DD, the best error detector, has an ECE of about 12.0, above that of softmax (9.6); EDL has the highest ECE (25.6).

{\footnotesize
\begin{longtable}{@{}llrrr@{}}
\caption{Calibration on the AL pool (TensorRT FP16). ECE in \%, NLL in nats per pixel; lower is better for both.}
\label{tab:supp-calib}\\
\toprule
Method & Config. & Passes & ECE$\downarrow$ & NLL$\downarrow$ \\
\midrule
\endfirsthead
\toprule
Method & Config. & Passes & ECE$\downarrow$ & NLL$\downarrow$ \\
\midrule
\endhead
\bottomrule
\endfoot
Softmax & -- & 1 & 9.56 & 0.615 \\
\midrule
Temp.\ scaling & $T{=}2.382$ & 1 & 5.78 & 0.409 \\
\midrule
EDL & -- & 1 & 25.57 & 0.540 \\
\midrule
MC dropout & $T{=}5$, last 1 & 5 & 8.41 & 0.534 \\
 & $T{=}5$, last 3 & 5 & 5.57 & 0.437 \\
 & $T{=}5$, all 5 & 5 & 4.54 & 0.414 \\
 & $T{=}10$, last 1 & 10 & 8.52 & 0.519 \\
 & $T{=}10$, last 3 & 10 & 5.39 & 0.407 \\
 & $T{=}10$, all 5 & 10 & 4.29 & 0.386 \\
 & $T{=}20$, last 1 & 20 & 8.51 & 0.504 \\
 & $T{=}20$, last 3 & 20 & 5.26 & 0.387 \\
 & $T{=}20$, all 5 & 20 & 4.19 & 0.372 \\
 & $T{=}40$, last 1 & 40 & 8.52 & 0.496 \\
 & $T{=}40$, last 3 & 40 & 5.20 & 0.378 \\
 & $T{=}40$, all 5 & 40 & \underline{4.15} & \underline{0.363} \\
\midrule
TTA & 2 views & 2 & 7.56 & 0.519 \\
 & 4 views & 4 & 6.47 & 0.470 \\
 & 8 views & 8 & 5.56 & 0.431 \\
\midrule
LL Laplace & 30 samples & 30 & \textbf{2.10} & \textbf{0.337} \\
 & 30 samples, fused & 30 & \textbf{2.10} & \textbf{0.337} \\
\midrule
Tiny ensemble & 10 members & 10 & 4.32 & 0.400 \\
 & 10 members, fused & 10 & 4.32 & 0.400 \\
\midrule
ETN-SD (ours) & $T{=}5$ & 5 & 10.81 & 0.398 \\
 & $T{=}8$ & 8 & 10.84 & 0.397 \\
 & $T{=}10$ & 10 & 10.85 & 0.397 \\
 & $T{=}20$ & 20 & 10.87 & 0.397 \\
\midrule
ETN-DD (ours) & $T{=}5$ & 5 & 11.93 & 0.386 \\
 & $T{=}8$ & 8 & 11.95 & 0.386 \\
 & $T{=}10$ & 10 & 11.96 & 0.386 \\
 & $T{=}20$ & 20 & 11.98 & 0.385 \\
\end{longtable}}

\subsection{Sensitivity to the Patch-Error Threshold}
\label{sec:supp-uq-thresholds}

\begin{figure}[H]
\centering
\includegraphics[width=0.55\linewidth]{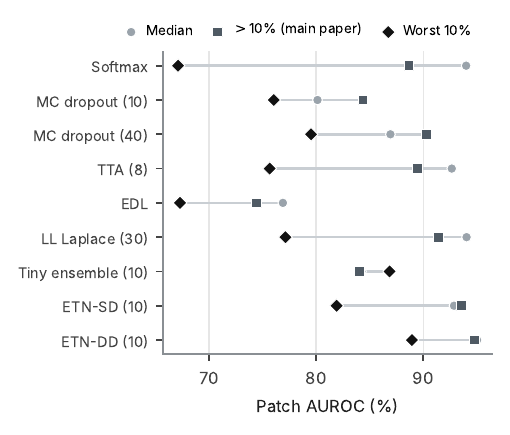}
\caption{Patch-level AUROC under the three definitions of an erroneous patch, for the configurations of Table~2 of the main paper (AL pool, TensorRT FP16).}
\label{fig:supp-patch-rules}
\end{figure}

Patch-level AUROC requires a rule that labels a patch as erroneous.
We report three rules (Table~\ref{tab:supp-patch}):
(i) \emph{median}, a patch is erroneous when its error rate exceeds the median error rate of the pool (492 patches);
(ii) \emph{$>10\%$}, more than 10\% of its pixels are misclassified, the rule of the main paper (288--390 patches, depending on the prediction of each method);
(iii) \emph{worst 10\%}, the 99 patches with the highest error rate.
Under the lenient median rule, cheap methods are competitive: TTA with 2 views (95.4) and softmax (94.0) are on par with ETN-DD (95.0).
As the rule becomes stricter, ETN-DD separates from the other methods and reaches 88.9 under the worst-10\% rule, ahead of the tiny ensemble (86.9) and ETN-SD (81.9).
Figure~\ref{fig:supp-patch-rules} shows the three rules for the configurations of Table~2 of the main paper.
The tiny ensemble is the only one of these methods with a higher AUROC under the worst-10\% rule than under the median rule.

{\footnotesize
\begin{longtable}{@{}llrrrr@{}}
\caption{Patch-level AUROC (\%) of the mean total entropy under three definitions of an erroneous patch (AL pool, TensorRT FP16). Bold: best; underlined: second best, excluding softmax.}
\label{tab:supp-patch}\\
\toprule
Method & Config. & Passes & Median & $>10\%$ & Worst 10\% \\
\midrule
\endfirsthead
\toprule
Method & Config. & Passes & Median & $>10\%$ & Worst 10\% \\
\midrule
\endhead
\bottomrule
\endfoot
Softmax & -- & 1 & 94.0 & 88.7 & 67.1 \\
\midrule
Temp.\ scaling & $T{=}2.382$ & 1 & 65.7 & 66.4 & 50.8 \\
\midrule
EDL & -- & 1 & 76.9 & 74.5 & 67.3 \\
\midrule
MC dropout & $T{=}5$, last 1 & 5 & 78.9 & 78.7 & 65.5 \\
 & $T{=}5$, last 3 & 5 & 76.3 & 79.3 & 70.9 \\
 & $T{=}5$, all 5 & 5 & 77.1 & 81.3 & 73.9 \\
 & $T{=}10$, last 1 & 10 & 81.3 & 80.7 & 67.2 \\
 & $T{=}10$, last 3 & 10 & 79.3 & 82.1 & 73.0 \\
 & $T{=}10$, all 5 & 10 & 80.1 & 84.4 & 76.0 \\
 & $T{=}20$, last 1 & 20 & 84.3 & 84.4 & 68.6 \\
 & $T{=}20$, last 3 & 20 & 82.6 & 86.0 & 76.7 \\
 & $T{=}20$, all 5 & 20 & 84.2 & 88.0 & 77.7 \\
 & $T{=}40$, last 1 & 40 & 87.5 & 87.3 & 70.7 \\
 & $T{=}40$, last 3 & 40 & 85.0 & 88.2 & 78.4 \\
 & $T{=}40$, all 5 & 40 & 86.9 & 90.3 & 79.5 \\
\midrule
TTA & 2 views & 2 & \textbf{95.4} & 90.8 & 73.3 \\
 & 4 views & 4 & 93.9 & 91.4 & 75.9 \\
 & 8 views & 8 & 92.7 & 89.5 & 75.7 \\
\midrule
LL Laplace & 30 samples & 30 & 94.0 & 91.4 & 77.1 \\
 & 30 samples, fused & 30 & 94.0 & 91.4 & 77.1 \\
\midrule
Tiny ensemble & 10 members & 10 & 84.2 & 84.0 & \underline{86.9} \\
 & 10 members, fused & 10 & 84.2 & 84.0 & \underline{86.9} \\
\midrule
ETN-SD (ours) & $T{=}5$ & 5 & 92.9 & \underline{93.6} & 81.9 \\
 & $T{=}8$ & 8 & 92.9 & 93.5 & 81.9 \\
 & $T{=}10$ & 10 & 92.9 & 93.5 & 81.9 \\
 & $T{=}20$ & 20 & 92.9 & 93.5 & 81.9 \\
\midrule
ETN-DD (ours) & $T{=}5$ & 5 & \underline{95.0} & \textbf{94.8} & \textbf{88.9} \\
 & $T{=}8$ & 8 & \underline{95.0} & \textbf{94.8} & \textbf{88.9} \\
 & $T{=}10$ & 10 & \underline{95.0} & \textbf{94.8} & \textbf{88.9} \\
 & $T{=}20$ & 20 & \underline{95.0} & \textbf{94.8} & \textbf{88.9} \\
\end{longtable}}

\subsection{Uncertainty Quality and Cost Across Deployment Backends}
\label{sec:supp-uq-backends}

\begin{figure}[H]
\centering
\includegraphics[width=\linewidth]{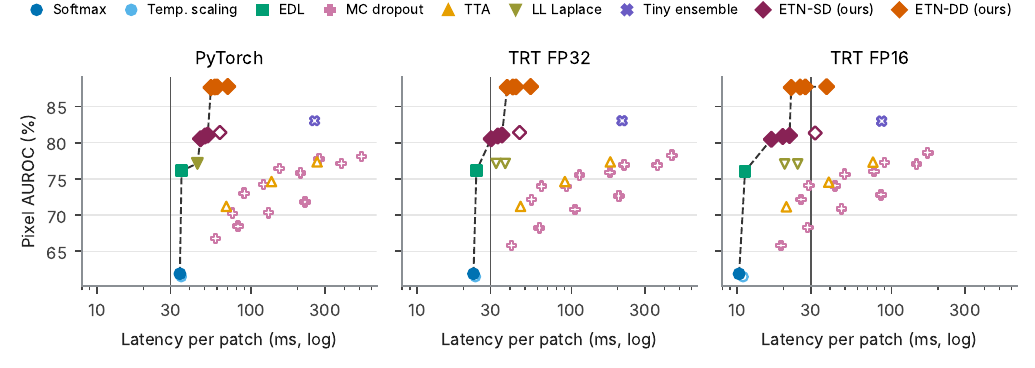}
\caption{Pixel-level AUROC against latency per patch for every configuration on the three backends. The vertical line marks the 30\,ms budget. Filled markers and the dashed line form the Pareto front of each backend; open markers are dominated.}
\label{fig:supp-backends}
\end{figure}

Table~\ref{tab:supp-cost} lists the cost of every configuration on the three backends, and Fig.~\ref{fig:supp-backends} shows the resulting quality--latency fronts.
In PyTorch no configuration meets the 30\,ms budget, including the single-pass softmax (34.5\,ms).
With TensorRT FP32 only the three single-pass methods do (softmax, temperature scaling, EDL).
With FP16, ETN-DD (5--10 draws), ETN-SD (5--10 draws), last-layer Laplace, TTA with 2 views and the cheapest MC dropout configurations ($T=5$, and $T=10$ on the last block) also fit; among these, ETN-DD gives the highest AUROC.
FP16 changes the pixel AUROC by at most 0.33 points and the mIoU by at most 0.13 points relative to FP32 (both for MC dropout); without MC dropout the largest changes are 0.09 and 0.02 points.
Mutual-information and patch-level AUROC shift by at most 0.56 points.
Table~\ref{tab:supp-agree} compares the TensorRT outputs with PyTorch on 50 patches: FP32 reproduces PyTorch up to numerical precision, whereas FP16 changes the predicted class of 0.13\% (frozen network) and 0.39\% (EDL) of the pixels.

{\footnotesize\setlength{\tabcolsep}{3.5pt}
\begin{longtable}{@{}lllrrrrrrc@{}}
\caption{Cost of every configuration on the Jetson Xavier NX. GFLOPs per patch; latency in ms; energy and dynamic energy in mJ per patch; peak memory in MiB (Sec.~\ref{sec:supp-uq-protocol}). AUROC: pixel-level, total entropy (\%). \checkmark: latency within the 30\,ms budget.}
\label{tab:supp-cost}\\
\toprule
Method & Config. & Backend & GFLOPs & Lat. & Energy & Dyn. & Mem. & AUROC & ${\le}30$\,ms \\
\midrule
\endfirsthead
\toprule
Method & Config. & Backend & GFLOPs & Lat. & Energy & Dyn. & Mem. & AUROC & ${\le}30$\,ms \\
\midrule
\endhead
\bottomrule
\endfoot
Softmax & -- & PyTorch & 15.5 & 34.5 & 400 & 253 & 127.6 & 61.9 &  \\
 &  & TRT FP32 & 15.5 & 23.2 & 266 & 168 & 181.1 & 61.9 & \checkmark \\
 &  & TRT FP16 & 15.5 & 10.3 & 104 & 60 & 61.1 & 61.9 & \checkmark \\
\midrule
Temp.\ scaling & $T{=}2.382$ & PyTorch & 15.5 & 35.2 & 404 & 254 & 127.6 & 61.5 &  \\
 &  & TRT FP32 & 15.5 & 23.9 & 270 & 169 & 181.1 & 61.5 & \checkmark \\
 &  & TRT FP16 & 15.5 & 10.9 & 107 & 61 & 61.1 & 61.5 & \checkmark \\
\midrule
EDL & -- & PyTorch & 15.5 & 35.4 & 407 & 256 & 127.6 & 76.1 &  \\
 &  & TRT FP32 & 15.5 & 24.2 & 275 & 172 & 182.7 & 76.1 & \checkmark \\
 &  & TRT FP16 & 15.5 & 11.2 & 111 & 63 & 62.6 & 76.1 & \checkmark \\
\midrule
MC dropout & $T{=}5$, last 1 & PyTorch & 19.4 & 58.6 & 639 & 390 & 127.6 & 66.8 &  \\
 &  & TRT FP32 & 19.4 & 41.0 & 460 & 285 & 237.4 & 65.8 &  \\
 &  & TRT FP16 & 19.4 & 19.2 & 199 & 118 & 91.5 & 65.8 & \checkmark \\
 & $T{=}5$, last 3 & PyTorch & 30.3 & 75.6 & 844 & 522 & 127.6 & 70.3 &  \\
 &  & TRT FP32 & 30.3 & 55.1 & 635 & 400 & 246.9 & 72.1 &  \\
 &  & TRT FP16 & 30.3 & 25.9 & 276 & 166 & 96.5 & 72.2 & \checkmark \\
 & $T{=}5$, all 5 & PyTorch & 40.0 & 90.0 & 1022 & 641 & 127.6 & 73.0 &  \\
 &  & TRT FP32 & 40.0 & 64.2 & 757 & 482 & 251.7 & 74.0 &  \\
 &  & TRT FP16 & 40.0 & 29.1 & 311 & 188 & 98.8 & 74.1 & \checkmark \\
 & $T{=}10$, last 1 & PyTorch & 24.2 & 82.2 & 897 & 548 & 127.6 & 68.5 &  \\
 &  & TRT FP32 & 24.2 & 61.9 & 690 & 426 & 304.9 & 68.2 &  \\
 &  & TRT FP16 & 24.2 & 28.7 & 303 & 181 & 129.1 & 68.3 & \checkmark \\
 & $T{=}10$, last 3 & PyTorch & 48.8 & 119.8 & 1353 & 842 & 127.6 & 74.2 &  \\
 &  & TRT FP32 & 48.8 & 92.7 & 1082 & 689 & 326.9 & 73.9 &  \\
 &  & TRT FP16 & 48.8 & 43.1 & 474 & 291 & 140.3 & 74.1 &  \\
 & $T{=}10$, all 5 & PyTorch & 70.5 & 151.9 & 1753 & 1108 & 127.6 & 76.4 &  \\
 &  & TRT FP32 & 70.5 & 112.8 & 1356 & 874 & 337.3 & 75.5 &  \\
 &  & TRT FP16 & 70.5 & 49.8 & 552 & 341 & 145.3 & 75.6 &  \\
 & $T{=}20$, last 1 & PyTorch & 34.0 & 129.3 & 1414 & 863 & 127.6 & 70.3 &  \\
 &  & TRT FP32 & 34.0 & 105.6 & 1165 & 714 & 441.9 & 70.8 &  \\
 &  & TRT FP16 & 34.0 & 47.5 & 513 & 311 & 206.1 & 70.9 &  \\
 & $T{=}20$, last 3 & PyTorch & 85.7 & 208.3 & 2375 & 1496 & 127.6 & 75.8 &  \\
 &  & TRT FP32 & 85.7 & 177.7 & 2038 & 1275 & 488.9 & 75.9 &  \\
 &  & TRT FP16 & 85.7 & 77.0 & 867 & 539 & 229.8 & 76.1 &  \\
 & $T{=}20$, all 5 & PyTorch & 131.6 & 275.4 & 3213 & 2040 & 127.7 & 77.8 &  \\
 &  & TRT FP32 & 131.6 & 219.8 & 2619 & 1685 & 510.5 & 76.9 &  \\
 &  & TRT FP16 & 131.6 & 89.9 & 1028 & 646 & 240.4 & 77.2 &  \\
 & $T{=}40$, last 1 & PyTorch & 53.4 & 223.2 & 2444 & 1493 & 127.6 & 71.8 &  \\
 &  & TRT FP32 & 53.4 & 203.1 & 2172 & 1306 & 709.8 & 72.6 &  \\
 &  & TRT FP16 & 53.4 & 85.6 & 932 & 569 & 354.1 & 72.8 &  \\
 & $T{=}40$, last 3 & PyTorch & 159.6 & 382.6 & 4417 & 2760 & 127.6 & 77.1 &  \\
 &  & TRT FP32 & 159.6 & 360.1 & 4046 & 2508 & 806.8 & 76.9 &  \\
 &  & TRT FP16 & 159.6 & 145.5 & 1684 & 1067 & 402.7 & 77.1 &  \\
 & $T{=}40$, all 5 & PyTorch & 253.9 & 517.0 & 6122 & 3928 & 127.7 & 78.1 &  \\
 &  & TRT FP32 & 253.9 & 447.7 & 5248 & 3342 & 851.0 & 78.3 &  \\
 &  & TRT FP16 & 253.9 & 171.7 & 2016 & 1288 & 424.7 & 78.6 &  \\
\midrule
TTA & 2 views & PyTorch & 30.9 & 69.0 & 811 & 512 & 131.1 & 71.2 &  \\
 &  & TRT FP32 & 30.9 & 46.9 & 544 & 341 & 184.8 & 71.2 &  \\
 &  & TRT FP16 & 30.9 & 20.8 & 214 & 124 & 64.8 & 71.2 & \checkmark \\
 & 4 views & PyTorch & 61.8 & 135.2 & 1610 & 1023 & 131.1 & 74.6 &  \\
 &  & TRT FP32 & 61.8 & 90.8 & 1071 & 678 & 184.8 & 74.6 &  \\
 &  & TRT FP16 & 61.8 & 39.2 & 413 & 243 & 64.8 & 74.6 &  \\
 & 8 views & PyTorch & 123.7 & 267.0 & 3194 & 2053 & 131.1 & 77.3 &  \\
 &  & TRT FP32 & 123.7 & 178.7 & 2114 & 1354 & 184.8 & 77.3 &  \\
 &  & TRT FP16 & 123.7 & 75.8 & 809 & 488 & 64.8 & 77.3 &  \\
\midrule
LL Laplace & 30 samples & PyTorch & 17.2 & 44.8 & 492 & 312 & 186.3 & 77.1 &  \\
 &  & TRT FP32 & 17.2 & 32.5 & 358 & 228 & 292.8 & 77.1 &  \\
 &  & TRT FP16 & 17.2 & 20.3 & 203 & 121 & 180.8 & 77.1 & \checkmark \\
 & 30 samples, fused & TRT FP32 & 17.3 & 37.3 & 438 & 280 & 249.4 & 77.1 &  \\
 &  & TRT FP16 & 17.3 & 24.7 & 275 & 170 & 133.6 & 77.1 & \checkmark \\
\midrule
Tiny ensemble & 10 members & PyTorch & 154.9 & 257.3 & 3051 & 2018 & 374.8 & 83.0 &  \\
 &  & TRT FP32 & 154.9 & 212.4 & 2754 & 1852 & 352.0 & 83.0 &  \\
 &  & TRT FP16 & 154.9 & 86.2 & 1048 & 682 & 159.4 & 83.0 &  \\
 & 10 members, fused & TRT FP32 & 154.9 & 213.6 & 2766 & 1861 & 335.0 & 83.0 &  \\
 &  & TRT FP16 & 154.9 & 86.5 & 1035 & 668 & 137.6 & 83.0 &  \\
\midrule
ETN-SD (ours) & $T{=}5$ & PyTorch & 15.8 & 46.9 & 507 & 309 & 127.6 & 80.5 &  \\
 &  & TRT FP32 & 15.8 & 30.2 & 342 & 214 & 186.9 & 80.5 &  \\
 &  & TRT FP16 & 15.8 & 16.7 & 171 & 100 & 67.1 & 80.5 & \checkmark \\
 & $T{=}8$ & PyTorch & 15.8 & 50.2 & 542 & 330 & 127.6 & 80.9 &  \\
 &  & TRT FP32 & 15.8 & 33.4 & 377 & 236 & 186.9 & 80.9 &  \\
 &  & TRT FP16 & 15.8 & 19.8 & 205 & 122 & 67.1 & 80.9 & \checkmark \\
 & $T{=}10$ & PyTorch & 15.8 & 52.3 & 565 & 342 & 127.6 & 81.1 &  \\
 &  & TRT FP32 & 15.8 & 35.5 & 401 & 250 & 186.9 & 81.1 &  \\
 &  & TRT FP16 & 15.8 & 21.9 & 228 & 136 & 67.1 & 81.0 & \checkmark \\
 & $T{=}20$ & PyTorch & 15.9 & 62.7 & 680 & 414 & 127.6 & 81.4 &  \\
 &  & TRT FP32 & 15.9 & 46.2 & 518 & 321 & 186.9 & 81.4 &  \\
 &  & TRT FP16 & 15.9 & 32.0 & 342 & 206 & 67.1 & 81.3 &  \\
\midrule
ETN-DD (ours) & $T{=}5$ & PyTorch & 19.2 & 54.8 & 603 & 370 & 233.3 & 87.6 &  \\
 &  & TRT FP32 & 19.2 & 38.4 & 442 & 278 & 197.5 & 87.6 &  \\
 &  & TRT FP16 & 19.2 & 22.4 & 237 & 142 & 72.5 & 87.6 & \checkmark \\
 & $T{=}8$ & PyTorch & 19.2 & 58.0 & 637 & 391 & 233.3 & 87.7 &  \\
 &  & TRT FP32 & 19.2 & 41.6 & 478 & 301 & 197.5 & 87.7 &  \\
 &  & TRT FP16 & 19.2 & 25.6 & 272 & 163 & 72.5 & 87.7 & \checkmark \\
 & $T{=}10$ & PyTorch & 19.3 & 60.2 & 661 & 406 & 233.3 & 87.7 &  \\
 &  & TRT FP32 & 19.3 & 43.8 & 502 & 315 & 197.5 & 87.7 &  \\
 &  & TRT FP16 & 19.3 & 27.7 & 295 & 177 & 72.5 & 87.7 & \checkmark \\
 & $T{=}20$ & PyTorch & 19.3 & 70.4 & 774 & 473 & 233.3 & 87.8 &  \\
 &  & TRT FP32 & 19.3 & 54.5 & 620 & 389 & 197.5 & 87.8 &  \\
 &  & TRT FP16 & 19.3 & 38.0 & 410 & 249 & 72.5 & 87.8 &  \\
\end{longtable}}

\begin{table}[H]
\centering\small
\caption{Agreement of TensorRT with PyTorch on 50 AL-pool patches (3{,}276{,}800 pixels).}
\label{tab:supp-agree}
\begin{tabular}{@{}llrrr@{}}
\toprule
Model & Backend & Max $|\Delta p|$ & Pixels with changed class & Share \\
\midrule
Frozen U-Net & TRT FP32 & 0.00027 & 0 & 0.000\% \\
Frozen U-Net & TRT FP16 & 0.2997 & 4{,}135 & 0.126\% \\
EDL & TRT FP32 & 0.00034 & 11 & 0.0003\% \\
EDL & TRT FP16 & 0.6353 & 12{,}883 & 0.393\% \\
\bottomrule
\end{tabular}
\end{table}

\section{Extended Active Learning Experiments}
\label{sec:supp-al}

\subsection{Selection and Fine-Tuning Protocol}
\label{sec:supp-al-protocol}

\paragraph{Acquisition.}
Each method scores every patch of the AL pool (985 patches) by its mean total entropy at the configuration of Table~4 of the main paper: TTA with 2 and 8 views, MC dropout with 40 passes (all 5 blocks), ETN-SD and ETN-DD with 10 draws, last-layer Laplace with 30 samples, and the tiny ensemble with 10 members.
Budgets of 5, 10, 20 and 30\% correspond to 49, 99, 197 and 296 patches.
Besides top-$k$, we evaluate four selection rules:
\emph{hybrid}, 80\% top-ranked and 20\% random patches;
\emph{top-$k$ per scene}, top-$k$ with a cap on the number of patches per scene;
\emph{top-$k$ $\times$ $P$(thin)}, the score weighted by the predicted thin-cloud probability;
\emph{category-first}, the budget is filled with thin-cloud patches first.
Top-$k$ selects the same patches for every seed, so its standard deviation reflects training noise only.

\paragraph{Fine-tuning.}
The initial network is fine-tuned for 300 steps with Adam and the original loss, a learning rate of $0.33\times3\cdot10^{-5}$ with a cosine schedule to zero, and batches of 64 patches (32 selected, 32 replayed from the training split).
The final weights are kept, without early stopping or checkpoint selection, and the recipe is identical for all methods.
Every configuration is run with five seeds.
Random selection uses the same budget and recipe.

\paragraph{Evaluation.}
All models are evaluated once on the test pool, with confusion matrices pooled over the pixels of each subset.
We report the mean and standard deviation over seeds.
Paired differences to Random and to the initial model come with 95\% intervals from 1{,}000 bootstrap resamples of the 14 test acquisitions; a difference is called significant when its interval excludes zero.

\subsection{Qualitative Changes and Failure Cases}
\label{sec:supp-al-qualitative}

\begin{figure}[!htbp]
\centering
\includegraphics[width=\textwidth]{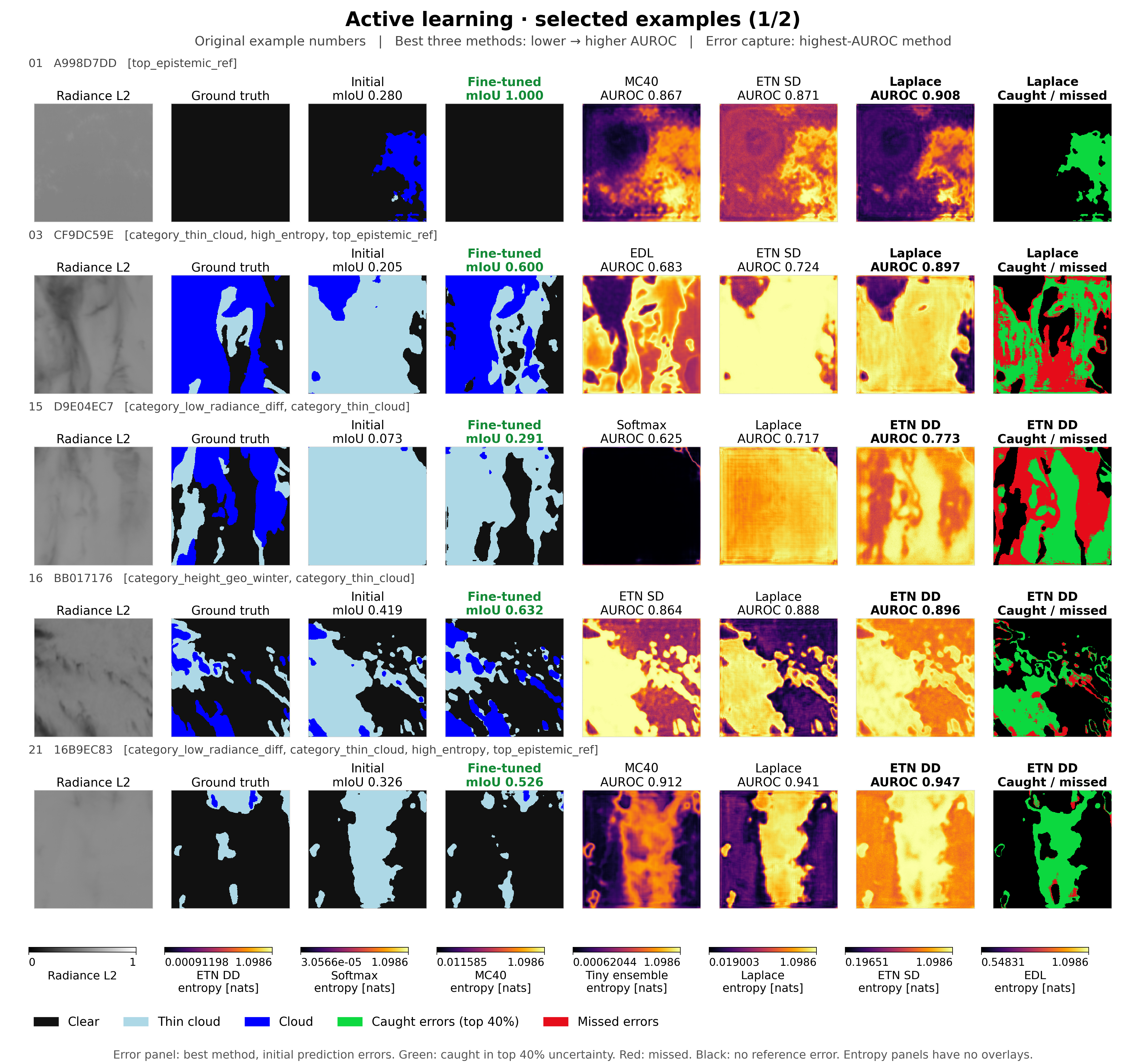}
\caption{\textbf{Illustrative active-learning outcomes: part 1.} Each row shows radiance, ground truth, initial and fine-tuned segmentations, and uncertainty maps from the three methods with the highest per-patch error-detection AUROC, ordered from lower to higher AUROC. Patch mIoU is reported before and after fine-tuning. The final column shows initial prediction errors captured within the most uncertain 40\% of pixels by the highest-AUROC method: green indicates captured errors, red missed errors, and black correct predictions. Each method uses a fixed colour scale across examples.}
\label{fig:supp-al-examples-a}
\end{figure}

\begin{figure}[!htbp]
\centering
\includegraphics[width=\textwidth]{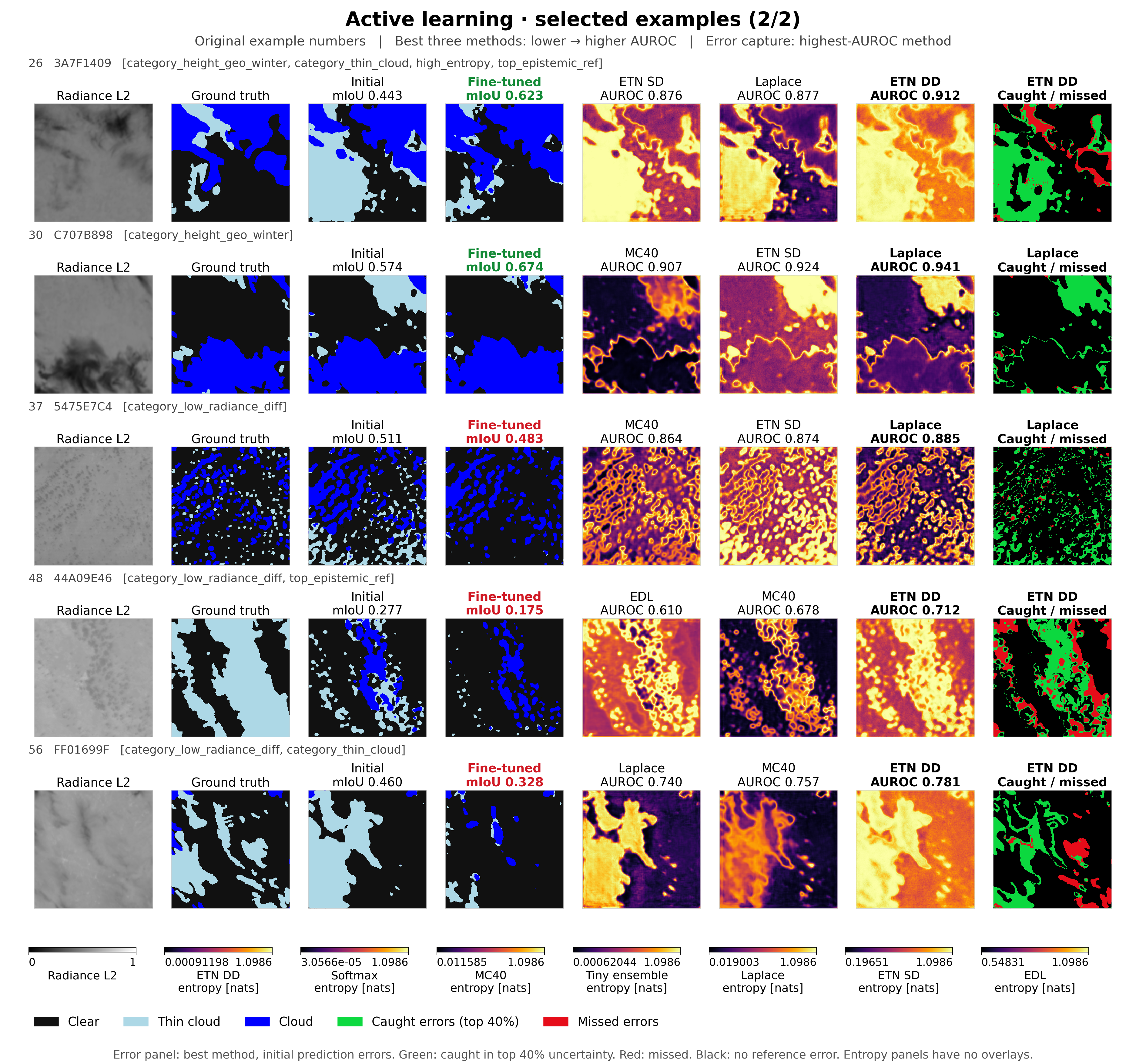}
\caption{\textbf{Illustrative active-learning outcomes: part 2.} Additional examples using the same column order and colour conventions as Fig.~\ref{fig:supp-al-examples-a}, including cases where fine-tuning reduces patch mIoU despite informative uncertainty maps.}
\label{fig:supp-al-examples-b}
\end{figure}

Figures~\ref{fig:supp-al-examples-a} and~\ref{fig:supp-al-examples-b} present illustrative examples spanning large improvements, moderate improvements and unsuccessful fine-tuning outcomes. In successful cases, regions highlighted by uncertainty often correspond to errors corrected after fine-tuning. The unsuccessful examples show that identifying unreliable predictions does not necessarily lead to beneficial updates.

\FloatBarrier
\subsection{Composition of the Selected Samples}
\label{sec:supp-al-selection}

\begin{figure}[H]
\centering
\includegraphics[width=\linewidth]{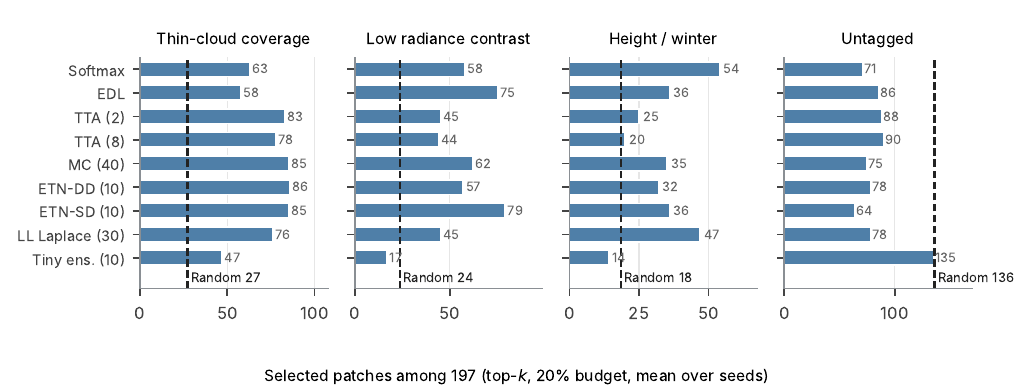}
\caption{Composition of the 197 patches selected by top-$k$ at the 20\% budget, per physical tag, mean over seeds. Dashed line: Random selection. Tags can overlap.}
\label{fig:supp-selection}
\end{figure}

Table~\ref{tab:supp-sel} counts the selected patches per physical tag at the 20\% budget.
A patch can carry several tags, so the tag columns can sum to more than 197; ``Untagged'' counts patches without any tag, including the random control tag, and ``Tagged'' is $197$ minus this number.
Random selection picks 61 tagged patches on average, close to the pool share (296 of 985).
Every top-$k$ ranking except the tiny ensemble picks 107--133 tagged patches; the tiny ensemble (62) is indistinguishable from Random.
Category-first selects all 142 thin-cloud patches of the pool for every method.
Figure~\ref{fig:supp-selection} shows the top-$k$ composition against Random.

{\footnotesize
\begin{longtable}{@{}lrrrrrr@{}}
\caption{Composition of the 197 selected patches (20\% budget), mean over seeds. Thin: high thin-cloud coverage; Low rad.: low cloud--ground radiance contrast; Ht./win.: high elevation or extreme latitude in local winter; Rand.\ tag: random control tag. The last row gives the counts in the whole AL pool.}
\label{tab:supp-sel}\\
\toprule
Method & Thin & Low rad. & Ht./win. & Rand.\ tag & Untagged & Tagged \\
\midrule
\endfirsthead
\toprule
Method & Thin & Low rad. & Ht./win. & Rand.\ tag & Untagged & Tagged \\
\midrule
\endhead
\bottomrule
\endfoot
\multicolumn{7}{l}{\emph{Top-$k$}} \\
Softmax & 63 & 58 & 54 & 26 & 71 & 126 \\
EDL & 58 & 75 & 36 & 15 & 86 & 111 \\
TTA (2) & 83 & 45 & 25 & 17 & 88 & 109 \\
TTA (8) & 78 & 44 & 20 & 21 & 90 & 107 \\
MC (40) & 85 & 62 & 35 & 18 & 75 & 122 \\
ETN-DD (10) & 86 & 57 & 32 & 19 & 78 & 119 \\
ETN-SD (10) & 85 & 79 & 36 & 22 & 64 & 133 \\
LL Laplace (30) & 76 & 45 & 47 & 23 & 78 & 119 \\
Tiny ens.\ (10) & 47 & 17 & 14 & 17 & 135 & 62 \\
\midrule
\multicolumn{7}{l}{\emph{Hybrid}} \\
Softmax & 57 & 51.4 & 43.4 & 27 & 84.2 & 112.8 \\
EDL & 57.8 & 70.4 & 34 & 17.2 & 90.8 & 106.2 \\
TTA (2) & 72.4 & 37.2 & 24.2 & 16.6 & 99.8 & 97.2 \\
TTA (8) & 66.4 & 36.6 & 17.2 & 17.6 & 104 & 93 \\
MC (40) & 82 & 56.8 & 29.6 & 16.8 & 85.4 & 111.6 \\
ETN-DD (10) & 78.8 & 49.8 & 24.8 & 19 & 91.2 & 105.8 \\
ETN-SD (10) & 82 & 69.4 & 31 & 18.4 & 77 & 120 \\
LL Laplace (30) & 69.2 & 37.4 & 40.6 & 21.2 & 90.6 & 106.4 \\
Tiny ens.\ (10) & 41.6 & 17 & 16 & 20.2 & 133.6 & 63.4 \\
\midrule
\multicolumn{7}{l}{\emph{Top-$k$ per scene}} \\
Softmax & 58 & 48 & 47 & 23 & 86 & 111 \\
EDL & 54 & 62 & 37 & 16 & 96 & 101 \\
TTA (2) & 72 & 40 & 29 & 16 & 100 & 97 \\
TTA (8) & 68 & 35 & 22 & 18 & 104 & 93 \\
MC (40) & 76 & 53 & 43 & 18 & 78 & 119 \\
ETN-DD (10) & 74 & 53 & 34 & 20 & 84 & 113 \\
ETN-SD (10) & 75 & 60 & 33 & 21 & 84 & 113 \\
LL Laplace (30) & 68 & 43 & 47 & 24 & 84 & 113 \\
Tiny ens.\ (10) & 50 & 26 & 28 & 20 & 119 & 78 \\
\midrule
\multicolumn{7}{l}{\emph{Top-$k$ $\times$ $P$(thin)}} \\
Softmax & 86 & 70 & 35 & 24 & 62 & 135 \\
EDL & 93 & 71 & 35 & 18 & 65 & 132 \\
TTA (2) & 72 & 51 & 34 & 22 & 82 & 115 \\
TTA (8) & 89 & 58 & 33 & 21 & 72 & 125 \\
MC (40) & 93 & 69 & 34 & 20 & 66 & 131 \\
ETN-DD (10) & 96 & 69 & 35 & 18 & 64 & 133 \\
ETN-SD (10) & 96 & 67 & 34 & 18 & 67 & 130 \\
LL Laplace (30) & 95 & 69 & 34 & 18 & 66 & 131 \\
Tiny ens.\ (10) & 94 & 63 & 34 & 20 & 69 & 128 \\
\midrule
\multicolumn{7}{l}{\emph{Category-first}} \\
Softmax & 142 & 68 & 38 & 19 & 34 & 163 \\
EDL & 142 & 76 & 35 & 20 & 29 & 168 \\
TTA (2) & 142 & 59 & 33 & 17 & 45 & 152 \\
TTA (8) & 142 & 59 & 33 & 18 & 45 & 152 \\
MC (40) & 142 & 59 & 36 & 16 & 41 & 156 \\
ETN-DD (10) & 142 & 61 & 35 & 18 & 40 & 157 \\
ETN-SD (10) & 142 & 70 & 40 & 18 & 31 & 166 \\
LL Laplace (30) & 142 & 58 & 40 & 17 & 38 & 159 \\
Tiny ens.\ (10) & 142 & 53 & 31 & 18 & 49 & 148 \\
\midrule
Random & 27.2 & 23.6 & 18.4 & 20 & 136 & 61 \\
\emph{AL pool (985)} & 142 & 108 & 87 & 86 & 689 & 296 \\
\end{longtable}}

\subsection{Per-Class and Subset-Level Results}
\label{sec:supp-al-subsets}

\begin{figure}[p]
\centering
\includegraphics[width=\linewidth]{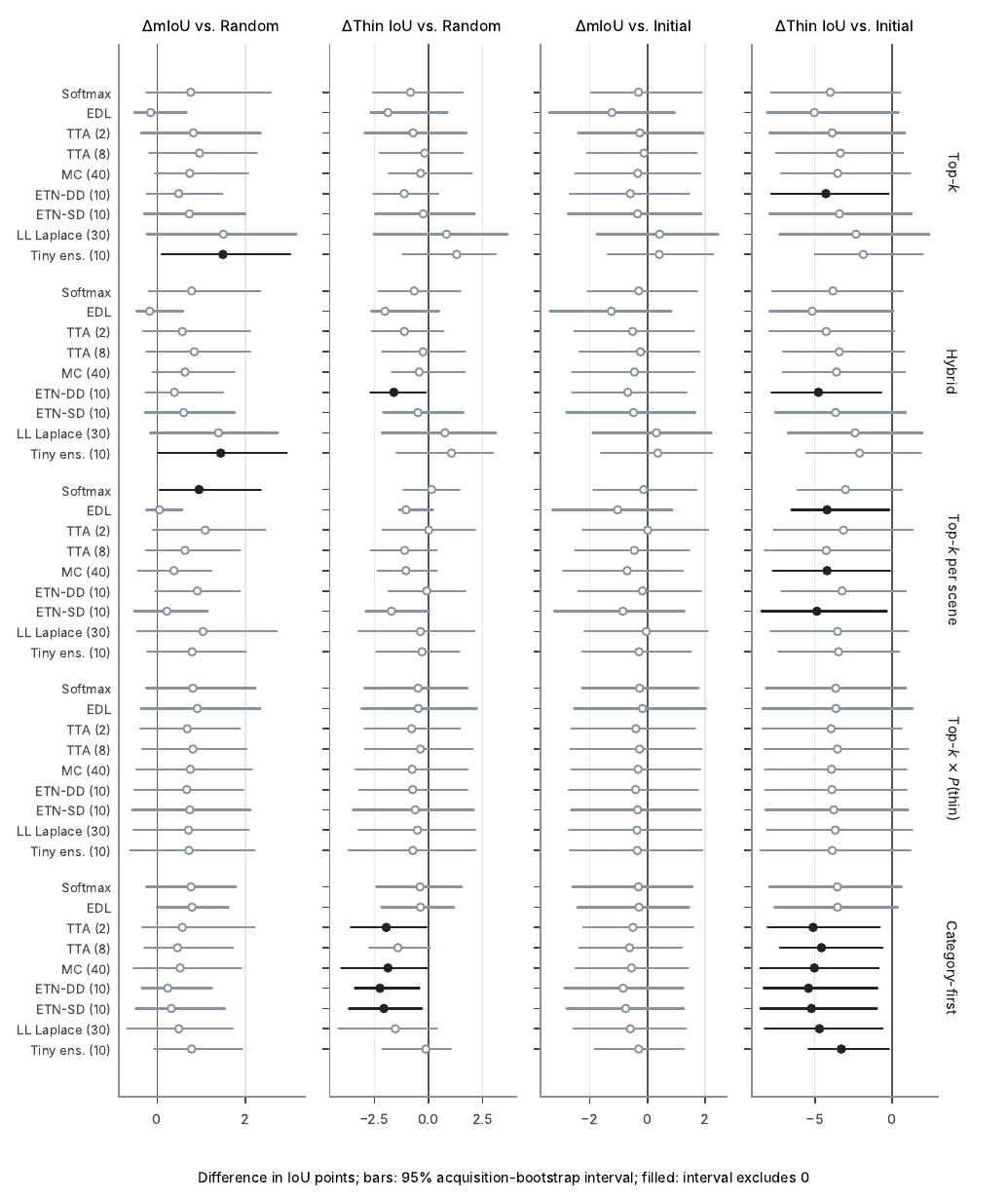}
\caption{Paired differences on the whole test pool at the 20\% budget, for every UQ method and selection rule. Bars: 95\% acquisition-bootstrap intervals; filled markers: the interval excludes zero.}
\label{fig:supp-diffs-all}
\end{figure}

\begin{figure}[p]
\centering
\includegraphics[width=\linewidth]{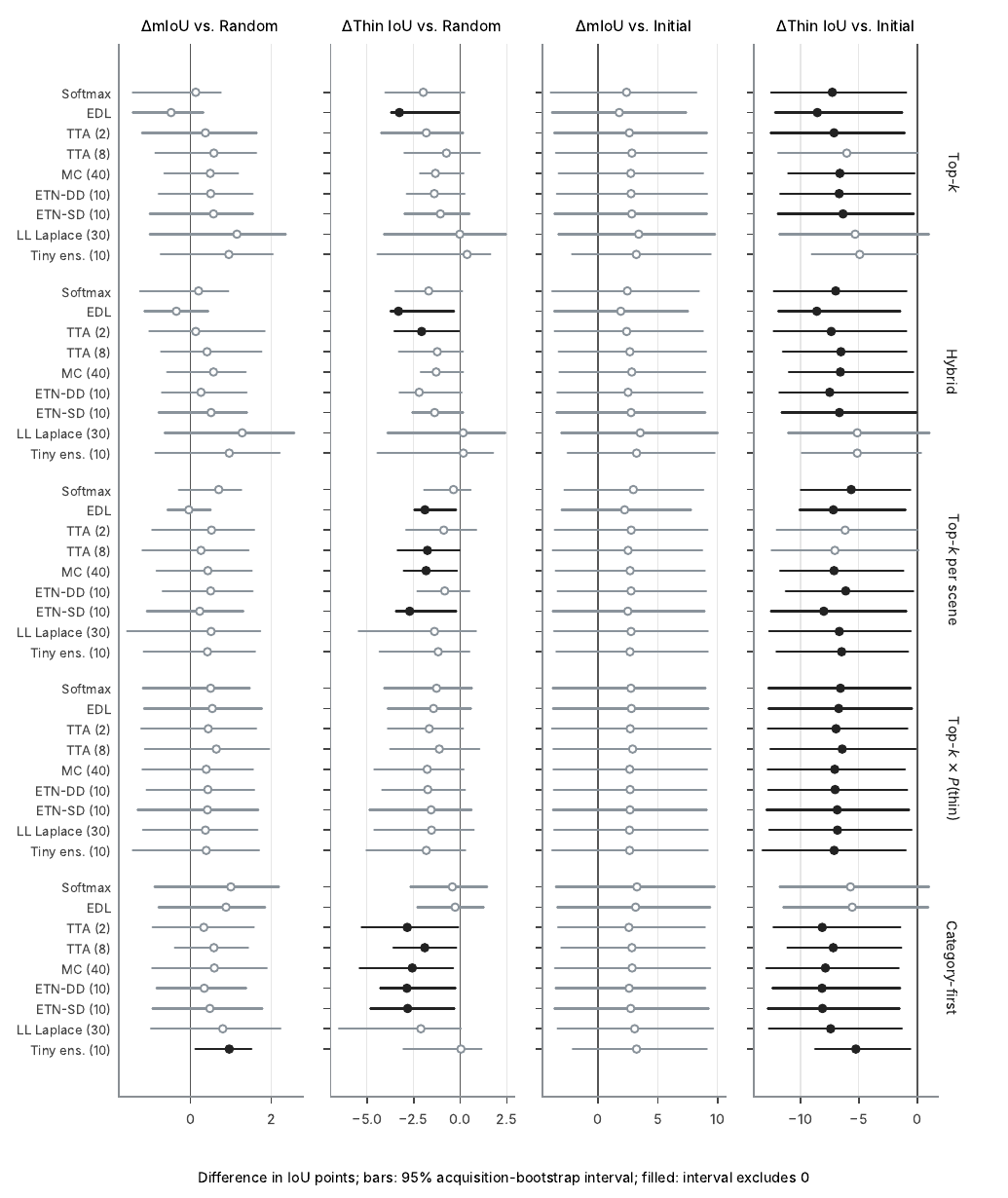}
\caption{Paired differences on the thin-cloud test subset at the 20\% budget, for every UQ method and selection rule. Bars: 95\% acquisition-bootstrap intervals; filled markers: the interval excludes zero.}
\label{fig:supp-diffs-thin}
\end{figure}

Table~\ref{tab:supp-initial} gives the initial model on every test subset.
Tables~\ref{tab:supp-pc-all} and~\ref{tab:supp-pc-thin} report per-class IoU after fine-tuning at the 20\% budget on the whole test pool and on the thin-cloud subset, and Tables~\ref{tab:supp-diff-all} and~\ref{tab:supp-diff-thin} the paired differences with their intervals, which Figs.~\ref{fig:supp-diffs-all} and~\ref{fig:supp-diffs-thin} plot.
On the whole test pool, 3 of the 45 method--rule cells improve mIoU significantly over Random (tiny ensemble with top-$k$ and with hybrid, softmax with top-$k$ per scene), none significantly over the initial model, and none has a significantly lower mIoU than either control.
Thin-cloud IoU falls after fine-tuning: every fine-tuned configuration, Random included, ends below the initial model on the whole test pool (at most 18.6 vs.\ 20.4), and the drop is significant in 12 of 45 cells.
On the thin-cloud subset the drop in thin-cloud IoU relative to the initial model is significant in 36 of 45 cells, whereas subset mIoU is above that of the initial model in every cell because clear and cloud IoU improve.
The height/winter subset contains only 2 of the 14 test acquisitions, so acquisition-bootstrap intervals on this subset are not informative.

\begin{table}[H]
\centering\small
\caption{Initial model on each test subset, IoU (\%).}
\label{tab:supp-initial}
\begin{tabular}{@{}lrrrr@{}}
\toprule
Subset & Clear & Thin & Cloud & mIoU \\
\midrule
Whole test pool & 90.5 & 20.4 & 72.1 & 61.0 \\
Low radiance contrast & 69.0 & 17.1 & 43.4 & 43.2 \\
Height / winter & 75.4 & 18.2 & 78.8 & 57.5 \\
High thin-cloud coverage & 58.5 & 26.0 & 45.8 & 43.4 \\
Random control tag & 91.5 & 9.1 & 62.6 & 54.4 \\
Untagged & 95.8 & 6.1 & 80.3 & 60.7 \\
Top epistemic & 59.5 & 25.4 & 50.3 & 45.1 \\
High entropy & 57.6 & 25.9 & 51.6 & 45.0 \\
Southern hemisphere & 88.2 & 15.7 & 73.6 & 59.2 \\
Northern hemisphere & 91.5 & 23.2 & 71.3 & 62.0 \\
\bottomrule
\end{tabular}
\end{table}

{\footnotesize\setlength{\tabcolsep}{4pt}
\begin{longtable}{@{}llrrrr@{}}
\caption{Per-class IoU (\%) on the whole test pool after fine-tuning at the 20\% budget, mean $\pm$ std over five seeds. Bold: best; underlined: second best among the fine-tuned models.}
\label{tab:supp-pc-all}\\
\toprule
Rule & UQ method & Clear & Thin & Cloud & mIoU \\
\midrule
\endfirsthead
\toprule
Rule & UQ method & Clear & Thin & Cloud & mIoU \\
\midrule
\endhead
\bottomrule
\endfoot
\multicolumn{2}{l}{Initial} & 90.5 & 20.4 & 72.1 & 61.0 \\
\multicolumn{2}{l}{Random} & 91.3\,{\scriptsize$\pm$0.2} & 17.3\,{\scriptsize$\pm$0.9} & 71.3\,{\scriptsize$\pm$1.2} & 60.0\,{\scriptsize$\pm$0.7} \\
\midrule
Top-$k$ & Softmax & 91.8\,{\scriptsize$\pm$0.1} & 16.4\,{\scriptsize$\pm$0.4} & 73.9\,{\scriptsize$\pm$0.3} & 60.7\,{\scriptsize$\pm$0.2} \\
 & EDL & 91.4\,{\scriptsize$\pm$0.2} & 15.4\,{\scriptsize$\pm$0.9} & 72.6\,{\scriptsize$\pm$0.6} & 59.8\,{\scriptsize$\pm$0.4} \\
 & TTA (2) & 92.1\,{\scriptsize$\pm$0.2} & 16.6\,{\scriptsize$\pm$0.5} & 73.7\,{\scriptsize$\pm$0.6} & 60.8\,{\scriptsize$\pm$0.2} \\
 & TTA (8) & 91.9\,{\scriptsize$\pm$0.2} & 17.1\,{\scriptsize$\pm$0.5} & 73.8\,{\scriptsize$\pm$0.3} & 60.9\,{\scriptsize$\pm$0.2} \\
 & MC (40) & 92.0\,{\scriptsize$\pm$0.1} & 16.9\,{\scriptsize$\pm$0.6} & 73.2\,{\scriptsize$\pm$0.4} & 60.7\,{\scriptsize$\pm$0.3} \\
 & ETN-DD (10) & 91.7\,{\scriptsize$\pm$0.1} & 16.1\,{\scriptsize$\pm$0.3} & 73.5\,{\scriptsize$\pm$0.4} & 60.5\,{\scriptsize$\pm$0.2} \\
 & ETN-SD (10) & 91.9\,{\scriptsize$\pm$0.1} & 17.0\,{\scriptsize$\pm$0.9} & 73.2\,{\scriptsize$\pm$0.5} & 60.7\,{\scriptsize$\pm$0.5} \\
 & LL Laplace (30) & \underline{92.2}\,{\scriptsize$\pm$0.0} & 18.1\,{\scriptsize$\pm$0.5} & \underline{74.1}\,{\scriptsize$\pm$0.3} & \textbf{61.5}\,{\scriptsize$\pm$0.2} \\
 & Tiny ens.\ (10) & \textbf{92.4}\,{\scriptsize$\pm$0.1} & \textbf{18.6}\,{\scriptsize$\pm$0.2} & 73.4\,{\scriptsize$\pm$0.3} & \textbf{61.5}\,{\scriptsize$\pm$0.2} \\
\midrule
Hybrid & Softmax & 91.7\,{\scriptsize$\pm$0.1} & 16.6\,{\scriptsize$\pm$0.2} & 73.9\,{\scriptsize$\pm$0.5} & 60.7\,{\scriptsize$\pm$0.2} \\
 & EDL & 91.4\,{\scriptsize$\pm$0.2} & 15.3\,{\scriptsize$\pm$0.6} & 72.7\,{\scriptsize$\pm$0.7} & 59.8\,{\scriptsize$\pm$0.5} \\
 & TTA (2) & 92.0\,{\scriptsize$\pm$0.3} & 16.2\,{\scriptsize$\pm$0.6} & 73.5\,{\scriptsize$\pm$0.8} & 60.5\,{\scriptsize$\pm$0.4} \\
 & TTA (8) & 92.1\,{\scriptsize$\pm$0.2} & 17.0\,{\scriptsize$\pm$0.4} & 73.3\,{\scriptsize$\pm$0.5} & 60.8\,{\scriptsize$\pm$0.4} \\
 & MC (40) & 91.9\,{\scriptsize$\pm$0.2} & 16.8\,{\scriptsize$\pm$0.7} & 73.1\,{\scriptsize$\pm$0.6} & 60.6\,{\scriptsize$\pm$0.5} \\
 & ETN-DD (10) & 91.8\,{\scriptsize$\pm$0.1} & 15.7\,{\scriptsize$\pm$0.6} & 73.6\,{\scriptsize$\pm$0.4} & 60.4\,{\scriptsize$\pm$0.3} \\
 & ETN-SD (10) & 91.9\,{\scriptsize$\pm$0.2} & 16.8\,{\scriptsize$\pm$0.8} & 73.0\,{\scriptsize$\pm$0.8} & 60.6\,{\scriptsize$\pm$0.5} \\
 & LL Laplace (30) & \underline{92.2}\,{\scriptsize$\pm$0.1} & 18.0\,{\scriptsize$\pm$0.4} & 73.8\,{\scriptsize$\pm$0.4} & \underline{61.4}\,{\scriptsize$\pm$0.2} \\
 & Tiny ens.\ (10) & \textbf{92.4}\,{\scriptsize$\pm$0.1} & \underline{18.3}\,{\scriptsize$\pm$0.3} & 73.5\,{\scriptsize$\pm$0.4} & \underline{61.4}\,{\scriptsize$\pm$0.2} \\
\midrule
Top-$k$ per scene & Softmax & 92.0\,{\scriptsize$\pm$0.1} & 17.4\,{\scriptsize$\pm$0.9} & 73.3\,{\scriptsize$\pm$0.4} & 60.9\,{\scriptsize$\pm$0.3} \\
 & EDL & 91.5\,{\scriptsize$\pm$0.1} & 16.2\,{\scriptsize$\pm$0.5} & 72.3\,{\scriptsize$\pm$0.4} & 60.0\,{\scriptsize$\pm$0.2} \\
 & TTA (2) & \underline{92.2}\,{\scriptsize$\pm$0.2} & 17.3\,{\scriptsize$\pm$0.6} & 73.7\,{\scriptsize$\pm$0.4} & 61.1\,{\scriptsize$\pm$0.3} \\
 & TTA (8) & 91.9\,{\scriptsize$\pm$0.1} & 16.2\,{\scriptsize$\pm$0.8} & 73.7\,{\scriptsize$\pm$0.3} & 60.6\,{\scriptsize$\pm$0.4} \\
 & MC (40) & 91.8\,{\scriptsize$\pm$0.1} & 16.2\,{\scriptsize$\pm$0.7} & 73.0\,{\scriptsize$\pm$0.5} & 60.3\,{\scriptsize$\pm$0.3} \\
 & ETN-DD (10) & 92.0\,{\scriptsize$\pm$0.1} & 17.2\,{\scriptsize$\pm$0.7} & 73.4\,{\scriptsize$\pm$0.3} & 60.9\,{\scriptsize$\pm$0.4} \\
 & ETN-SD (10) & 91.9\,{\scriptsize$\pm$0.3} & 15.6\,{\scriptsize$\pm$0.5} & 73.1\,{\scriptsize$\pm$0.5} & 60.2\,{\scriptsize$\pm$0.4} \\
 & LL Laplace (30) & 92.1\,{\scriptsize$\pm$0.1} & 16.9\,{\scriptsize$\pm$0.6} & 74.0\,{\scriptsize$\pm$0.4} & 61.0\,{\scriptsize$\pm$0.3} \\
 & Tiny ens.\ (10) & 92.0\,{\scriptsize$\pm$0.1} & 17.0\,{\scriptsize$\pm$0.8} & 73.2\,{\scriptsize$\pm$0.3} & 60.8\,{\scriptsize$\pm$0.4} \\
\midrule
Top-$k$ $\times$ $P$(thin) & Softmax & 91.8\,{\scriptsize$\pm$0.1} & 16.8\,{\scriptsize$\pm$0.7} & 73.7\,{\scriptsize$\pm$0.6} & 60.8\,{\scriptsize$\pm$0.4} \\
 & EDL & 92.1\,{\scriptsize$\pm$0.1} & 16.8\,{\scriptsize$\pm$0.6} & 73.7\,{\scriptsize$\pm$0.4} & 60.9\,{\scriptsize$\pm$0.4} \\
 & TTA (2) & 91.9\,{\scriptsize$\pm$0.2} & 16.5\,{\scriptsize$\pm$0.3} & 73.5\,{\scriptsize$\pm$0.6} & 60.6\,{\scriptsize$\pm$0.3} \\
 & TTA (8) & 92.0\,{\scriptsize$\pm$0.2} & 16.9\,{\scriptsize$\pm$0.4} & 73.4\,{\scriptsize$\pm$0.6} & 60.8\,{\scriptsize$\pm$0.3} \\
 & MC (40) & 92.0\,{\scriptsize$\pm$0.1} & 16.5\,{\scriptsize$\pm$0.4} & 73.6\,{\scriptsize$\pm$0.5} & 60.7\,{\scriptsize$\pm$0.2} \\
 & ETN-DD (10) & 92.0\,{\scriptsize$\pm$0.2} & 16.5\,{\scriptsize$\pm$0.7} & 73.4\,{\scriptsize$\pm$0.8} & 60.6\,{\scriptsize$\pm$0.5} \\
 & ETN-SD (10) & 92.0\,{\scriptsize$\pm$0.2} & 16.7\,{\scriptsize$\pm$0.8} & 73.4\,{\scriptsize$\pm$0.6} & 60.7\,{\scriptsize$\pm$0.4} \\
 & LL Laplace (30) & 92.0\,{\scriptsize$\pm$0.1} & 16.8\,{\scriptsize$\pm$0.6} & 73.2\,{\scriptsize$\pm$0.3} & 60.7\,{\scriptsize$\pm$0.3} \\
 & Tiny ens.\ (10) & 92.1\,{\scriptsize$\pm$0.0} & 16.6\,{\scriptsize$\pm$0.8} & 73.4\,{\scriptsize$\pm$0.3} & 60.7\,{\scriptsize$\pm$0.2} \\
\midrule
Category-first & Softmax & 91.8\,{\scriptsize$\pm$0.3} & 16.9\,{\scriptsize$\pm$0.5} & 73.5\,{\scriptsize$\pm$0.5} & 60.7\,{\scriptsize$\pm$0.3} \\
 & EDL & 91.8\,{\scriptsize$\pm$0.1} & 16.9\,{\scriptsize$\pm$1.0} & 73.6\,{\scriptsize$\pm$0.3} & 60.8\,{\scriptsize$\pm$0.5} \\
 & TTA (2) & 92.0\,{\scriptsize$\pm$0.1} & 15.3\,{\scriptsize$\pm$1.0} & \textbf{74.2}\,{\scriptsize$\pm$0.4} & 60.5\,{\scriptsize$\pm$0.4} \\
 & TTA (8) & 91.8\,{\scriptsize$\pm$0.1} & 15.9\,{\scriptsize$\pm$1.1} & 73.6\,{\scriptsize$\pm$0.3} & 60.4\,{\scriptsize$\pm$0.4} \\
 & MC (40) & 92.0\,{\scriptsize$\pm$0.1} & 15.4\,{\scriptsize$\pm$0.9} & 74.0\,{\scriptsize$\pm$0.4} & 60.5\,{\scriptsize$\pm$0.4} \\
 & ETN-DD (10) & 91.8\,{\scriptsize$\pm$0.1} & 15.0\,{\scriptsize$\pm$0.6} & 73.8\,{\scriptsize$\pm$0.4} & 60.2\,{\scriptsize$\pm$0.3} \\
 & ETN-SD (10) & 91.9\,{\scriptsize$\pm$0.1} & 15.2\,{\scriptsize$\pm$0.8} & 73.8\,{\scriptsize$\pm$0.5} & 60.3\,{\scriptsize$\pm$0.5} \\
 & LL Laplace (30) & 91.9\,{\scriptsize$\pm$0.2} & 15.7\,{\scriptsize$\pm$0.6} & 73.7\,{\scriptsize$\pm$0.7} & 60.5\,{\scriptsize$\pm$0.4} \\
 & Tiny ens.\ (10) & 91.8\,{\scriptsize$\pm$0.3} & 17.2\,{\scriptsize$\pm$1.4} & 73.3\,{\scriptsize$\pm$0.4} & 60.7\,{\scriptsize$\pm$0.6} \\
\end{longtable}}

{\footnotesize\setlength{\tabcolsep}{4pt}
\begin{longtable}{@{}llrrrr@{}}
\caption{Per-class IoU (\%) on the thin-cloud test subset after fine-tuning at the 20\% budget, mean $\pm$ std over five seeds. Bold: best; underlined: second best among the fine-tuned models.}
\label{tab:supp-pc-thin}\\
\toprule
Rule & UQ method & Clear & Thin & Cloud & mIoU \\
\midrule
\endfirsthead
\toprule
Rule & UQ method & Clear & Thin & Cloud & mIoU \\
\midrule
\endhead
\bottomrule
\endfoot
\multicolumn{2}{l}{Initial} & 58.5 & 26.1 & 45.8 & 43.4 \\
\multicolumn{2}{l}{Random} & 67.7\,{\scriptsize$\pm$0.7} & 20.8\,{\scriptsize$\pm$1.4} & 48.6\,{\scriptsize$\pm$0.9} & 45.7\,{\scriptsize$\pm$0.8} \\
\midrule
Top-$k$ & Softmax & 66.2\,{\scriptsize$\pm$0.3} & 18.8\,{\scriptsize$\pm$0.7} & \underline{52.5}\,{\scriptsize$\pm$0.6} & 45.8\,{\scriptsize$\pm$0.4} \\
 & EDL & 66.5\,{\scriptsize$\pm$0.4} & 17.5\,{\scriptsize$\pm$1.3} & 51.6\,{\scriptsize$\pm$0.3} & 45.2\,{\scriptsize$\pm$0.5} \\
 & TTA (2) & 67.3\,{\scriptsize$\pm$0.2} & 18.9\,{\scriptsize$\pm$0.8} & 51.9\,{\scriptsize$\pm$0.6} & 46.1\,{\scriptsize$\pm$0.3} \\
 & TTA (8) & 67.2\,{\scriptsize$\pm$0.3} & 20.0\,{\scriptsize$\pm$0.8} & 51.6\,{\scriptsize$\pm$0.5} & 46.3\,{\scriptsize$\pm$0.3} \\
 & MC (40) & 67.6\,{\scriptsize$\pm$0.2} & 19.4\,{\scriptsize$\pm$1.0} & 51.5\,{\scriptsize$\pm$0.4} & 46.2\,{\scriptsize$\pm$0.3} \\
 & ETN-DD (10) & 67.8\,{\scriptsize$\pm$0.5} & 19.4\,{\scriptsize$\pm$0.5} & 51.3\,{\scriptsize$\pm$0.5} & 46.2\,{\scriptsize$\pm$0.2} \\
 & ETN-SD (10) & 67.4\,{\scriptsize$\pm$0.4} & 19.7\,{\scriptsize$\pm$1.3} & 51.7\,{\scriptsize$\pm$0.4} & 46.3\,{\scriptsize$\pm$0.3} \\
 & LL Laplace (30) & 67.0\,{\scriptsize$\pm$0.4} & 20.7\,{\scriptsize$\pm$0.8} & \textbf{52.7}\,{\scriptsize$\pm$0.7} & \underline{46.8}\,{\scriptsize$\pm$0.3} \\
 & Tiny ens.\ (10) & \underline{68.2}\,{\scriptsize$\pm$0.3} & \textbf{21.1}\,{\scriptsize$\pm$0.4} & 50.6\,{\scriptsize$\pm$0.8} & 46.6\,{\scriptsize$\pm$0.4} \\
\midrule
Hybrid & Softmax & 66.2\,{\scriptsize$\pm$0.2} & 19.1\,{\scriptsize$\pm$0.2} & 52.4\,{\scriptsize$\pm$0.7} & 45.9\,{\scriptsize$\pm$0.2} \\
 & EDL & 66.8\,{\scriptsize$\pm$0.4} & 17.4\,{\scriptsize$\pm$0.8} & 51.8\,{\scriptsize$\pm$0.2} & 45.3\,{\scriptsize$\pm$0.2} \\
 & TTA (2) & 67.4\,{\scriptsize$\pm$0.2} & 18.7\,{\scriptsize$\pm$0.7} & 51.3\,{\scriptsize$\pm$0.8} & 45.8\,{\scriptsize$\pm$0.3} \\
 & TTA (8) & 67.9\,{\scriptsize$\pm$0.3} & 19.5\,{\scriptsize$\pm$0.6} & 50.9\,{\scriptsize$\pm$0.5} & 46.1\,{\scriptsize$\pm$0.3} \\
 & MC (40) & 67.7\,{\scriptsize$\pm$0.3} & 19.5\,{\scriptsize$\pm$0.9} & 51.6\,{\scriptsize$\pm$0.6} & 46.3\,{\scriptsize$\pm$0.3} \\
 & ETN-DD (10) & 67.9\,{\scriptsize$\pm$0.4} & 18.6\,{\scriptsize$\pm$0.9} & 51.4\,{\scriptsize$\pm$0.3} & 45.9\,{\scriptsize$\pm$0.4} \\
 & ETN-SD (10) & 67.8\,{\scriptsize$\pm$0.2} & 19.4\,{\scriptsize$\pm$1.1} & 51.4\,{\scriptsize$\pm$0.4} & 46.2\,{\scriptsize$\pm$0.5} \\
 & LL Laplace (30) & 67.8\,{\scriptsize$\pm$0.2} & \underline{20.9}\,{\scriptsize$\pm$0.7} & 52.2\,{\scriptsize$\pm$0.5} & \textbf{47.0}\,{\scriptsize$\pm$0.2} \\
 & Tiny ens.\ (10) & 68.1\,{\scriptsize$\pm$0.2} & \underline{20.9}\,{\scriptsize$\pm$0.6} & 50.9\,{\scriptsize$\pm$0.6} & 46.7\,{\scriptsize$\pm$0.4} \\
\midrule
Top-$k$ per scene & Softmax & 67.8\,{\scriptsize$\pm$0.4} & 20.4\,{\scriptsize$\pm$1.5} & 51.0\,{\scriptsize$\pm$0.4} & 46.4\,{\scriptsize$\pm$0.5} \\
 & EDL & 67.4\,{\scriptsize$\pm$0.3} & 18.9\,{\scriptsize$\pm$0.9} & 50.7\,{\scriptsize$\pm$0.4} & 45.6\,{\scriptsize$\pm$0.4} \\
 & TTA (2) & 67.7\,{\scriptsize$\pm$0.1} & 19.9\,{\scriptsize$\pm$0.9} & 51.1\,{\scriptsize$\pm$0.5} & 46.2\,{\scriptsize$\pm$0.3} \\
 & TTA (8) & 67.4\,{\scriptsize$\pm$0.2} & 19.0\,{\scriptsize$\pm$1.2} & 51.4\,{\scriptsize$\pm$0.7} & 46.0\,{\scriptsize$\pm$0.3} \\
 & MC (40) & 67.9\,{\scriptsize$\pm$0.3} & 18.9\,{\scriptsize$\pm$1.1} & 51.5\,{\scriptsize$\pm$0.4} & 46.1\,{\scriptsize$\pm$0.4} \\
 & ETN-DD (10) & 67.6\,{\scriptsize$\pm$0.4} & 19.9\,{\scriptsize$\pm$1.0} & 51.0\,{\scriptsize$\pm$0.3} & 46.2\,{\scriptsize$\pm$0.2} \\
 & ETN-SD (10) & 68.1\,{\scriptsize$\pm$0.3} & 18.1\,{\scriptsize$\pm$0.6} & 51.6\,{\scriptsize$\pm$0.2} & 45.9\,{\scriptsize$\pm$0.2} \\
 & LL Laplace (30) & 67.2\,{\scriptsize$\pm$0.4} & 19.4\,{\scriptsize$\pm$0.9} & 52.0\,{\scriptsize$\pm$0.5} & 46.2\,{\scriptsize$\pm$0.3} \\
 & Tiny ens.\ (10) & 67.6\,{\scriptsize$\pm$0.3} & 19.6\,{\scriptsize$\pm$1.0} & 51.2\,{\scriptsize$\pm$0.4} & 46.1\,{\scriptsize$\pm$0.4} \\
\midrule
Top-$k$ $\times$ $P$(thin) & Softmax & 66.5\,{\scriptsize$\pm$0.5} & 19.5\,{\scriptsize$\pm$0.9} & \underline{52.5}\,{\scriptsize$\pm$0.7} & 46.2\,{\scriptsize$\pm$0.4} \\
 & EDL & 67.3\,{\scriptsize$\pm$0.5} & 19.3\,{\scriptsize$\pm$0.8} & 52.1\,{\scriptsize$\pm$0.5} & 46.2\,{\scriptsize$\pm$0.3} \\
 & TTA (2) & 66.9\,{\scriptsize$\pm$0.3} & 19.1\,{\scriptsize$\pm$0.4} & 52.3\,{\scriptsize$\pm$0.7} & 46.1\,{\scriptsize$\pm$0.2} \\
 & TTA (8) & 67.5\,{\scriptsize$\pm$0.4} & 19.6\,{\scriptsize$\pm$0.5} & 51.8\,{\scriptsize$\pm$0.5} & 46.3\,{\scriptsize$\pm$0.3} \\
 & MC (40) & 67.3\,{\scriptsize$\pm$0.4} & 19.0\,{\scriptsize$\pm$0.7} & 51.9\,{\scriptsize$\pm$0.7} & 46.1\,{\scriptsize$\pm$0.2} \\
 & ETN-DD (10) & 67.2\,{\scriptsize$\pm$0.5} & 19.0\,{\scriptsize$\pm$0.9} & 52.1\,{\scriptsize$\pm$0.9} & 46.1\,{\scriptsize$\pm$0.5} \\
 & ETN-SD (10) & 67.2\,{\scriptsize$\pm$0.7} & 19.2\,{\scriptsize$\pm$1.1} & 51.9\,{\scriptsize$\pm$0.8} & 46.1\,{\scriptsize$\pm$0.4} \\
 & LL Laplace (30) & 67.1\,{\scriptsize$\pm$0.5} & 19.2\,{\scriptsize$\pm$0.9} & 51.8\,{\scriptsize$\pm$0.4} & 46.1\,{\scriptsize$\pm$0.4} \\
 & Tiny ens.\ (10) & 67.2\,{\scriptsize$\pm$0.2} & 18.9\,{\scriptsize$\pm$1.1} & 52.1\,{\scriptsize$\pm$0.7} & 46.1\,{\scriptsize$\pm$0.2} \\
\midrule
Category-first & Softmax & 67.9\,{\scriptsize$\pm$0.2} & 20.3\,{\scriptsize$\pm$0.8} & 51.9\,{\scriptsize$\pm$0.6} & 46.7\,{\scriptsize$\pm$0.4} \\
 & EDL & 67.8\,{\scriptsize$\pm$0.3} & 20.5\,{\scriptsize$\pm$1.3} & 51.4\,{\scriptsize$\pm$0.4} & 46.6\,{\scriptsize$\pm$0.4} \\
 & TTA (2) & 67.8\,{\scriptsize$\pm$0.4} & 17.9\,{\scriptsize$\pm$1.4} & 52.3\,{\scriptsize$\pm$0.4} & 46.0\,{\scriptsize$\pm$0.5} \\
 & TTA (8) & 68.1\,{\scriptsize$\pm$0.2} & 18.9\,{\scriptsize$\pm$1.6} & 51.8\,{\scriptsize$\pm$0.5} & 46.3\,{\scriptsize$\pm$0.4} \\
 & MC (40) & 67.9\,{\scriptsize$\pm$0.3} & 18.2\,{\scriptsize$\pm$1.3} & \textbf{52.7}\,{\scriptsize$\pm$0.5} & 46.3\,{\scriptsize$\pm$0.5} \\
 & ETN-DD (10) & 68.0\,{\scriptsize$\pm$0.2} & 17.9\,{\scriptsize$\pm$0.9} & 52.2\,{\scriptsize$\pm$0.5} & 46.0\,{\scriptsize$\pm$0.3} \\
 & ETN-SD (10) & \underline{68.2}\,{\scriptsize$\pm$0.3} & 17.9\,{\scriptsize$\pm$1.1} & 52.4\,{\scriptsize$\pm$0.5} & 46.2\,{\scriptsize$\pm$0.4} \\
 & LL Laplace (30) & \underline{68.2}\,{\scriptsize$\pm$0.3} & 18.6\,{\scriptsize$\pm$0.7} & \textbf{52.7}\,{\scriptsize$\pm$0.6} & 46.5\,{\scriptsize$\pm$0.4} \\
 & Tiny ens.\ (10) & \textbf{68.4}\,{\scriptsize$\pm$0.4} & 20.8\,{\scriptsize$\pm$1.2} & 50.8\,{\scriptsize$\pm$0.4} & 46.7\,{\scriptsize$\pm$0.3} \\
\end{longtable}}

{\scriptsize\setlength{\tabcolsep}{3pt}
\begin{longtable}{@{}llrrrr@{}}
\caption{Paired differences on the whole test pool at the 20\% budget (IoU points), with 95\% acquisition-bootstrap intervals. \textbf{Bold}$^\dagger$: interval excludes zero.}
\label{tab:supp-diff-all}\\
\toprule
 & & \multicolumn{2}{c}{vs.\ Random} & \multicolumn{2}{c}{vs.\ Initial} \\
\cmidrule(lr){3-4}\cmidrule(l){5-6}
Rule & UQ method & $\Delta$mIoU & $\Delta$Thin IoU & $\Delta$mIoU & $\Delta$Thin IoU \\
\midrule
\endfirsthead
\toprule
Rule & UQ method & $\Delta$mIoU & $\Delta$Thin IoU & $\Delta$mIoU & $\Delta$Thin IoU \\
\midrule
\endhead
\bottomrule
\endfoot
Top-$k$ & Softmax & $+$0.8\,{\scriptsize[$-$0.2, $+$2.6]} & $-$0.8\,{\scriptsize[$-$2.6, $+$1.6]} & $-$0.3\,{\scriptsize[$-$1.9, $+$1.9]} & $-$4.0\,{\scriptsize[$-$7.9, $+$0.5]} \\
 & EDL & $-$0.1\,{\scriptsize[$-$0.5, $+$0.7]} & $-$1.9\,{\scriptsize[$-$2.7, $+$0.9]} & $-$1.2\,{\scriptsize[$-$3.4, $+$0.9]} & $-$5.0\,{\scriptsize[$-$8.1, $+$0.4]} \\
 & TTA (2) & $+$0.8\,{\scriptsize[$-$0.4, $+$2.4]} & $-$0.7\,{\scriptsize[$-$3.0, $+$1.8]} & $-$0.3\,{\scriptsize[$-$2.4, $+$1.9]} & $-$3.9\,{\scriptsize[$-$7.9, $+$0.8]} \\
 & TTA (8) & $+$1.0\,{\scriptsize[$-$0.2, $+$2.3]} & $-$0.2\,{\scriptsize[$-$2.3, $+$1.6]} & $-$0.1\,{\scriptsize[$-$2.1, $+$1.7]} & $-$3.4\,{\scriptsize[$-$7.5, $+$0.7]} \\
 & MC (40) & $+$0.7\,{\scriptsize[$-$0.1, $+$2.1]} & $-$0.4\,{\scriptsize[$-$1.8, $+$2.0]} & $-$0.3\,{\scriptsize[$-$2.5, $+$1.8]} & $-$3.5\,{\scriptsize[$-$7.2, $+$1.2]} \\
 & ETN-DD (10) & $+$0.5\,{\scriptsize[$-$0.2, $+$1.5]} & $-$1.1\,{\scriptsize[$-$2.5, $+$0.5]} & $-$0.6\,{\scriptsize[$-$2.7, $+$1.5]} & \textbf{$-$4.3}\,{\scriptsize[$-$7.8, $-$0.2]}$^\dagger$ \\
 & ETN-SD (10) & $+$0.7\,{\scriptsize[$-$0.3, $+$2.0]} & $-$0.2\,{\scriptsize[$-$2.5, $+$2.1]} & $-$0.3\,{\scriptsize[$-$2.8, $+$1.9]} & $-$3.4\,{\scriptsize[$-$7.9, $+$1.3]} \\
 & LL Laplace (30) & $+$1.5\,{\scriptsize[$-$0.2, $+$3.2]} & $+$0.8\,{\scriptsize[$-$2.5, $+$3.6]} & $+$0.4\,{\scriptsize[$-$1.8, $+$2.5]} & $-$2.3\,{\scriptsize[$-$7.3, $+$2.4]} \\
 & Tiny ens.\ (10) & \textbf{$+$1.5}\,{\scriptsize[$+$0.1, $+$3.0]}$^\dagger$ & $+$1.3\,{\scriptsize[$-$1.2, $+$3.1]} & $+$0.4\,{\scriptsize[$-$1.4, $+$2.3]} & $-$1.9\,{\scriptsize[$-$5.0, $+$2.0]} \\
\midrule
Hybrid & Softmax & $+$0.8\,{\scriptsize[$-$0.2, $+$2.3]} & $-$0.7\,{\scriptsize[$-$2.3, $+$1.5]} & $-$0.3\,{\scriptsize[$-$2.1, $+$1.7]} & $-$3.8\,{\scriptsize[$-$7.8, $+$0.7]} \\
 & EDL & $-$0.2\,{\scriptsize[$-$0.5, $+$0.6]} & $-$2.0\,{\scriptsize[$-$2.6, $+$0.5]} & $-$1.2\,{\scriptsize[$-$3.4, $+$0.8]} & $-$5.2\,{\scriptsize[$-$7.9, $+$0.1]} \\
 & TTA (2) & $+$0.6\,{\scriptsize[$-$0.3, $+$2.1]} & $-$1.1\,{\scriptsize[$-$2.6, $+$0.7]} & $-$0.5\,{\scriptsize[$-$2.5, $+$1.6]} & $-$4.3\,{\scriptsize[$-$8.0, $+$0.1]} \\
 & TTA (8) & $+$0.8\,{\scriptsize[$-$0.2, $+$2.1]} & $-$0.2\,{\scriptsize[$-$2.1, $+$1.7]} & $-$0.2\,{\scriptsize[$-$2.4, $+$1.8]} & $-$3.4\,{\scriptsize[$-$7.1, $+$0.8]} \\
 & MC (40) & $+$0.6\,{\scriptsize[$-$0.1, $+$1.8]} & $-$0.4\,{\scriptsize[$-$1.7, $+$1.7]} & $-$0.4\,{\scriptsize[$-$2.6, $+$1.6]} & $-$3.6\,{\scriptsize[$-$7.1, $+$0.8]} \\
 & ETN-DD (10) & $+$0.4\,{\scriptsize[$-$0.3, $+$1.5]} & \textbf{$-$1.6}\,{\scriptsize[$-$2.7, $-$0.1]}$^\dagger$ & $-$0.7\,{\scriptsize[$-$2.6, $+$1.4]} & \textbf{$-$4.8}\,{\scriptsize[$-$7.8, $-$0.7]}$^\dagger$ \\
 & ETN-SD (10) & $+$0.6\,{\scriptsize[$-$0.3, $+$1.8]} & $-$0.5\,{\scriptsize[$-$2.1, $+$1.6]} & $-$0.5\,{\scriptsize[$-$2.8, $+$1.7]} & $-$3.7\,{\scriptsize[$-$7.6, $+$0.9]} \\
 & LL Laplace (30) & $+$1.4\,{\scriptsize[$-$0.2, $+$2.7]} & $+$0.8\,{\scriptsize[$-$2.2, $+$3.1]} & $+$0.3\,{\scriptsize[$-$1.9, $+$2.2]} & $-$2.4\,{\scriptsize[$-$6.8, $+$2.0]} \\
 & Tiny ens.\ (10) & \textbf{$+$1.4}\,{\scriptsize[$+$0.0, $+$2.9]}$^\dagger$ & $+$1.1\,{\scriptsize[$-$1.5, $+$3.0]} & $+$0.4\,{\scriptsize[$-$1.6, $+$2.2]} & $-$2.1\,{\scriptsize[$-$5.6, $+$1.9]} \\
\midrule
Top-$k$ per scene & Softmax & \textbf{$+$0.9}\,{\scriptsize[$+$0.1, $+$2.4]}$^\dagger$ & $+$0.1\,{\scriptsize[$-$1.2, $+$1.4]} & $-$0.1\,{\scriptsize[$-$1.9, $+$1.7]} & $-$3.0\,{\scriptsize[$-$6.1, $+$0.7]} \\
 & EDL & $+$0.1\,{\scriptsize[$-$0.2, $+$0.6]} & $-$1.0\,{\scriptsize[$-$1.4, $+$0.2]} & $-$1.0\,{\scriptsize[$-$3.3, $+$0.9]} & \textbf{$-$4.2}\,{\scriptsize[$-$6.5, $-$0.2]}$^\dagger$ \\
 & TTA (2) & $+$1.1\,{\scriptsize[$-$0.1, $+$2.5]} & $+$0.0\,{\scriptsize[$-$2.1, $+$2.2]} & $+$0.0\,{\scriptsize[$-$2.2, $+$2.1]} & $-$3.1\,{\scriptsize[$-$7.7, $+$1.4]} \\
 & TTA (8) & $+$0.6\,{\scriptsize[$-$0.3, $+$1.9]} & $-$1.1\,{\scriptsize[$-$2.7, $+$0.4]} & $-$0.4\,{\scriptsize[$-$2.5, $+$1.5]} & $-$4.3\,{\scriptsize[$-$8.2, $+$0.0]} \\
 & MC (40) & $+$0.4\,{\scriptsize[$-$0.4, $+$1.2]} & $-$1.0\,{\scriptsize[$-$2.4, $+$0.4]} & $-$0.7\,{\scriptsize[$-$2.9, $+$1.2]} & \textbf{$-$4.2}\,{\scriptsize[$-$7.7, $-$0.1]}$^\dagger$ \\
 & ETN-DD (10) & $+$0.9\,{\scriptsize[$-$0.1, $+$1.9]} & $-$0.1\,{\scriptsize[$-$1.8, $+$1.7]} & $-$0.2\,{\scriptsize[$-$2.4, $+$1.9]} & $-$3.2\,{\scriptsize[$-$7.2, $+$0.9]} \\
 & ETN-SD (10) & $+$0.2\,{\scriptsize[$-$0.5, $+$1.1]} & $-$1.7\,{\scriptsize[$-$2.9, $+$0.0]} & $-$0.9\,{\scriptsize[$-$3.2, $+$1.3]} & \textbf{$-$4.9}\,{\scriptsize[$-$8.5, $-$0.3]}$^\dagger$ \\
 & LL Laplace (30) & $+$1.0\,{\scriptsize[$-$0.4, $+$2.7]} & $-$0.4\,{\scriptsize[$-$3.2, $+$2.1]} & $-$0.0\,{\scriptsize[$-$2.2, $+$2.1]} & $-$3.5\,{\scriptsize[$-$7.9, $+$1.0]} \\
 & Tiny ens.\ (10) & $+$0.8\,{\scriptsize[$-$0.2, $+$2.0]} & $-$0.3\,{\scriptsize[$-$2.4, $+$1.4]} & $-$0.3\,{\scriptsize[$-$2.3, $+$1.5]} & $-$3.5\,{\scriptsize[$-$7.4, $+$0.5]} \\
\midrule
Top-$k$ $\times$ $P$(thin) & Softmax & $+$0.8\,{\scriptsize[$-$0.2, $+$2.2]} & $-$0.5\,{\scriptsize[$-$3.0, $+$1.8]} & $-$0.3\,{\scriptsize[$-$2.3, $+$1.8]} & $-$3.6\,{\scriptsize[$-$8.2, $+$0.9]} \\
 & EDL & $+$0.9\,{\scriptsize[$-$0.4, $+$2.3]} & $-$0.5\,{\scriptsize[$-$3.1, $+$2.2]} & $-$0.2\,{\scriptsize[$-$2.5, $+$2.0]} & $-$3.6\,{\scriptsize[$-$8.4, $+$1.3]} \\
 & TTA (2) & $+$0.7\,{\scriptsize[$-$0.4, $+$1.9]} & $-$0.8\,{\scriptsize[$-$3.0, $+$1.5]} & $-$0.4\,{\scriptsize[$-$2.6, $+$1.7]} & $-$4.0\,{\scriptsize[$-$8.4, $+$0.6]} \\
 & TTA (8) & $+$0.8\,{\scriptsize[$-$0.3, $+$2.0]} & $-$0.4\,{\scriptsize[$-$2.9, $+$2.1]} & $-$0.3\,{\scriptsize[$-$2.7, $+$1.9]} & $-$3.5\,{\scriptsize[$-$8.3, $+$1.1]} \\
 & MC (40) & $+$0.8\,{\scriptsize[$-$0.5, $+$2.1]} & $-$0.8\,{\scriptsize[$-$3.4, $+$1.8]} & $-$0.3\,{\scriptsize[$-$2.6, $+$1.8]} & $-$3.9\,{\scriptsize[$-$8.2, $+$0.9]} \\
 & ETN-DD (10) & $+$0.7\,{\scriptsize[$-$0.5, $+$2.0]} & $-$0.7\,{\scriptsize[$-$3.2, $+$1.8]} & $-$0.4\,{\scriptsize[$-$2.7, $+$1.8]} & $-$3.9\,{\scriptsize[$-$8.2, $+$0.9]} \\
 & ETN-SD (10) & $+$0.7\,{\scriptsize[$-$0.6, $+$2.1]} & $-$0.6\,{\scriptsize[$-$3.5, $+$2.1]} & $-$0.3\,{\scriptsize[$-$2.6, $+$1.8]} & $-$3.8\,{\scriptsize[$-$8.2, $+$1.0]} \\
 & LL Laplace (30) & $+$0.7\,{\scriptsize[$-$0.5, $+$2.1]} & $-$0.5\,{\scriptsize[$-$3.2, $+$2.2]} & $-$0.4\,{\scriptsize[$-$2.7, $+$1.9]} & $-$3.7\,{\scriptsize[$-$8.1, $+$1.3]} \\
 & Tiny ens.\ (10) & $+$0.7\,{\scriptsize[$-$0.6, $+$2.2]} & $-$0.7\,{\scriptsize[$-$3.7, $+$2.2]} & $-$0.4\,{\scriptsize[$-$2.7, $+$1.9]} & $-$3.9\,{\scriptsize[$-$8.5, $+$1.2]} \\
\midrule
Category-first & Softmax & $+$0.8\,{\scriptsize[$-$0.2, $+$1.8]} & $-$0.4\,{\scriptsize[$-$2.4, $+$1.5]} & $-$0.3\,{\scriptsize[$-$2.6, $+$1.6]} & $-$3.5\,{\scriptsize[$-$8.0, $+$0.6]} \\
 & EDL & $+$0.8\,{\scriptsize[$-$0.0, $+$1.6]} & $-$0.4\,{\scriptsize[$-$2.2, $+$1.2]} & $-$0.3\,{\scriptsize[$-$2.4, $+$1.5]} & $-$3.5\,{\scriptsize[$-$7.6, $+$0.4]} \\
 & TTA (2) & $+$0.6\,{\scriptsize[$-$0.3, $+$2.2]} & \textbf{$-$1.9}\,{\scriptsize[$-$3.6, $-$0.1]}$^\dagger$ & $-$0.5\,{\scriptsize[$-$2.2, $+$1.6]} & \textbf{$-$5.1}\,{\scriptsize[$-$8.1, $-$0.8]}$^\dagger$ \\
 & TTA (8) & $+$0.5\,{\scriptsize[$-$0.3, $+$1.7]} & $-$1.4\,{\scriptsize[$-$2.7, $+$0.1]} & $-$0.6\,{\scriptsize[$-$2.4, $+$1.2]} & \textbf{$-$4.6}\,{\scriptsize[$-$7.3, $-$0.6]}$^\dagger$ \\
 & MC (40) & $+$0.5\,{\scriptsize[$-$0.5, $+$1.9]} & \textbf{$-$1.9}\,{\scriptsize[$-$4.0, $-$0.1]}$^\dagger$ & $-$0.5\,{\scriptsize[$-$2.5, $+$1.4]} & \textbf{$-$5.0}\,{\scriptsize[$-$8.5, $-$0.9]}$^\dagger$ \\
 & ETN-DD (10) & $+$0.2\,{\scriptsize[$-$0.4, $+$1.2]} & \textbf{$-$2.2}\,{\scriptsize[$-$3.4, $-$0.4]}$^\dagger$ & $-$0.8\,{\scriptsize[$-$2.9, $+$1.2]} & \textbf{$-$5.4}\,{\scriptsize[$-$8.3, $-$0.9]}$^\dagger$ \\
 & ETN-SD (10) & $+$0.3\,{\scriptsize[$-$0.5, $+$1.5]} & \textbf{$-$2.1}\,{\scriptsize[$-$3.7, $-$0.3]}$^\dagger$ & $-$0.8\,{\scriptsize[$-$2.8, $+$1.3]} & \textbf{$-$5.2}\,{\scriptsize[$-$8.5, $-$1.0]}$^\dagger$ \\
 & LL Laplace (30) & $+$0.5\,{\scriptsize[$-$0.7, $+$1.7]} & $-$1.5\,{\scriptsize[$-$4.2, $+$0.4]} & $-$0.6\,{\scriptsize[$-$2.6, $+$1.3]} & \textbf{$-$4.7}\,{\scriptsize[$-$8.2, $-$0.6]}$^\dagger$ \\
 & Tiny ens.\ (10) & $+$0.8\,{\scriptsize[$-$0.1, $+$1.9]} & $-$0.1\,{\scriptsize[$-$2.1, $+$1.0]} & $-$0.3\,{\scriptsize[$-$1.8, $+$1.3]} & \textbf{$-$3.3}\,{\scriptsize[$-$5.4, $-$0.2]}$^\dagger$ \\
\end{longtable}}

{\scriptsize\setlength{\tabcolsep}{3pt}
\begin{longtable}{@{}llrrrr@{}}
\caption{Paired differences on the thin-cloud test subset at the 20\% budget (IoU points), with 95\% acquisition-bootstrap intervals. \textbf{Bold}$^\dagger$: interval excludes zero.}
\label{tab:supp-diff-thin}\\
\toprule
 & & \multicolumn{2}{c}{vs.\ Random} & \multicolumn{2}{c}{vs.\ Initial} \\
\cmidrule(lr){3-4}\cmidrule(l){5-6}
Rule & UQ method & $\Delta$mIoU & $\Delta$Thin IoU & $\Delta$mIoU & $\Delta$Thin IoU \\
\midrule
\endfirsthead
\toprule
Rule & UQ method & $\Delta$mIoU & $\Delta$Thin IoU & $\Delta$mIoU & $\Delta$Thin IoU \\
\midrule
\endhead
\bottomrule
\endfoot
Top-$k$ & Softmax & $+$0.1\,{\scriptsize[$-$1.4, $+$0.8]} & $-$2.0\,{\scriptsize[$-$4.0, $+$0.2]} & $+$2.4\,{\scriptsize[$-$4.0, $+$8.2]} & \textbf{$-$7.3}\,{\scriptsize[$-$12.5, $-$0.9]}$^\dagger$ \\
 & EDL & $-$0.5\,{\scriptsize[$-$1.4, $+$0.3]} & \textbf{$-$3.3}\,{\scriptsize[$-$3.7, $-$0.1]}$^\dagger$ & $+$1.8\,{\scriptsize[$-$3.9, $+$7.4]} & \textbf{$-$8.6}\,{\scriptsize[$-$12.2, $-$1.3]}$^\dagger$ \\
 & TTA (2) & $+$0.4\,{\scriptsize[$-$1.2, $+$1.6]} & $-$1.8\,{\scriptsize[$-$4.2, $+$0.2]} & $+$2.6\,{\scriptsize[$-$3.7, $+$9.1]} & \textbf{$-$7.1}\,{\scriptsize[$-$12.6, $-$1.1]}$^\dagger$ \\
 & TTA (8) & $+$0.6\,{\scriptsize[$-$0.9, $+$1.6]} & $-$0.7\,{\scriptsize[$-$3.0, $+$1.1]} & $+$2.8\,{\scriptsize[$-$3.5, $+$9.1]} & $-$6.0\,{\scriptsize[$-$11.9, $+$0.1]} \\
 & MC (40) & $+$0.5\,{\scriptsize[$-$0.7, $+$1.2]} & $-$1.3\,{\scriptsize[$-$2.2, $+$0.2]} & $+$2.7\,{\scriptsize[$-$3.3, $+$8.8]} & \textbf{$-$6.6}\,{\scriptsize[$-$11.1, $-$0.2]}$^\dagger$ \\
 & ETN-DD (10) & $+$0.5\,{\scriptsize[$-$0.8, $+$1.5]} & $-$1.4\,{\scriptsize[$-$2.9, $+$0.2]} & $+$2.8\,{\scriptsize[$-$3.5, $+$9.1]} & \textbf{$-$6.7}\,{\scriptsize[$-$11.7, $-$0.6]}$^\dagger$ \\
 & ETN-SD (10) & $+$0.6\,{\scriptsize[$-$1.0, $+$1.6]} & $-$1.1\,{\scriptsize[$-$3.0, $+$0.5]} & $+$2.8\,{\scriptsize[$-$3.7, $+$9.1]} & \textbf{$-$6.3}\,{\scriptsize[$-$11.9, $-$0.3]}$^\dagger$ \\
 & LL Laplace (30) & $+$1.1\,{\scriptsize[$-$1.0, $+$2.4]} & $-$0.0\,{\scriptsize[$-$4.1, $+$2.5]} & $+$3.4\,{\scriptsize[$-$3.3, $+$9.8]} & $-$5.3\,{\scriptsize[$-$11.8, $+$1.0]} \\
 & Tiny ens.\ (10) & $+$0.9\,{\scriptsize[$-$0.7, $+$2.0]} & $+$0.4\,{\scriptsize[$-$4.4, $+$1.6]} & $+$3.2\,{\scriptsize[$-$2.2, $+$9.4]} & $-$4.9\,{\scriptsize[$-$9.0, $+$0.1]} \\
\midrule
Hybrid & Softmax & $+$0.2\,{\scriptsize[$-$1.2, $+$0.9]} & $-$1.7\,{\scriptsize[$-$3.5, $+$0.1]} & $+$2.5\,{\scriptsize[$-$3.9, $+$8.5]} & \textbf{$-$7.0}\,{\scriptsize[$-$12.3, $-$0.9]}$^\dagger$ \\
 & EDL & $-$0.4\,{\scriptsize[$-$1.1, $+$0.4]} & \textbf{$-$3.3}\,{\scriptsize[$-$3.7, $-$0.3]}$^\dagger$ & $+$1.9\,{\scriptsize[$-$3.7, $+$7.5]} & \textbf{$-$8.6}\,{\scriptsize[$-$11.9, $-$1.4]}$^\dagger$ \\
 & TTA (2) & $+$0.1\,{\scriptsize[$-$1.0, $+$1.8]} & \textbf{$-$2.1}\,{\scriptsize[$-$3.5, $-$0.1]}$^\dagger$ & $+$2.4\,{\scriptsize[$-$3.6, $+$8.8]} & \textbf{$-$7.4}\,{\scriptsize[$-$12.3, $-$0.9]}$^\dagger$ \\
 & TTA (8) & $+$0.4\,{\scriptsize[$-$0.7, $+$1.8]} & $-$1.2\,{\scriptsize[$-$3.3, $+$0.1]} & $+$2.7\,{\scriptsize[$-$3.3, $+$9.0]} & \textbf{$-$6.5}\,{\scriptsize[$-$11.5, $-$0.9]}$^\dagger$ \\
 & MC (40) & $+$0.6\,{\scriptsize[$-$0.6, $+$1.4]} & $-$1.3\,{\scriptsize[$-$2.1, $+$0.2]} & $+$2.8\,{\scriptsize[$-$3.2, $+$9.0]} & \textbf{$-$6.6}\,{\scriptsize[$-$11.0, $-$0.3]}$^\dagger$ \\
 & ETN-DD (10) & $+$0.3\,{\scriptsize[$-$0.7, $+$1.4]} & $-$2.2\,{\scriptsize[$-$3.3, $+$0.1]} & $+$2.5\,{\scriptsize[$-$3.4, $+$8.8]} & \textbf{$-$7.5}\,{\scriptsize[$-$11.8, $-$0.8]}$^\dagger$ \\
 & ETN-SD (10) & $+$0.5\,{\scriptsize[$-$0.8, $+$1.4]} & $-$1.4\,{\scriptsize[$-$2.6, $+$0.2]} & $+$2.8\,{\scriptsize[$-$3.5, $+$9.0]} & \textbf{$-$6.7}\,{\scriptsize[$-$11.6, $-$0.1]}$^\dagger$ \\
 & LL Laplace (30) & $+$1.3\,{\scriptsize[$-$0.6, $+$2.6]} & $+$0.2\,{\scriptsize[$-$3.9, $+$2.4]} & $+$3.5\,{\scriptsize[$-$3.1, $+$10.0]} & $-$5.1\,{\scriptsize[$-$11.1, $+$1.1]} \\
 & Tiny ens.\ (10) & $+$1.0\,{\scriptsize[$-$0.9, $+$2.2]} & $+$0.2\,{\scriptsize[$-$4.4, $+$1.8]} & $+$3.2\,{\scriptsize[$-$2.6, $+$9.8]} & $-$5.1\,{\scriptsize[$-$9.9, $+$0.3]} \\
\midrule
Top-$k$ per scene & Softmax & $+$0.7\,{\scriptsize[$-$0.3, $+$1.3]} & $-$0.4\,{\scriptsize[$-$1.9, $+$0.6]} & $+$2.9\,{\scriptsize[$-$2.8, $+$8.8]} & \textbf{$-$5.7}\,{\scriptsize[$-$10.0, $-$0.6]}$^\dagger$ \\
 & EDL & $-$0.0\,{\scriptsize[$-$0.6, $+$0.5]} & \textbf{$-$1.9}\,{\scriptsize[$-$2.5, $-$0.2]}$^\dagger$ & $+$2.2\,{\scriptsize[$-$3.1, $+$7.8]} & \textbf{$-$7.2}\,{\scriptsize[$-$10.1, $-$1.0]}$^\dagger$ \\
 & TTA (2) & $+$0.5\,{\scriptsize[$-$0.9, $+$1.6]} & $-$0.9\,{\scriptsize[$-$2.9, $+$0.9]} & $+$2.8\,{\scriptsize[$-$3.6, $+$9.2]} & $-$6.2\,{\scriptsize[$-$12.0, $+$0.0]} \\
 & TTA (8) & $+$0.3\,{\scriptsize[$-$1.2, $+$1.4]} & \textbf{$-$1.8}\,{\scriptsize[$-$3.4, $-$0.0]}$^\dagger$ & $+$2.5\,{\scriptsize[$-$3.8, $+$8.7]} & $-$7.0\,{\scriptsize[$-$12.5, $+$0.1]} \\
 & MC (40) & $+$0.4\,{\scriptsize[$-$0.8, $+$1.5]} & \textbf{$-$1.8}\,{\scriptsize[$-$3.0, $-$0.2]}$^\dagger$ & $+$2.7\,{\scriptsize[$-$3.6, $+$8.9]} & \textbf{$-$7.1}\,{\scriptsize[$-$11.8, $-$1.2]}$^\dagger$ \\
 & ETN-DD (10) & $+$0.5\,{\scriptsize[$-$0.7, $+$1.5]} & $-$0.8\,{\scriptsize[$-$2.3, $+$0.5]} & $+$2.8\,{\scriptsize[$-$3.4, $+$9.0]} & \textbf{$-$6.1}\,{\scriptsize[$-$11.3, $-$0.3]}$^\dagger$ \\
 & ETN-SD (10) & $+$0.2\,{\scriptsize[$-$1.1, $+$1.3]} & \textbf{$-$2.7}\,{\scriptsize[$-$3.5, $-$0.2]}$^\dagger$ & $+$2.5\,{\scriptsize[$-$3.8, $+$8.9]} & \textbf{$-$8.0}\,{\scriptsize[$-$12.5, $-$0.9]}$^\dagger$ \\
 & LL Laplace (30) & $+$0.5\,{\scriptsize[$-$1.6, $+$1.7]} & $-$1.4\,{\scriptsize[$-$5.5, $+$0.9]} & $+$2.8\,{\scriptsize[$-$3.7, $+$9.2]} & \textbf{$-$6.7}\,{\scriptsize[$-$12.7, $-$0.5]}$^\dagger$ \\
 & Tiny ens.\ (10) & $+$0.4\,{\scriptsize[$-$1.2, $+$1.6]} & $-$1.2\,{\scriptsize[$-$4.3, $+$0.5]} & $+$2.7\,{\scriptsize[$-$3.5, $+$9.2]} & \textbf{$-$6.5}\,{\scriptsize[$-$12.1, $-$0.8]}$^\dagger$ \\
\midrule
Top-$k$ $\times$ $P$(thin) & Softmax & $+$0.5\,{\scriptsize[$-$1.2, $+$1.5]} & $-$1.3\,{\scriptsize[$-$4.1, $+$0.6]} & $+$2.8\,{\scriptsize[$-$3.8, $+$9.0]} & \textbf{$-$6.6}\,{\scriptsize[$-$12.8, $-$0.5]}$^\dagger$ \\
 & EDL & $+$0.5\,{\scriptsize[$-$1.1, $+$1.8]} & $-$1.4\,{\scriptsize[$-$3.9, $+$0.6]} & $+$2.8\,{\scriptsize[$-$3.8, $+$9.2]} & \textbf{$-$6.7}\,{\scriptsize[$-$12.7, $-$0.4]}$^\dagger$ \\
 & TTA (2) & $+$0.4\,{\scriptsize[$-$1.2, $+$1.6]} & $-$1.7\,{\scriptsize[$-$3.9, $+$0.2]} & $+$2.7\,{\scriptsize[$-$3.9, $+$9.1]} & \textbf{$-$7.0}\,{\scriptsize[$-$12.8, $-$0.8]}$^\dagger$ \\
 & TTA (8) & $+$0.6\,{\scriptsize[$-$1.1, $+$1.9]} & $-$1.1\,{\scriptsize[$-$3.8, $+$1.0]} & $+$2.9\,{\scriptsize[$-$3.8, $+$9.4]} & \textbf{$-$6.4}\,{\scriptsize[$-$12.6, $-$0.1]}$^\dagger$ \\
 & MC (40) & $+$0.4\,{\scriptsize[$-$1.2, $+$1.6]} & $-$1.8\,{\scriptsize[$-$4.6, $+$0.2]} & $+$2.6\,{\scriptsize[$-$3.8, $+$9.1]} & \textbf{$-$7.1}\,{\scriptsize[$-$12.8, $-$1.0]}$^\dagger$ \\
 & ETN-DD (10) & $+$0.4\,{\scriptsize[$-$1.1, $+$1.6]} & $-$1.7\,{\scriptsize[$-$4.2, $+$0.3]} & $+$2.7\,{\scriptsize[$-$3.7, $+$9.1]} & \textbf{$-$7.0}\,{\scriptsize[$-$12.8, $-$0.9]}$^\dagger$ \\
 & ETN-SD (10) & $+$0.4\,{\scriptsize[$-$1.3, $+$1.7]} & $-$1.6\,{\scriptsize[$-$4.9, $+$0.6]} & $+$2.7\,{\scriptsize[$-$3.8, $+$9.1]} & \textbf{$-$6.9}\,{\scriptsize[$-$12.9, $-$0.7]}$^\dagger$ \\
 & LL Laplace (30) & $+$0.4\,{\scriptsize[$-$1.2, $+$1.7]} & $-$1.5\,{\scriptsize[$-$4.6, $+$0.7]} & $+$2.6\,{\scriptsize[$-$3.7, $+$9.2]} & \textbf{$-$6.8}\,{\scriptsize[$-$12.7, $-$0.5]}$^\dagger$ \\
 & Tiny ens.\ (10) & $+$0.4\,{\scriptsize[$-$1.4, $+$1.7]} & $-$1.8\,{\scriptsize[$-$5.0, $+$0.3]} & $+$2.6\,{\scriptsize[$-$3.9, $+$9.2]} & \textbf{$-$7.1}\,{\scriptsize[$-$13.3, $-$1.0]}$^\dagger$ \\
\midrule
Category-first & Softmax & $+$1.0\,{\scriptsize[$-$0.9, $+$2.2]} & $-$0.4\,{\scriptsize[$-$2.7, $+$1.5]} & $+$3.2\,{\scriptsize[$-$3.5, $+$9.8]} & $-$5.7\,{\scriptsize[$-$11.8, $+$1.0]} \\
 & EDL & $+$0.9\,{\scriptsize[$-$0.8, $+$1.8]} & $-$0.3\,{\scriptsize[$-$2.3, $+$1.3]} & $+$3.1\,{\scriptsize[$-$3.4, $+$9.4]} & $-$5.6\,{\scriptsize[$-$11.5, $+$1.0]} \\
 & TTA (2) & $+$0.3\,{\scriptsize[$-$0.9, $+$1.6]} & \textbf{$-$2.8}\,{\scriptsize[$-$5.3, $-$0.1]}$^\dagger$ & $+$2.6\,{\scriptsize[$-$3.4, $+$8.9]} & \textbf{$-$8.1}\,{\scriptsize[$-$12.3, $-$1.4]}$^\dagger$ \\
 & TTA (8) & $+$0.6\,{\scriptsize[$-$0.4, $+$1.4]} & \textbf{$-$1.9}\,{\scriptsize[$-$3.6, $-$0.2]}$^\dagger$ & $+$2.8\,{\scriptsize[$-$3.1, $+$8.9]} & \textbf{$-$7.2}\,{\scriptsize[$-$11.1, $-$1.4]}$^\dagger$ \\
 & MC (40) & $+$0.6\,{\scriptsize[$-$0.9, $+$1.9]} & \textbf{$-$2.6}\,{\scriptsize[$-$5.4, $-$0.4]}$^\dagger$ & $+$2.9\,{\scriptsize[$-$3.6, $+$9.4]} & \textbf{$-$7.9}\,{\scriptsize[$-$12.9, $-$1.6]}$^\dagger$ \\
 & ETN-DD (10) & $+$0.3\,{\scriptsize[$-$0.8, $+$1.4]} & \textbf{$-$2.9}\,{\scriptsize[$-$4.3, $-$0.2]}$^\dagger$ & $+$2.6\,{\scriptsize[$-$3.6, $+$9.0]} & \textbf{$-$8.2}\,{\scriptsize[$-$12.4, $-$1.5]}$^\dagger$ \\
 & ETN-SD (10) & $+$0.5\,{\scriptsize[$-$0.9, $+$1.8]} & \textbf{$-$2.8}\,{\scriptsize[$-$4.8, $-$0.3]}$^\dagger$ & $+$2.7\,{\scriptsize[$-$3.7, $+$9.3]} & \textbf{$-$8.1}\,{\scriptsize[$-$12.8, $-$1.5]}$^\dagger$ \\
 & LL Laplace (30) & $+$0.8\,{\scriptsize[$-$1.0, $+$2.2]} & $-$2.1\,{\scriptsize[$-$6.5, $+$0.0]} & $+$3.1\,{\scriptsize[$-$3.4, $+$9.6]} & \textbf{$-$7.4}\,{\scriptsize[$-$12.7, $-$1.3]}$^\dagger$ \\
 & Tiny ens.\ (10) & \textbf{$+$1.0}\,{\scriptsize[$+$0.1, $+$1.5]}$^\dagger$ & $+$0.0\,{\scriptsize[$-$3.0, $+$1.1]} & $+$3.2\,{\scriptsize[$-$2.1, $+$9.1]} & \textbf{$-$5.2}\,{\scriptsize[$-$8.8, $-$0.6]}$^\dagger$ \\
\end{longtable}}

\clearpage

\appendix

\renewcommand*{\theHsection}{uqappendix.\Alph{section}}

\section{Definitions and Computation of Error-Detection AUROC}
\label{sec:supp-auroc}

All AUROCs described here evaluate whether uncertainty distinguishes incorrect predictions from correct predictions. They do not measure discrimination between segmentation classes. The variants below differ in the uncertainty score, the evaluated population, or the predictions whose errors define the positive class.

\paragraph{Common calculation.}
Let $u_i^g$ denote the uncertainty assigned by method $g$ to pixel $i$. Given an error set $\mathcal{E}$ and a correct-prediction set $\mathcal{R}$, we calculate
\begin{equation}
\mathcal{A}(u^g;\mathcal{E},\mathcal{R})
=
\frac{\displaystyle\sum_{i\in\mathcal{E}}\sum_{j\in\mathcal{R}}
\left[
\mathbb{1}(u_i^g>u_j^g)
+\tfrac12\mathbb{1}(u_i^g=u_j^g)
\right]}
{|\mathcal{E}|\,|\mathcal{R}|}.
\label{eq:supp-auroc-pairs}
\end{equation}
Thus, AUROC measures how often an incorrect pixel receives higher uncertainty than a correct pixel, with half credit for ties. A value of 0.5 indicates chance ranking and 1 indicates perfect separation. AUROC is undefined if either group is empty. An AUROC of 87.7\% therefore describes correctly ordered error--correct pairs, not the percentage of errors detected at a particular operating threshold.

\paragraph{Overall pixel-level AUROC.}
Each method is evaluated against its own segmentation errors over all valid pixels $\mathcal{V}$:
\begin{equation}
\begin{aligned}
\mathcal{E}_g &= \{i\in\mathcal{V}:\hat y_i^g\neq y_i\},\\
\mathcal{R}_g &= \{i\in\mathcal{V}:\hat y_i^g=y_i\},\\
\mathrm{AUROC}_{\mathrm{overall}}(g)
&= \mathcal{A}(u^g;\mathcal{E}_g,\mathcal{R}_g).
\end{aligned}
\end{equation}
Ignored labels are excluded, and pixels are pooled across evaluation images rather than averaging per-image AUROCs. Methods that change segmentation predictions can therefore have different error sets. Unless otherwise specified, the uncertainty score is total predictive entropy,
$u_i^g=H_i^g=-\sum_c\bar p_{ic}^g\log\bar p_{ic}^g$.


This definition is used in the \emph{DD overall} and \emph{Best other overall (method)} columns of Table~\ref{tab:supp_confident_entropy}, and the \emph{Overall AUROC} columns of Table~\ref{tab:supp_kvasir_loss_uq}. In Table~\ref{tab:supp_kvasir_loss_uq}, the same EDL checkpoint is reused for the CE and Dice comparisons within each dataset, so its overall AUROC is unchanged.

\paragraph{ETN ablations: $\mathrm{AUROC}_{H}$ and $\mathrm{AUROC}_{I}$.}
These are overall pixel-level error-detection AUROCs using two different uncertainty scores: total entropy $H$ and epistemic uncertainty $I$. For a fixed execution backend, both ETN variants preserve the baseline predictions $f$, so their error sets remain identical across variants and Gamma draw counts:
\begin{equation}
\begin{aligned}
\mathrm{AUROC}_{H}(g)
&= \mathcal{A}(H^g;\mathcal{E}_f,\mathcal{R}_f),\\
\mathrm{AUROC}_{I}(g)
&= \mathcal{A}(I^g;\mathcal{E}_f,\mathcal{R}_f).
\end{aligned}
\end{equation}
No classification-confidence cutoff is applied. Changing the ETN configuration changes its uncertainty scores while leaving the segmentation errors fixed. These ablations therefore compare how effectively each configuration ranks the same errors above the same correct predictions. The subscripts $H$ and $I$ identify the score, not a different definition of AUROC.

These quantities appear in the \emph{AUROC$_H$} and \emph{AUROC$_I$} columns of Table~\ref{tab:supp-etn}. Figure~\ref{fig:supp-passes} uses total-entropy pixel-level AUROC to compare quality across sampling budgets.

\paragraph{Confident-subset AUROC.}
Every method evaluates the same baseline U-Net errors, considering only pixels on which that U-Net is highly confident. Define baseline confidence as $q_i=\max_c p_{ic}^f$ and the selected population as
$\mathcal{V}_{\tau}=\{i\in\mathcal{V}:q_i\geq\tau\}$.
Then
\begin{equation}
\mathrm{AUROC}_{\mathrm{conf}}(g;\tau)
=
\mathcal{A}\left(
u^g;
\mathcal{E}_f\cap\mathcal{V}_{\tau},
\mathcal{R}_f\cap\mathcal{V}_{\tau}
\right).
\end{equation}
Both incorrect and correct pixels must satisfy the confidence cutoff. This measures whether uncertainty distinguishes confidently wrong predictions from confidently correct ones. We evaluate $\tau\in\{0.90,0.99\}$; the original analyses use $\geq\tau$, while the additional Dice analyses use $>\tau$. The confidence cutoff selects the evaluated pixels, whereas the ROC curve sweeps the uncertainty-score threshold within this selected population.

At the 0.99 cutoff, this definition is used in the \emph{ETN-DD subset} and \emph{DD subset (rank)} columns of Table~\ref{tab:supp_confident_entropy}, and in the \emph{Subset AUROC} columns for CE and Dice in Table~\ref{tab:supp_kvasir_loss_uq}. Unlike overall AUROC, all methods here score the same baseline errors. Consequently, EDL's subset AUROC can change between the CE and Dice experiments even though its checkpoint is unchanged.

\paragraph{Patch-level AUROC.}
The evaluated samples are patches rather than pixels. For the valid pixels in patch $P$, we calculate mean uncertainty and segmentation-error fraction:
\begin{equation}
U_P^g=\frac{1}{|P|}\sum_{i\in P}u_i^g,
\qquad
e_P^g=\frac{1}{|P|}\sum_{i\in P}\mathbb{1}(\hat y_i^g\neq y_i).
\end{equation}
A patch is positive when $e_P^g>\eta$ and negative otherwise. Patch AUROC applies Eq.~\eqref{eq:supp-auroc-pairs} to these two patch groups using $U_P^g$ as the uncertainty score. The reported $>10\%$ rule uses $\eta=0.10$: it evaluates whether uncertain patches are those containing more than 10\% incorrect valid pixels.

This definition is used in the \emph{Patch} column of Table~\ref{tab:supp-etn}, using mean total entropy as the patch score.

\paragraph{Confidence fractions are not AUROCs.}
Table~\ref{tab:supp_kvasir_confidence} reports segmentation statistics and confidence fractions, without AUROC. In particular, the confident-error share is
\begin{equation}
\frac{|\mathcal{E}_f\cap\mathcal{V}_{\tau}|}{|\mathcal{E}_f|},
\end{equation}
and the confident-correct share replaces $\mathcal{E}_f$ with $\mathcal{R}_f$. These quantities describe how frequently the baseline is confident, whereas AUROC evaluates whether an uncertainty score separates errors from correct predictions. The same fractions appear in the \emph{Confident share} columns of Table~\ref{tab:supp_confident_entropy}; its mean-entropy columns are also descriptive statistics, not AUROCs.

\paragraph{Numerical computation.}
For exact evaluations, saved uncertainty scores are sorted and identical values are processed together. AUROC is calculated from the empirical ROC curve, assigning half credit to tied uncertainty scores as in Eq.~\eqref{eq:supp-auroc-pairs}. Normalizing entropy by $\log C$ preserves the score ordering and therefore does not change AUROC. Where results are averaged over seeds, AUROC is calculated separately for each run before averaging.

\section*{Code and Data Availability}

The code will be made publicly available soon. A subset of the OTC dataset will be made available subject to approval by the commercial satellite provider. TIRAuxCloud, Kvasir-SEG, Oxford-IIIT Pet and CloudSEN12 are publicly available datasets.

\end{document}